\ifdefined\pdftrailerid\pdftrailerid{}\fi
\documentclass{article}
\usepackage{qnc_preprint,times}
\usepackage{amsmath,amssymb,amsthm,mathtools,bm}
\usepackage{graphicx,booktabs,microtype,url,enumitem,array,multirow}
\usepackage{tabularx}
\usepackage{array}
\usepackage[hidelinks,hypertexnames=false]{hyperref}
\usepackage[capitalize,noabbrev]{cleveref}
\usepackage{tikz}
\usetikzlibrary{arrows.meta,positioning,fit,calc,backgrounds}
\usepackage{xspace}
\usepackage{placeins}

\newtheorem{theorem}{Theorem}
\newtheorem{proposition}[theorem]{Proposition}
\newtheorem{corollary}[theorem]{Corollary}
\newtheorem{lemma}[theorem]{Lemma}
\newtheorem{definition}[theorem]{Definition}

\usepackage{etoolbox}
\AtBeginEnvironment{proposition}{\crefalias{theorem}{proposition}}
\AtBeginEnvironment{lemma}{\crefalias{theorem}{lemma}}
\AtBeginEnvironment{corollary}{\crefalias{theorem}{corollary}}
\AtBeginEnvironment{definition}{\crefalias{theorem}{definition}}
\AtBeginEnvironment{remark}{\crefalias{theorem}{remark}}
\AtBeginEnvironment{assumption}{\crefalias{theorem}{assumption}}
\crefname{proposition}{Proposition}{Propositions}
\crefname{lemma}{Lemma}{Lemmas}
\crefname{corollary}{Corollary}{Corollaries}
\crefname{definition}{Definition}{Definitions}
\crefname{remark}{Remark}{Remarks}
\crefname{assumption}{Assumption}{Assumptions}
\Crefname{proposition}{Proposition}{Propositions}
\Crefname{lemma}{Lemma}{Lemmas}
\Crefname{corollary}{Corollary}{Corollaries}
\Crefname{definition}{Definition}{Definitions}
\Crefname{remark}{Remark}{Remarks}
\Crefname{assumption}{Assumption}{Assumptions}

\newcommand{\R}{\mathbb R}
\newcommand{\N}{\mathbb N}
\newcommand{\E}{\mathbb E}
\newcommand{\cA}{\mathcal A}
\newcommand{\cU}{\mathcal U}

\newcommand{\cK}{\mathcal K}
\newcommand{\cR}{\mathcal R}
\newcommand{\cL}{\mathcal L}

\newcommand{\exc}{\operatorname{exc}}

\newcommand{\conv}{\operatorname{conv}}
\newcommand{\dist}{\operatorname{dist}}
\newcommand{\supp}{\operatorname{supp}}
\newcommand{\diag}{\operatorname{diag}}

\newcommand{\eps}{\varepsilon}
\newcommand{\ind}{\mathbf{1}}

\newcommand{\WB}{\mathrm{WB}}
\newcommand{\EF}{\mathrm{EF}}
\newcommand{\semop}{\mathrm{sem}}

\DeclareMathOperator*{\argmin}{arg\,min}

\title{\raggedright Scaling Laws for Quantized\\
Neural Computation: Geometry,\\
Synthesis, and Execution}
\author{Kheer Sagar Patel \quad Mojtaba Soltanalian\\ University of Illinois Chicago}

\usepackage{xcolor}
\IfFileExists{siunitx.sty}{\usepackage{siunitx}}{}
\def\QNCscientific#1e#2\QNCend{#1\mathbin{\times}10^{\number\numexpr#2\relax}}
\providecommand{\num}[1]{\ensuremath{\expandafter\QNCscientific#1\QNCend}}

\newcommand{\MeasuredPackedN}{\ensuremath{64}}
\newcommand{\MeasuredPairs}{\ensuremath{680}}
\newcommand{\MeasuredWinRms}{\ensuremath{680}}
\newcommand{\MeasuredRatioRms}{\ensuremath{4.644}}

\newcommand{\MeasuredMeanWins}{\ensuremath{680}}
\newcommand{\MeasuredMeanRatio}{\ensuremath{4.687}}

\newcommand{\FullCornerAdditiveMedian}{72.880}
\newcommand{\FullCornerAdditivePninety}{230.680}

\newcommand{\FullCornerAdditiveWorst}{681.442}
\newcommand{\FullCornerGramMedian}{0.293}
\newcommand{\FullCornerGramPninety}{1.052}

\newcommand{\FullCornerGramWorst}{1.437}
\newcommand{\FullCornerHold}{4}
\newcommand{\FullCornerMaxMedian}{78.046}
\newcommand{\FullCornerMaxPninety}{240.507}

\newcommand{\FullCornerMaxWorst}{745.618}
\newcommand{\FullCornerProductMedian}{160.775}
\newcommand{\FullCornerProductPninety}{379.061}

\newcommand{\FullCornerProductWorst}{1006.266}
\newcommand{\FullCornerSpectrumMedian}{2.133}
\newcommand{\FullCornerSpectrumPninety}{6.923}

\newcommand{\FullCornerSpectrumWorst}{11.222}

\newcommand{\FullDictAtoms}{16}
\newcommand{\FullDictCoh}{0.934}
\newcommand{\FullDictDiag}{54.01}
\newcommand{\FullDictDiagWorst}{84.70}
\newcommand{\FullDictGram}{0.340}
\newcommand{\FullDictGramWorst}{4.52}
\newcommand{\FullDictN}{1,120}

\newcommand{\FullDictShardN}{2,500}
\newcommand{\FullEvalN}{10,000}
\newcommand{\FullFitFail}{3}
\newcommand{\FullFitImages}{40,000}
\newcommand{\FullFitTotal}{864}

\newcommand{\FullMatchBits}{10, 12, 14, 16}
\newcommand{\FullMixHigh}{0.85}
\newcommand{\FullMixHighMedian}{0.374}
\newcommand{\FullMixMid}{0.5}
\newcommand{\FullMixMidMedian}{0.362}

\newcommand{\FullModHold}{32}
\newcommand{\FullModTrain}{17}
\newcommand{\FullModes}{64}
\newcommand{\FullNativeActiveClip}{64}

\newcommand{\FullNativeCal}{2,000}
\newcommand{\FullNativeDepths}{16, 32, 64, 128, 256}

\newcommand{\FullNativeFloatRatio}{0.099}
\newcommand{\FullNativeImages}{1,024}
\newcommand{\FullNativeIntRatio}{0.995}

\newcommand{\FullNativeMax}{38.02}
\newcommand{\FullNativeMin}{1.196}
\newcommand{\FullNativeNullD}{16}

\newcommand{\FullNativeRank}{32}
\newcommand{\FullNativeRatio}{3.803}

\newcommand{\FullNativeStrict}{64}
\newcommand{\FullNativeTies}{16}

\newcommand{\FullProfileAdditiveMedian}{21.131}
\newcommand{\FullProfileAdditivePninety}{78.231}

\newcommand{\FullProfileAdditiveWorst}{1315.715}

\newcommand{\FullProfileGramPninety}{1.312}

\newcommand{\FullProfileGramWorst}{2.804}

\newcommand{\FullProfileMaxMedian}{18.697}
\newcommand{\FullProfileMaxPninety}{79.356}

\newcommand{\FullProfileMaxWorst}{1333.618}
\newcommand{\FullProfileMedian}{0.295}
\newcommand{\FullProfileN}{3,000}
\newcommand{\FullProfileProductMedian}{33.442}
\newcommand{\FullProfileProductPninety}{116.021}

\newcommand{\FullProfileProductWorst}{1418.861}

\newcommand{\FullProfileSpectrumPninety}{6.370}

\newcommand{\FullProfileSpectrumWorst}{11.671}
\newcommand{\FullResourceN}{49}

\newcommand{\FullSpectrumMedian}{2.008}
\newcommand{\FullSpectrumWins}{2}

\newcommand{\FullTargetN}{32}
\newcommand{\FullUpperD}{128}
\newcommand{\FullValidationN}{2,000}

\newcommand{\NBTwoDeepPairs}{12}
\newcommand{\NBTwoDeepWins}{12}
\newcommand{\NBTwoShallowPairs}{3}

\newcommand{\NBTwoDeepAccLower}{11}
\newcommand{\NBTwoDeepAccTied}{1}

\newcommand{\NBTwoTestN}{128}

\newcommand{\NBTwoSmallDepth}{1}
\newcommand{\NBTwoLargeDepth}{32}
\newcommand{\NBTwoDepthA}{1}
\newcommand{\NBTwoDepthB}{4}
\newcommand{\NBTwoDepthC}{8}
\newcommand{\NBTwoDepthD}{16}
\newcommand{\NBTwoDepthE}{32}
\newcommand{\NBTwoWidthA}{6}
\newcommand{\NBTwoIdealA}{20.31}
\newcommand{\NBTwoAccAW}{23.44}
\newcommand{\NBTwoAgreeAW}{10.16}
\newcommand{\NBTwoFeatureAW}{5.352}
\newcommand{\NBTwoLogitAW}{1.017}
\newcommand{\NBTwoAccAF}{23.44}
\newcommand{\NBTwoAgreeAF}{36.72}
\newcommand{\NBTwoFeatureAF}{2.711}
\newcommand{\NBTwoLogitAF}{0.405}
\newcommand{\NBTwoWidthB}{8}
\newcommand{\NBTwoIdealB}{18.75}
\newcommand{\NBTwoAccBW}{35.16}
\newcommand{\NBTwoAgreeBW}{42.97}
\newcommand{\NBTwoFeatureBW}{2.549}
\newcommand{\NBTwoLogitBW}{0.333}
\newcommand{\NBTwoAccBF}{23.44}
\newcommand{\NBTwoAgreeBF}{77.34}
\newcommand{\NBTwoFeatureBF}{0.935}
\newcommand{\NBTwoLogitBF}{0.130}
\newcommand{\NBTwoWidthC}{10}
\newcommand{\NBTwoIdealC}{20.31}
\newcommand{\NBTwoAccCW}{26.56}
\newcommand{\NBTwoAgreeCW}{58.59}
\newcommand{\NBTwoFeatureCW}{1.686}
\newcommand{\NBTwoLogitCW}{0.200}
\newcommand{\NBTwoAccCF}{19.53}
\newcommand{\NBTwoAgreeCF}{96.09}
\newcommand{\NBTwoFeatureCF}{0.129}
\newcommand{\NBTwoLogitCF}{0.017}
\newcommand{\NBTwoExampleIdeal}{18.75}
\newcommand{\NBTwoShallowIdeal}{85.16}
\newcommand{\NBTwoBytesW}{100352}

\newcommand{\NBTwoBytesF}{200704}

\newcommand{\NBTwoOverloadArms}{30}

\newcommand{\NBTwoEndpoints}{96}
\newcommand{\NBTwoCrossed}{96}

\newcommand{\NBTwoDeepRemainder}{96.89}

\newcommand{\WGramTestLow}{0.9387}
\newcommand{\WGramTestHigh}{1.0541}

\newcommand{\WGramDiagLow}{0.4916}
\newcommand{\WGramDiagHigh}{3.3016}

\newcommand{\WBlockStrict}{96}

\newcommand{\WSynRows}{1{,}120}

\newcommand{\WSynRatioMin}{0.08}
\newcommand{\WSynRatioMax}{0.46}

\newcommand{\WSynBalanced}{0.0039}
\newcommand{\WSynBlocked}{0.0163}

\newcommand{\WRBlocks}{22}
\newcommand{\WRRows}{708}
\newcommand{\WRRowsPer}{354}

\newcommand{\WRAmpHi}{0.079}
\newcommand{\WRAmpLo}{0.037}

\newcommand{\WRLip}{0.80}

\newcommand{\WRFixMin}{0.13}
\newcommand{\WRFixMax}{0.44}
\newcommand{\WRWitMin}{0.38}
\newcommand{\WRWitMax}{0.95}

\newcommand{\WRCorr}{0.96}
\newcommand{\WRBalF}{0.0006}
\newcommand{\WRBlkF}{0.0034}
\newcommand{\WRBalQ}{0.0011}
\newcommand{\WRBlkQ}{0.0034}
\newcommand{\WRDefect}{0.0013}

\newcommand{\WRExLo}{0.00013}
\newcommand{\WRExHi}{0.00052}

\newcommand{\WRWBTenLo}{0.0005}
\newcommand{\WRWBTenHi}{0.014}
\newcommand{\WREFTen}{0.0008}

\newcommand{\WRGram}{11.8}
\newcommand{\WRDiag}{17.2}

\newcommand{\WSBlocks}{35}
\newcommand{\WSRows}{708}
\newcommand{\WSBelow}{700}
\newcommand{\WSFixedRows}{576}
\newcommand{\WSFixMin}{0.11}
\newcommand{\WSFixMax}{0.59}
\newcommand{\WSBalF}{0.0011}
\newcommand{\WSBlkF}{0.0041}
\newcommand{\WSBalQ}{0.0022}
\newcommand{\WSBlkQ}{0.0044}
\newcommand{\WSRatio}{3.6}
\newcommand{\WSExcessMax}{7.3}

\newcommand{\WSStreamRatio}{6.2}

\newcommand{\WRReversalFloatPct}{0.82}
\newcommand{\WRReversalQuantPct}{0.63}

\hypersetup{pdftitle={Scaling Laws for Quantized Neural Computation: Geometry, Synthesis, and Execution},pdfauthor={Kheer Sagar Patel and Mojtaba Soltanalian},pdfsubject={Preprint},pdfkeywords={scaling laws, quantization, neural computation, residual networks, approximation theory, error feedback}}
\begin{document}
\maketitle
\begin{abstract}
Empirical neural scaling laws often rely on fitted exponents, limiting prediction before costly resource sweeps. We develop a first-principles theory of quantized sequential neural computation from measurable structural profiles. We prove that marginal depth and library-size rates cannot identify their joint law. Using the task-quotiented shared-library reachable width, we derive the exact minimax error for separated writes in $\ell_1$: $\Delta_a(D,M)=(2D)^{-1}\sum_{i=1}^{2D}\max\{a_i,a_{M+1}\}$, where $D$ is depth, $M$ is library size and $a_i$ are ordered task-visible amplitudes. The clipped Ces\`aro profile yields the sharp universal saturation threshold $M=2D-1$. Regular variation yields spectrum-dependent rates, universal $\Theta(D^{-1})$ synthesis for summable spectra, and integrated slowly varying corrections at criticality. Routed nonlinear adapters realize task-dependent phases; balanced routing gives a constant-factor upper bound under uniform amplitude and relative Lipschitz bounds. Exact Green identities give worst-case full-state amplification of $\Theta(D)$ for write-back and $\Theta(1)$ for exact-carry feedback under stable fixed-horizon refinement. On frozen ResNet-18 features, calibration spectra reproduce 49 idle-route probe errors with 1.02\% median and 2.49\% worst relative error. For fixed targets in orthogonal SVD modes, pooled median held-out relative errors are 0.295\% for measured profiles, 2.008\% for a power-law spectrum with the same routes, and at least 18.697\% for resource-only fits with different inputs. At a common write grid, feedback with an FP32 accumulator and carry changes the depth slope from 0.90 to 0.00 and yields a bit law of $2^{-1.01b}$. At equal persistent storage, write-back has lower error in all 680 packed and 64 active native comparisons. Scaling thus reflects operation geometry, synthesis, task geometry and arithmetic transport.
\end{abstract}

\section{Introduction}
\label{sec:intro}

A scaling law is most informative when its exponent can be predicted before the expensive resource sweep is run.  Classical neural scaling summarizes loss at a resource budget $R$ through
\begin{equation}
\cL(R)=\cL_\infty+cR^{-\alpha}+o(R^{-\alpha}),
\label{eq:classical-scaling}
\end{equation}
with limiting loss $\cL_\infty$, scale $c$ and exponent $\alpha>0$, and has become a central instrument for allocating parameters, data, and compute \citep{KaplanEtAl2020,HoffmannEtAl2022}.  Yet $\alpha$ is commonly treated as a fitted constant.  A growing theoretical literature instead relates scaling to data dimension, kernel and feature spectra, skill frequencies, language statistics, and task complexity \citep{SharmaKaplan2022,BahriEtAl2024,BordelonEtAl2024,MichaudEtAl2023,CagnettaEtAl2026,BarkeshliEtAl2026}.  Precision-aware studies likewise fit how bit width changes loss, effective capacity, or optimal training allocation \citep{KumarEtAl2025Precision,XuEtAl2024PTQScaling,FrantarEtAl2025CompressionScaling,PanferovEtAl2025UnifiedCompression,ChenEtAl2025QATScaling,SunEtAl2025FPScaling,DremovEtAl2026ComputeOptimalQAT}.

\paragraph{Here is the question:}\emph{Can the scaling surface of a quantized neural computation be predicted
from independently measured structure, without fitting the final exponent?}

The question is different from static tensor quantization. We consider a residual computation of depth $D$.  At every step it applies one operation from a stored \emph{library} of $M$ operations; the sequence of choices is the \emph{route}.  Its state is stored with rounding error at most $\rho$, the \emph{arithmetic} (quantizer) \emph{radius}.  A tied block, routed adapters and an unrolled solver are examples; an untied network is the case $M=D$.  The library is an alphabet and depth forms words over it.  Reuse can mix operations, cancel or amplify error, and resolve finer targets than any single operation.  Consequently, the joint law cannot in general be reconstructed from separate depth-only, library-only or precision-only curves (\cref{thm:no-go,cor:useful-depth}).  The fixed-library resource theory of \citet{Soltanalian2026DepthPrecision} identifies the relaxed infinite-depth limit and separates write-back (rounding the whole state) from error-feedback execution (rounding the increment and carrying the remainder).  The present work determines the joint law when library resolution, synthesis depth, and arithmetic precision vary together, and shows how to measure the structural objects that select its exponent.

\begin{figure}[!t]
\vspace{-2mm}
\centering
\includegraphics[width=.85\linewidth]{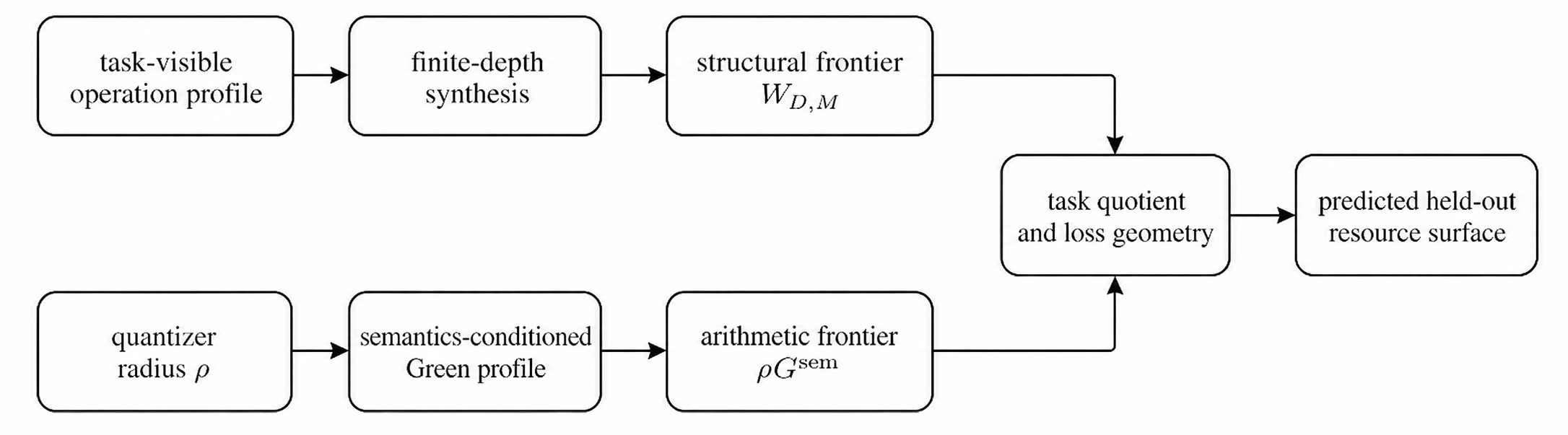}
\vspace{-2mm}
\caption{\textbf{A structural account of scaling.}  The operation profile determines what a finite library leaves unresolved; depth determines how that profile can be synthesized.  Arithmetic error is transported according to execution semantics.  Task and loss geometry convert the structural and arithmetic frontiers into the observed resource surface.  $W$: reachable width (\cref{sec:general}); $\rho G^{\rm sem}$: arithmetic error (\cref{sec:execution,sec:prediction}).}
\label{fig:story}
\end{figure}

\paragraph{Contributions.}
The paper follows the causal chain in \cref{fig:story}.
\begin{enumerate}[leftmargin=*,label=\textbf{C\arabic*.},itemsep=1.4pt,topsep=2pt]
\item \textbf{The joint resource object.}  We prove that marginal exponents do not determine a joint law and introduce the task-quotiented shared-library reachable width.  A sharp operational sandwich gives a sufficient condition, up to a factor two, for an additive or max-type law.
\item \textbf{An exact finite-resource frontier.}  For a weighted simplex of operations (\cref{sec:spectral}), we solve the full $(D,M)$ minimax problem.  The answer is a clipped Ces\`aro profile with an exact library saturation threshold.  Regular variation converts the profile into spectrum-controlled, critical, or universal $D^{-1}$ phases.
\item \textbf{A neural realization and task-dependent exponent.}  Routed nonlinear residual adapters realize the geometry.  For spectra $a_i\asymp i^{-p}$ and an $L^q$ task norm, the critical exponent moves to $p=1/q$, and local loss curvature further transforms the measured exponent.  For overlapping, non-commuting residual fields with uniform amplitude and Lipschitz bounds, the frontier remains an upper bound up to an explicit constant.
\item \textbf{Execution changes the law.}  We derive exact Green operators: write-back depends on backward-propagator mass, whereas first-order error feedback depends on adjoint semivariation.  Combining them with the spectral frontier gives exact robust joint laws and different useful-depth scales for identical ideal dynamics.  Charging the feedback carry to storage can favor write-back.
\item \textbf{Structural prediction on a pretrained representation.}  The structural map is stable and supports finite-horizon prediction.  In a frozen ResNet-18 experiment, the calibration spectrum transfers to untouched data, reproducing errors for $49$ ($7\times7$) budget-dependent idle-route probes, and the measured profile predicts fixed targets in the orthogonal SVD setting with lower pooled median error than a power-law spectrum given the same routes and resource-only fits given different inputs.  At a common write grid, changing only the execution semantics exposes the predicted growing and bounded depth laws; write-back has lower error in the tested equal-storage comparisons.
\end{enumerate}

Sections~\ref{sec:general}--\ref{sec:experiments} follow \cref{fig:story} in order; \cref{app:notation} collects notation, a glossary and each claim's assumptions.

\section{The joint resource object}
\label{sec:general}

Let $Y$ be a behavior space, $\mathcal O:Y\to Z$ the task observation, and $d_Z$ the metric in which the task compares observations.  In a residual network, a behavior $y\in Y$ can be the hidden trajectory $(h_0,\dots,h_D)$, and its observation $\mathcal Oy$ the final state $h_D$ or the logits $Wh_D$.  The task pseudometric $d_{\mathsf T}(y,y')=d_Z(\mathcal Oy,\mathcal Oy')$ ignores differences the task cannot see; this is what \emph{task-quotiented} means.  For nonempty sets, write $\exc(A,B)=\sup_{a\in A}\inf_{b\in B}d_{\mathsf T}(a,b)$: the worst error when every element of $A$ is replaced by its best match in $B$.  Let $\cU$ be the family of available operations.  The ideal relaxed class $\cA_\infty(\cU)$ contains every target obtained by mixing operations in any proportion at unlimited depth (convex combinations of their updates, or the corresponding flows).  The depth-$D$ pure class $\cA_D(Q)$ contains the behaviors of $D$ steps that each apply one operation of a single library $Q\subset\cU$, or none.

\begin{definition}[Shared-library reachable width]
\label{def:reachable-width}
\begin{equation}
W_{D,M}^{\to}=\inf_{Q\subset\cU:\,|Q|\le M}
\exc\!\left(\cA_\infty(\cU),\cA_D(Q)\right).
\label{eq:reachable-width}
\end{equation}
The library is chosen before the target is revealed; the route may then adapt to that target.  The arrow points from targets to reachable behaviors: an adversary picks the target, and the best route answers it.
\end{definition}
\emph{Example.} With updates $v_1=(1,0)$, $v_2=(0,1/2)$ and an idle step ($M=2$), let each of $D=2$ steps add half the selected update.  The reachable endpoints are $(0,0)$, $(\tfrac12,0)$, $(1,0)$, $(0,\tfrac14)$, $(0,\tfrac12)$, $(\tfrac12,\tfrac14)$, while targets fill the triangle $\conv\{0,v_1,v_2\}$; in $\ell_1$ the target $(\tfrac14,\tfrac18)$ is $\tfrac38$ from the nearest endpoint, attaining the minimax radius. With $M=1$, the minimax radius is $\tfrac58$.  So $M$ selects directions and $D$ sets the grid on their mixtures.

\begin{theorem}[Marginal laws are nonidentifying]
\label{thm:no-go}
There are two computations whose depth-only error ($M=\infty$) decays as $D^{-1}$ and whose library-only error (closure over all allowed depths for a single library) decays as $M^{-1}$, with joint widths
\begin{equation}
W_{D,M}^{(1)}\asymp\max\{D^{-1},M^{-1}\},\qquad
W_{D,M}^{(2)}\asymp\max\{D^{-1},M^{-1},(DM)^{-1/3}\}.
\label{eq:nogo-phase}
\end{equation}
\end{theorem}
Thus along $D=M=n$ the joint rates are $n^{-1}$ and $n^{-2/3}$.  The two computations in \cref{app:nogo} share one reusable library and differ only in how the observation reads the words that depth builds from it, which the marginal rates cannot reveal.  Hence \emph{no function of marginal exponents alone identifies the joint law}.

For a fixed $Q$, let $h(Q)=\exc(\cA_\infty(\cU),\cA_\infty(Q))$ be its relaxed library defect (the cost of omitted operations), $\pi_D^{\to}(Q)=\exc(\cA_\infty(Q),\cA_D(Q))$ its synthesis cost (the cost of finite depth), $\bar\pi_D(Q)=\exc(\cA_D(Q),\cA_\infty(Q))$ the reverse excess, and $[r]_+=\max(r,0)$.
\begin{theorem}[Operational sandwich]
\label{thm:operational-sandwich}
Assume $\mathcal A_\infty(Q)\subseteq\mathcal A_\infty(\mathcal U)$ and that $h(Q)$ and $\bar\pi_D(Q)$ are finite.
\begin{equation}
\max\{\pi_D^{\to}(Q),[h(Q)-\bar\pi_D(Q)]_+\}
\le \exc(\cA_\infty(\cU),\cA_D(Q))
\le h(Q)+\pi_D^{\to}(Q).
\label{eq:operational-sandwich}
\end{equation}
If $\cA_D(Q)\subseteq\cA_\infty(Q)\subseteq\cA_\infty(\cU)$ for every library with $|Q|\le M$, then
\begin{equation}
\frac12\inf_{|Q|\le M}\{h(Q)+\pi_D^{\to}(Q)\}
\le W_{D,M}^{\to}\le
\inf_{|Q|\le M}\{h(Q)+\pi_D^{\to}(Q)\}.
\label{eq:infimal-coupling}
\end{equation}
\end{theorem}
In words, a library's error is at most the cost of what it omits plus the cost of finite depth, and at least the larger of the depth cost and the omission cost minus the reverse excess.  Thus an additive scaling ansatz is a consequence of a \emph{common} library sequence that controls both terms uniformly, not a consequence of separate marginal fits; since $\max\{h,\pi\}\le h+\pi\le2\max\{h,\pi\}$, the same holds for a max-type law.  We next solve this coupling exactly in a spectral class, where $Z=\ell_1$ (\cref{sec:spectral}); \cref{sec:neural} implements it in a network.

\section{An exact law from the operation spectrum}
\label{sec:spectral}

Suppose the task observes the endpoint in $\ell_1$ and operation $i$ writes $v_i=a_ie_i$ on its own coordinate $e_i$.  The \emph{amplitude} $a_i$ is the size of operation $i$ as the task sees it, and the decreasing sequence $a_1\ge a_2\ge\cdots\downarrow0$ is the task-visible \emph{spectrum}.  The relaxed targets are
\begin{equation}
K_a=\overline{\conv}\{0,v_1,v_2,\ldots\}
=\{(a_i\lambda_i):\lambda_i\ge0,\ \sum_i\lambda_i\le1\}.
\label{eq:weighted-simplex}
\end{equation}
We index a library by a set $I$ of at most $M$ modes.  A depth-$D$ word that uses mode $i$ in $n_i$ steps, each adding $v_i/D$, realizes the denominator-$D$ grid
\begin{equation}
R_{D,I}=\left\{D^{-1}\sum_{i\in I}n_iv_i:n_i\in\N_0,\ \sum_i n_i\le D\right\},
\label{eq:empirical-grid}
\end{equation}
and
\begin{equation}
\Delta_a(D,M)=\inf_{|I|\le M}\sup_{t\in K_a}\dist_{\ell_1}(t,R_{D,I})
\label{eq:delta-def}
\end{equation}
is the reachable width of \cref{def:reachable-width} for this class.

\begin{figure}[!t]
\centering
\includegraphics[width=.49\linewidth]{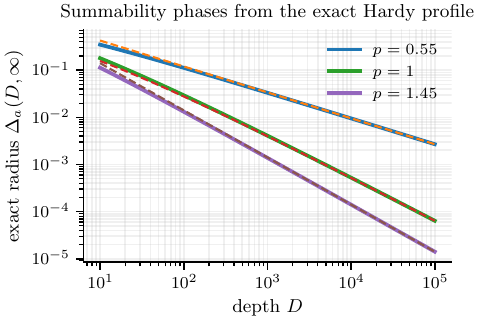}\hfill
\includegraphics[width=.49\linewidth]{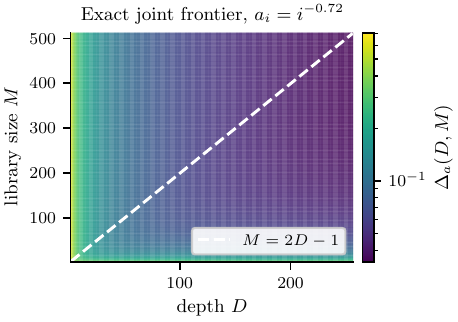}
\caption{\textbf{The spectrum determines both the asymptotic phase and the finite-resource crossover.}  Left: the exact unlimited-library profile $\Delta_a(D,\infty)$ for nonsummable, critical, and summable spectra; guides are theorem asymptotes, not fitted lines.  Right: the exact $(D,M)$ surface and its saturation boundary $M=2D-1$.}
\label{fig:spectral}
\end{figure}

\begin{theorem}[Exact clipped-Ces\`aro frontier in $\ell_1$]
\label{thm:exact-spectral}
For every $D,M\ge1$,
\begin{align}
\Delta_a(D,M)
&=a_{M+1}+\frac1{2D}\sum_{i=1}^{\min\{M,2D\}}(a_i-a_{M+1}) \label{eq:exact-frontier-a}\\
&=\frac1{2D}\sum_{i=1}^{2D}\max\{a_i,a_{M+1}\}. \label{eq:exact-frontier-b}
\end{align}
Equivalently, with partial sums $S_n=\sum_{i\le n}a_i$,
\begin{equation}
\Delta_a(D,M)=
\begin{cases}
[S_M+(2D-M)a_{M+1}]/(2D),&M<2D,\\
S_{2D}/(2D),&M\ge2D.
\end{cases}
\label{eq:exact-piecewise}
\end{equation}
The $M$ largest modes form an optimal library. Enlarging the library beyond $M=2D-1$ no longer helps, and for strictly decreasing spectra no smaller library has this property.
\end{theorem}
By \eqref{eq:exact-frontier-b}, each of the $2D$ leading modes costs half a grid step, $a_i/(2D)$, if the library holds it and $a_{M+1}/(2D)$ otherwise; once the library holds the $2D-1$ strongest modes, more modes do not help.  The proof (\cref{app:exact-spectral}) is a capped weighted rounding argument, adjacent to approximate Carath\'eodory bounds \citep{Barman2015,MirrokniEtAl2017ApproxCaratheodory,Tinarrage2026SharpApproxCaratheodory}.  The threshold $2D-1$ is specific to $\ell_1$, where per-mode errors add; in $\ell_2$ it depends on the spectrum (\cref{prop:l2-threshold}).

With unlimited library, $\Delta_a(D,\infty)=(2D)^{-1}\sum_{i\le2D}a_i$, so depth resolves the Hardy (running-mean) profile of the spectrum.  Let $a_n=n^{-p}L(n)$ with slowly varying $L$, that is $L(cn)/L(n)\to1$ for every $c>0$ \citep{BinghamGoldieTeugels1987}.
\begin{corollary}[Summability phases]
\label{cor:regular-variation}
\begin{equation}
\Delta_a(D,\infty)\sim\frac{2^{-p}}{1-p}D^{-p}L(D)\ \ (0<p<1),\qquad
\Delta_a(D,\infty)\sim\frac{\sum_i a_i}{2D}\ \ (p>1).
\label{eq:subcritical}
\end{equation}
\begin{equation}
p=1:\qquad\Delta_a(D,\infty)=\frac{H_L(2D)}{2D},\qquad H_L(n)=\sum_{i\le n}\frac{L(i)}{i}.
\label{eq:critical-profile}
\end{equation}
The critical correction can thus be $\log D$, $\log\log D$ or a finite limit (\cref{fig:critical-appendix}).
\end{corollary}
Nonsummable spectra thus keep a spectrum-dependent exponent, while finite mass gives universal synthesis (\cref{fig:spectral}).  For the pure power $a_i\asymp i^{-p}$, the joint rate is
\begin{equation}
\Delta_a(D,M)\asymp\max\{M^{-p},\Psi_p(D)\},\qquad \Psi_p(D)=D^{-p},\ \tfrac{\log D}{D},\ D^{-1}\ \text{for}\ p<,=,>1.
\label{eq:power-phase}
\end{equation}

\section{Neural realization and task geometry}
\label{sec:neural}

The spectral class is realized by a routed residual adapter.  Let $P$ be the input distribution and $\{\varphi_i\}_{i=1}^J\subset L^q(P)$ features of unit norm, with $a_i=0$ for $i>J$.  A depth-$D$ route chooses $i_k\in\{0,1,\ldots,\min(M,J)\}$ at step $k$, where $0$ is the idle step.  The additive network writes
\begin{equation}
f_D(x)=\frac1D\sum_{k=1}^D a_{i_k}\varphi_{i_k}(x)e_{i_k},\qquad a_0=0.
\label{eq:spectral-write}
\end{equation}
Each mode writes its own output coordinate, so errors in different modes do not interact; for coefficients $\theta_i$,
\begin{equation}
\left\|\sum_i a_i\theta_i\varphi_i e_i\right\|_{L^q(P;\ell_q)}
=\left(\sum_i a_i^q|\theta_i|^q\right)^{1/q}.
\label{eq:q-isometry}
\end{equation}
Write $\Delta^{\rm wr}_{q,J}(D,M)$ (the routed-write width) for its reachable width in $L^q(P;\ell_q)$ over the relaxed targets $\sum_i a_i\lambda_i\varphi_ie_i$, $\lambda_i\ge0$, $\sum_i\lambda_i\le1$.

\begin{theorem}[Routed residual spectral law]
\label{thm:neural-sandwich}
Let $A_{q,n}=(\sum_{i\le n}a_i^q)^{1/q}$. Then
\begin{equation}
\max\left\{a_{M+1},\frac{A_{q,\min\{D,J\}}}{2D}\right\}
\le \Delta^{\rm wr}_{q,J}(D,M)
\le a_{M+1}+\frac{A_{q,\min\{D,M,J\}}}{D}.
\label{eq:neural-sandwich}
\end{equation}

For $a_i\asymp i^{-p}$ and $J\ge D$, define
\begin{equation}
\Psi_{p,q}(D):=D^{-1}\Big(\sum_{i\le D}a_i^q\Big)^{1/q}
\asymp D^{-(p+1-1/q)},\ \ \tfrac{(\log D)^{1/q}}{D},\ \ D^{-1}\quad\text{for } p<,=,>\tfrac1q.
\label{eq:q-phase}
\end{equation}

In this power-law regime, \eqref{eq:neural-sandwich} gives
$\Delta^{\mathrm{wr}}_{q,J}(D,M)\asymp
\max\{a_{M+1},\Psi_{p,q}(D)\}$, with $a_{M+1}=0$ for $M\ge J$.
\end{theorem}
The critical spectrum therefore depends on the task geometry: $p_{\rm crit}=1/q$.  See \cref{fig:neural-appendix,app:neural-proofs}.

The same phase survives genuine state dependence.  Let $h_{k,i}$ be the coefficient of mode $i$ after $k$ steps, initialize $h_{0,i}=0$, observe $f_D(x)=\sum_i h_{D,i}\varphi_i(x)e_i$, and write $\Delta^{\rm nl}_{q,J}$ for the corresponding width.

\begin{theorem}[State-dependent neural lifting]
\label{thm:state-neural}
For the coordinate-separable recursion
\begin{equation}
h_{k+1,i}=h_{k,i}+D^{-1}\ind\{i_k=i\}a_i(1+h_{k,i}),
\label{eq:state-dependent}
\end{equation}
the relaxed target with mixture weights $\lambda$ is $h_i=e^{a_i\lambda_i}-1$, the time-one solution of $\dot h_i=a_i\lambda_i(1+h_i)$.  If $a_1\le1$ and $c_0=2-\sqrt e$, then
\begin{equation}
\max\left\{a_{M+1},c_0\frac{A_{q,\min\{D,J\}}}{D}\right\}
\le \Delta^{\rm nl}_{q,J}(D,M)
\le e^{a_1}\left[a_{M+1}+\left(1+\frac{a_1}{2}\right)
\frac{A_{q,\min\{D,M,J\}}}{D}\right].
\label{eq:state-neural-bound}
\end{equation}
\end{theorem}
Paired ReLU, exact (erf) GELU or SiLU units implement each signed mode exactly, since $\sigma(t)-\sigma(-t)=t$ (\cref{fig:neural-appendix}); interacting nonlinear blocks are treated next.

\paragraph{Interacting operations.} Real blocks overlap, and a state-dependent block changes the input of the next one.  Let operation $i$ update a state $h$ to $h+F_i(h)/D$, where $F_i$ has size at most $a_i$ and Lipschitz constant at most $\gamma a_i$ on the region visited by targets and routes.  Then $L=\gamma a_1$ measures how strongly the operations depend on the state (it is unrelated to the slowly varying $L$ of \cref{sec:spectral}).  For the time-one flows $\dot h=\sum_i\lambda_iF_i(h)$ as targets, \cref{thm:interacting} (\cref{app:closure}) shows
\begin{equation}
W_{D,M}\le c(L)\,\Delta_a(D,M),\qquad c(L)=(3+3L)e^{L}-2 ,
\label{eq:interacting-main}
\end{equation}
with $c(0)=1$, so state-independent operations obey the frontier whatever their overlap, and separated $\ell_1$ modes attain it.  The route uses the optimal counts in a balanced order, in which every prefix uses each operation within one step of its proportional share.  Balancing keeps every prefix close to the matching point of the target flow; a blocked word instead follows the separate flows one after another, whose error need not vanish with $D$ when they do not commute (\cref{fig:interacting-synthetic}), and an operation with an $O(1)$ discontinuity can defeat every order (\cref{app:hard-obstruction}).

Finally, loss geometry transforms the distance law. Let $d=d_{\mathsf T}$ be the task distance and $f^\star$ a teacher, and suppose excess loss behaves like a power of distance: $c\,d(f,f^\star)^s\le\cL(f;f^\star)-\cL(f^\star;f^\star)\le C\,d(f,f^\star)^s$ with constants $c,C,s>0$ that do not depend on resources.  Then the worst-case excess loss lies between $c\,\Delta_d^s$ and $C\,\Delta_d^s$, where $\Delta_d$ is the width in $d$.  For squared $L^2$ loss, $c=C=1$ and $s=2$, so with $q=2$ the excess loss decays as $D^{-(2p+1)}$, $(\log D)/D^2$ and $D^{-2}$ for $p<,=,>\tfrac12$, up to the library floor.  Observed exponents therefore combine spectrum, task norm, and loss geometry.

\section{Execution semantics changes the frontier}
\label{sec:execution}

Ideal synthesis is only one component of executable error.  Let $Q_b$ round to a $b$-bit grid with error at most $\rho$, and let $w_k$ be the exact update of step $k$.  We compare two semantics:
\begin{align*}
\text{write-back (WB):}\quad & h_{k+1}=Q_b(h_k+w_k);\\
\text{error feedback (EF):}\quad & h_{k+1}=h_k+Q_b(w_k+r_k),\quad r_{k+1}=w_k+r_k-Q_b(w_k+r_k).
\end{align*}
Write-back rounds the whole state; feedback rounds only the increment and keeps the remainder $r_k$ ($r_0=0$), the \emph{carry}, as additional stored state; a single carry makes this \emph{first-order} feedback.  Let $e_k$ be the difference between the executed and the ideal state.  Linearizing around the intended trajectory gives $e_{k+1}=A_ke_k+u_k$, $e_0=0$.  Here $A_k$ is the Jacobian of step $k$ (the \emph{transport}), and $u_k$ is the local arithmetic disturbance: a rounding error for write-back, and $u_k=r_k-r_{k+1}$ for feedback.  The propagator $P_j=A_{D-1}\cdots A_j$, with $P_D=I$, carries a disturbance entering $e_j$ to the endpoint.  Let $C$ be the linear task observation of the endpoint (the linearized $\mathcal O$), $\|\cdot\|_*$ the dual norm, and $\psi$ a dual vector; like a discrete Green's function, $G_D$ is the endpoint response to unit disturbances.

\begin{theorem}[Exact semantics-conditioned Green operators]
\label{thm:green}
For independently bounded write-back disturbances $\|u_j\|\le1$,
\begin{equation}
G_D^{\WB}(C)=\sup_{\|\psi\|_*=1}\sum_{j=1}^{D}\|P_j^*C^*\psi\|_*.
\label{eq:green-wb}
\end{equation}
For first-order error feedback with $r_0=0$, $u_j=r_j-r_{j+1}$ with independently ranging $\|r_j\|\le1$,
\begin{equation}
G_D^{\EF}(C)=\sup_{\|\psi\|_*=1}\left[\|C^*\psi\|_*+
\sum_{j=1}^{D-1}\|(P_{j+1}-P_j)^*C^*\psi\|_*\right].
\label{eq:green-ef}
\end{equation}
Equivalently, summation by parts yields
\begin{equation}
e_D=-r_D+\sum_{j=1}^{D-1}(P_{j+1}-P_j)r_j.
\label{eq:abel}
\end{equation}
\end{theorem}
The worst observed error at radius $\rho$ is $\rho G_D$; write-back is governed by the \emph{mass} of the backward propagator path, the summed sizes of the $P_j$; error feedback is governed by its adjoint \emph{semivariation}, the summed sizes of their successive differences.  Intuitively, every write-back error reaches the output, whereas feedback returns each error one step later with opposite sign, so only the change of the propagator survives, plus the final carry $r_D$.  Both are exact induced norms, not upper bounds.

\Cref{cor:residual-green} assumes a fixed physical horizon, where the network's total change stays bounded as depth grows: let $A_{D,k}=I+H_{D,k}/D$ with $D^{-1}\sum_k\|H_{D,k}\|\le V$ and $\max_k\|H_{D,k}\|/D\le\alpha<1$.
\begin{corollary}[Residual refinement]
\label{cor:residual-green}
For full-state observation,
\begin{equation}
e^{-V/(1-\alpha)}D\le G_D^{\WB}\le e^VD,
\qquad
1\le G_D^{\EF}\le1+e^VV.
\label{eq:green-residual}
\end{equation}
\end{corollary}
No contractivity, normality or commutativity is required, and nonlinear residual networks obey the same upper bounds (\cref{app:nonlinear-execution}).

\begin{figure}[!t]
\centering
\includegraphics[width=.49\linewidth]{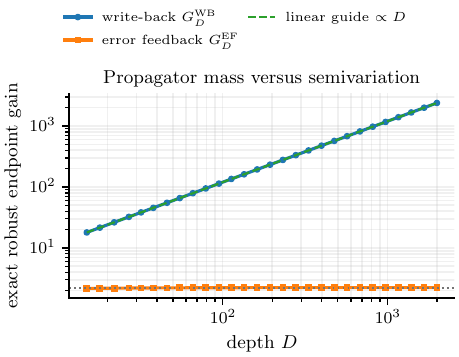}\hfill
\includegraphics[width=.49\linewidth]{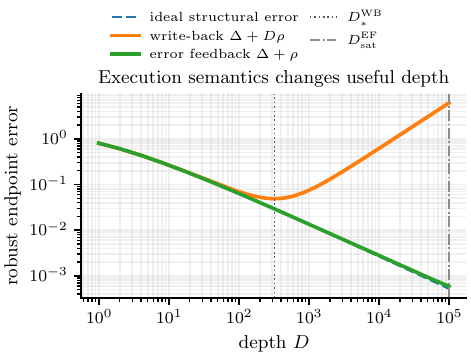}
\caption{\textbf{Changing only execution semantics changes the resource frontier.}  Left: for one product of time-varying non-normal residual Jacobians, write-back mass grows linearly while error-feedback semivariation stays bounded.  Right: with the same ideal error, write-back has a finite optimal depth and feedback a precision floor.}
\label{fig:execution}
\end{figure}

In the canonical robust model, transport is the identity and local errors range over a symmetric ball of radius $\rho$ after the ideal route is chosen; $E_a^{\WB}$ and $E_a^{\EF}$ denote the resulting worst-case errors.
\begin{theorem}[Exact spectral--execution law]
\label{thm:joint-exact}
For the additive spectral residual class,
\begin{equation}
E_a^{\WB}(D,M,\rho)=\Delta_a(D,M)+D\rho,
\qquad
E_a^{\EF}(D,M,\rho)=\Delta_a(D,M)+\rho.
\label{eq:joint-exact}
\end{equation}
\end{theorem}
Variants are in \cref{app:joint-frontiers}; \cref{fig:execution} illustrates the law.  With $a_i\asymp i^{-p}$ and $\rho(b)\asymp2^{-\kappa b}$ for a grid constant $\kappa>0$,
\begin{align}
E_p^{\WB}&\asymp\max\{M^{-p},\Psi_p(D),D2^{-\kappa b}\}, \label{eq:wb-rate}\\
E_p^{\EF}&\asymp\max\{M^{-p},\Psi_p(D),2^{-\kappa b}\}, \label{eq:ef-rate}
\end{align}
with $\Psi_p$ from \eqref{eq:power-phase}.

\begin{corollary}[Useful-depth change]
\label{cor:useful-depth}
Ignoring an already inactive library floor, the error-minimizing depth of write-back is $D_*\asymp2^{\kappa b/(p+1)}$ for $p<1$ and $D_*\asymp2^{\kappa b/2}$ for $p>1$.  Error feedback instead reaches its arithmetic floor at $D_{\rm sat}\asymp2^{\kappa b/p}$ and $2^{\kappa b}$, respectively (for $p=1$, see \cref{app:lambert}).
\end{corollary}

\paragraph{What the feedback advantage costs.} \Cref{thm:joint-exact,cor:useful-depth} compare semantics at one write grid, but feedback also stores a carry \citep{Higham1993Summation}.  Let feedback round increments on the $b$-bit write grid, keep its state with $g$ bits and its carry with $c$ bits per coordinate (carry-rounding radius $\rho_c$), while write-back spends $B=g+c$ bits on the state (radius $\rho(B)$).  The stored carry is itself rounded, and these errors reach the output like write-back errors.
\begin{proposition}[Resource accounting for error feedback]
\label{prop:storage}
For a deterministic transport, a nonzero readout $C$, grids that never overflow their range, and carries and carry-rounding errors ranging independently over their balls, write-back at $B=g+c$ bits has strictly smaller worst-case arithmetic error than feedback whenever $\rho(B)<\rho_c$, in particular when $g\ge b$ (\cref{app:storage}).
\end{proposition}
This orders worst cases; on a given input feedback can still win, so \cref{sec:experiments} measures realized errors.

\section{From structural measurement to prediction}
\label{sec:prediction}

A mechanistic law should predict resource points whose losses were never used to fit it.  The exact spectral frontier at $(D,M)$ requires only the first $N_*(D,M)=\min\{2D,M+1\}$ spectral coefficients.  Their weights in \eqref{eq:exact-frontier-b} sum to one, so a coefficient error $\varepsilon$ changes $\Delta_a(D,M)$ by at most $\varepsilon$.  For the canonical robust model of \cref{thm:joint-exact} and a chosen semantics $\semop\in\{\WB,\EF\}$, define the structural predictor
\begin{equation}
R(D,M,b)=\Delta_a(D,M)+\rho(b)G_D^{\semop};
\label{eq:structural-predictor}
\end{equation}
a hat denotes the same quantity computed from measurements.
\begin{theorem}[Finite-horizon structural prediction]
\label{thm:prediction}
On a prediction region $\Omega$, suppose the required spectral coefficients are estimated within $\eps_a$, the arithmetic radius within $\eps_\rho$, and the Green profile within $\eps_G$.  If $\rho\le\rho_{\max}$ and $G\le G_{\max}$, then
\begin{equation}
\sup_{\Omega}|\widehat R-R|
\le \eps_a+G_{\max}\eps_\rho+\rho_{\max}\eps_G+\eps_\rho\eps_G.
\label{eq:prediction-bound}
\end{equation}
If the excess loss over the exact computation is $\cL-\cL_*=\Gamma(R)$ for a link function $\Gamma$ with Lipschitz constant $\ell_\Gamma$, estimated within $\eps_\Gamma$, then $\sup_\Omega|\widehat{\cL}-\cL|\le\eps_\Gamma+\ell_\Gamma\sup_\Omega|\widehat R-R|$.
\end{theorem}
No held-out loss exponent appears in the predictor (Green terms: \cref{app:green-estimation}).
\begin{theorem}[No assumption-free infinite extrapolation]
\label{thm:no-extrapolation}
Any finite positive monotone spectral prefix admits continuations with different regularly varying exponents.  Likewise, two transport sequences can agree through depth $D_0$ and have arbitrarily different later Green growth.  Hence finite structural measurements cannot certify an unbounded asymptotic law without a quantitative continuation class.
\end{theorem}
An exponent error $\delta_p$ costs $\delta_p\log H$ in log error when extrapolating by a factor $H$ (\cref{fig:forecast-appendix}).

\begin{figure}[!t]
\centering
\includegraphics[width=0.96\linewidth]{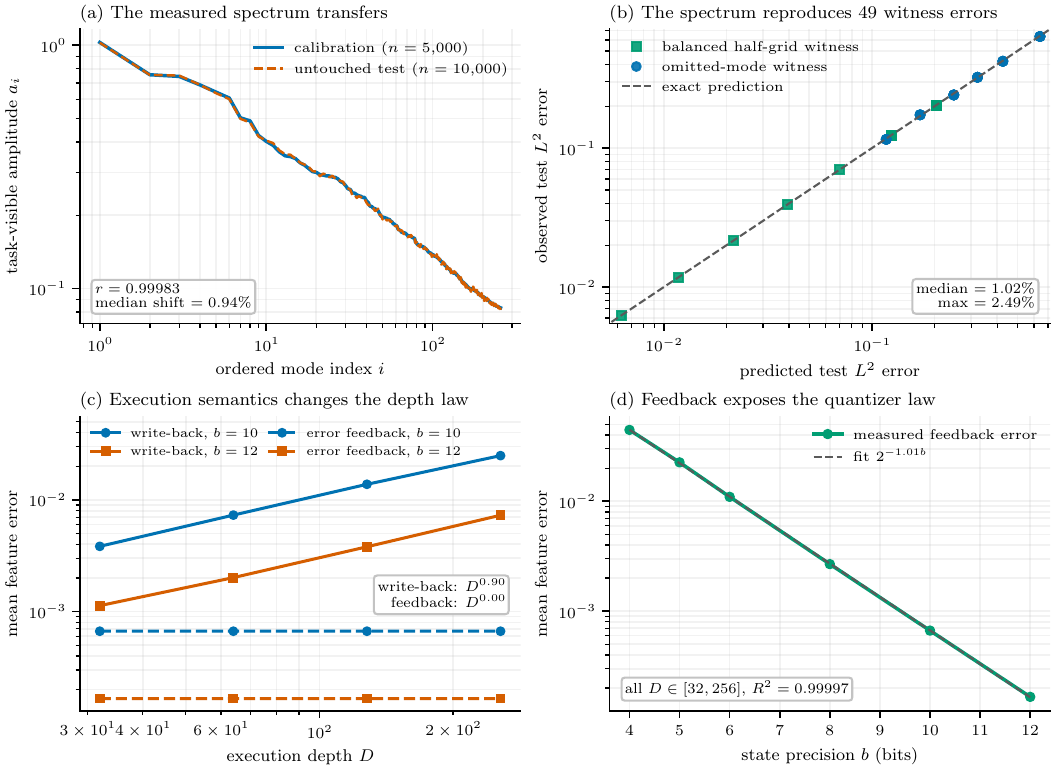}
\caption{\textbf{Measured neural structure transfers to test data and sets the
execution law.} (a) The calibration spectrum reproduces on untouched test data. (b) It
reproduces all 49 registered witness errors over depth and library size without fitting a held-out
exponent; the probes change with $(D,M)$ and their selected routes are idle, so (b) tests spectral transfer. (c) At a common write grid, changing only execution semantics yields growing write-back (solid lines) and
bounded feedback (dashed lines) laws; color and marker give the grid ($10$ or $12$ bits), and feedback keeps an FP32 accumulator and an additional FP32 carry. (d) Feedback isolates the $2^{-1.01b}$ quantizer law.}
\label{fig:neural-bridge}
\end{figure}

\section{A pretrained neural bridge:\newline measure structure, then predict scaling}
\label{sec:experiments}

We test spectral prediction on a fixed neural computation with orthogonal output modes, as in the separated setting.  An ImageNet-pretrained ResNet-18 supplies $512$-dimensional CIFAR-10 features; a deterministic blur/downsample transformation gives the degraded view.  On $40{,}000$ examples we fit one ridge residual operator $A$ mapping centered degraded features to the clean-minus-degraded residual, together with a clean-feature linear classifier.  The singular expansion $A=U\diag(s_i)V^\top$, with input directions $u_i$ (columns of $U$) and output directions $v_i$ (columns of $V$) for row features $x\mapsto xA$, gives routed rank-one operations
\begin{equation}
g_i(x)=s_i\langle x-\mu,u_i\rangle v_i,
\qquad
a_i=s_i\left(\E\langle X-\mu,u_i\rangle^2\right)^{1/2},
\label{eq:measured-neural-modes}
\end{equation}
where $X$ is a degraded feature with mean $\mu$.  The $a_i$ are task-visible $L^2$ amplitudes, not singular values.  Depth-$D$ routes add $g_{i_k}/D$ at each step as in \eqref{eq:spectral-write}, with $q=2$.  We order $256$ modes on $5{,}000$ calibration examples, disjoint from the $40{,}000$, and evaluate every prediction on $10{,}000$ untouched test examples.

\paragraph{The measured profile transfers.}
The calibration and test spectra have Pearson correlation $0.99983$; the median and maximum relative amplitude shifts are $0.94\%$ and $3.36\%$ (\cref{fig:neural-bridge}a).  A power fit over modes $32$--$256$ gives about $i^{-0.55}$, but its slope depends on the window, so we predict from the measured profile.

\paragraph{The spectrum transfers across the depth--library grid.}
For every $D,M\in\{4,8,16,32,64,128,256\}$, we use two candidate probes motivated by the lower-bound constructions in \cref{thm:exact-spectral}: an omitted-mode vertex (when available) and a balanced half-grid target.  Before any test error is computed, we register the one with the larger calibration error.  Calibration amplitudes set routes and predictions; realized errors use test amplitudes.  Across all $49$ cells, the median and maximum relative errors are $1.02\%$ and $2.49\%$, with log-scale correlation $0.99992$ (\cref{fig:neural-bridge}b); no test-grid loss fits a joint exponent.  The selected routes are idle, and the targets change with $(D,M)$; the grid tests transfer of the spectrum (\cref{fig:bridge-maps}).

\paragraph{Fixed targets on unseen resource cells.}
We hold each of \FullTargetN{} targets, a coefficient vector $\lambda$ over the modes, fixed for all $(D,M)$, and use disjoint images for the profile, the fitted baselines and the test errors.  The measured and fitted-power-spectrum predictors share target coefficients and route counts. Additive, maximum and product fits use resource coordinates and validation errors; these are different-information comparisons.  The modes are separated, as in the theory; interacting operations are tested below.  The modular split fits \FullModTrain{} cells on every third diagonal and scores the other \FullModHold{}; the joint corner scores the \FullCornerHold{} cells with $D,M\ge\FullUpperD$.  The measured profile has the smallest pooled median error on both, \FullProfileMedian\% and \FullCornerGramMedian\%, against \FullSpectrumMedian\% and \FullCornerSpectrumMedian\% for the power-law spectrum and at least \FullProfileMaxMedian\% for the resource laws (\cref{tab:decision-prediction}), although the power-law fit wins on \FullSpectrumWins{} targets.
\paragraph{Execution semantics changes the observed exponent.}
We fix a $32$-mode balanced target, its route, the features, operator and quantizer range, and change only the arithmetic at a common write grid. For $D\ge32$, write-back feature error scales as $D^{0.901}$ at $10$ bits and $D^{0.899}$ at $12$ bits, with $R^2>0.999$, slightly slower than the linear growth of the robust envelope $D\rho$, which its aggregate error stays below (\cref{fig:bridge-envelope}); feedback, with an FP32 accumulator and carry, is depth-independent (\cref{fig:neural-bridge}c). Averaged over $D\in[32,256]$, $E_{\rm EF}\propto2^{-1.011b}$ ($R^2=0.99997$), the $2^{-b}$ law of a uniform $b$-bit grid ($\kappa=1$) without the depth factor (\cref{fig:neural-bridge}d).  Charging the carry reverses the comparison, consistent with \cref{prop:storage}: at equal persistent storage write-back has the smaller error in all \MeasuredPairs{} bit-packed comparisons of equal storage, and in all \FullNativeStrict{} native ones, whose feedback arms clip and so fall outside the proposition (\cref{sec:full-native,app:strict-storage}).

\paragraph{Interacting operations.}
When overlapping operations read the same input, a Gram matrix captures their interaction: for \FullDictAtoms{} rank-one operations learned on disjoint shards, it predicts fixed-route errors with median relative error \FullDictGram\%, against \FullDictDiag\% for the separated spectrum (\cref{sec:full-fixed,app:overlapping-operations}).  When each operation reads the previous output, order also matters.  For libraries of \WRBlocks{} and \WSBlocks{} pretrained ResNet-101 and ResNet-152 bottleneck blocks (stage~3), in FP32 and W8A8, the balanced order of \cref{thm:interacting} beats the blocked order for every fixed target with the full library at $D=64,128$, and every fixed target lies below $\Delta_a$ itself (computed from calibration amplitudes), beyond what \cref{thm:interacting} guarantees; one omitted-block probe on ResNet-152 exceeds $\Delta_a$, by up to \WSExcessMax\% (\cref{fig:interacting-resnet,tab:resnet152-criteria}).

\paragraph{A quantized block.}
In a repeated, internally quantized ResNet-18 block, feedback with twice the persistent state lowers feature error but never improves accuracy over write-back, while the quantized reference itself degrades with depth, and the linearization behind \cref{thm:green} fails when activations cross quantization bins (\cref{sec:full-block,app:finite-jumps}).

\paragraph{Task geometry remains visible.}
The learned correction raises test accuracy from $82.15\%$ to $84.13\%$ (clean: $85.89\%$), while the execution intervention changes it by at most $0.049$ points: the task can ignore directions that feature distance sees (\cref{fig:bridge-task,app:experiments}).

\section{Related work and conclusion}
\label{sec:discussion}
\paragraph{Positioning.}
In kernel regression, eigenvalues and target alignment govern typical error as the number of samples grows \citep{BordelonCanatarPehlevan2020,CanatarBordelonPehlevan2021}; here the operations are fixed before the target, and their amplitudes give the worst-case error at finite depth and library size.  A closely related treatment is \citet{Soltanalian2026DepthPrecision}, which studies fixed-library depth--precision tradeoffs; our complementary mechanism is sequential, coupling finite-depth synthesis to semantics-dependent error transport.  The static geometry relates to metric entropy, widths, vector quantization and approximate Carath\'eodory theory \citep{KolmogorovTikhomirov1961,Pinkus1985,GrafLuschgy2000,GershoGray1992,OuSchenkelBolcskei2024,Barman2015,MirrokniEtAl2017ApproxCaratheodory,Tinarrage2026SharpApproxCaratheodory}; the execution law to compensated summation, sigma--delta shaping and error feedback in optimization \citep{Higham1993Summation,DaubechiesDeVore2003,Gunturk2003,KrahmerSaabWard2012,KarimireddyEtAl2019}, which supply the mechanism; we add its exact worst-case gain under time-varying transport (\cref{thm:green}) and storage accounting (\cref{prop:storage}); balanced routes use sum-up rounding \citep{Tijdeman1980,SagerBockDiehl2012} (\cref{app:scope}).

\paragraph{Conclusion.}
A universal exponent is not the central object of scaling laws.  It is the collection of task-visible profiles that determines which resource bottleneck is active.  The clipped Ces\`aro spectrum gives the exact depth--library frontier and bounds balanced interacting routes; Green mass and semivariation determine how arithmetic semantics changes it, storage accounting identifies conditions favoring write-back, and measured profiles predict held-out errors for fixed targets in the separated setting without fitting a loss exponent.  Finite measurements certify only a finite horizon, and predicting an arbitrary quantized network from isolated blocks remains open.

\section*{Reproducibility Statement}
The complete proofs, resource accounting and experimental methods are in the appendices. The accompanying code and results archive contains nine notebooks, numerical records, fixed configurations, checksums, figure-generation and numerical verification scripts, including Wolfram checks. The full neural-bridge run used one NVIDIA A100-SXM4-40GB. Numerical summaries can be recomputed from the saved records; complete GPU reruns require the public datasets, pretrained weights and regenerated intermediate artifacts; \cref{app:repro-details} gives data, splits, hashing and prespecification details.

\section*{AI Use Statement}
AI systems assisted literature discovery, proof exploration and adversarial review, code drafting, symbolic and finite-dimensional checks, selection of experimental comparisons, interpretation of saved results, and language editing.  Every included theorem has a complete human-readable proof (\cref{app:repro-details}).

\clearpage
\pdfbookmark[0]{Supplementary Material}{supplementary-material}
\begin{center}
{\Large\bfseries Supplementary Material\par}
\vspace{0.6em}
{\large\bfseries Scaling Laws for Quantized Neural Computation:\\
Geometry, Synthesis, and Execution\par}
\vspace{0.5em}
{\normalsize Kheer Sagar Patel and Mojtaba Soltanalian\par}
\end{center}
\vspace{0.5em}
\appendix
\section{Notation, resource semantics, and theorem scope}
\label{app:notation}

This appendix fixes the quantifiers and resource semantics used throughout the paper.  Several attractive but false scaling statements arise from silently changing one of these choices.

\subsection{Directed approximation and task quotients}

Let $(Y,d)$ be a pseudometric space. For nonempty $A,B\subset Y$,
\[
  \exc(A,B):=\sup_{a\in A}\inf_{b\in B}d(a,b)\in[0,\infty].
\]
The directed excess is appropriate when every ideal target must have an implementation approximation and extra implementation behaviors are harmless. The symmetric Hausdorff distance is $d_H(A,B)=\max\{\exc(A,B),\exc(B,A)\}$ and is appropriate when spurious reachable behaviors are themselves a risk.

If a task observes $\mathcal O:Y\to Z$ with metric $d_Z$, define
$d_{\mathsf T}(y,y')=d_Z(\mathcal Oy,\mathcal Oy')$. Then, directly from the definitions,
\begin{equation}
  \exc_{d_{\mathsf T}}(A,B)=\exc_{d_Z}(\mathcal OA,\mathcal OB).
  \label{eq:quotient-excess}
\end{equation}
Thus all widths may be formed after quotienting by task equivalence. We retain a pseudometric notation because the hidden trajectories may differ while their observed outputs coincide.

\subsection{Library, target, route, and arithmetic quantifiers}

The universal shared-library minimax game is
\begin{equation}
  \inf_{Q:\,|Q|\le M}
  \sup_{f^*\in\cA_\infty(\cU)}
  \inf_{f\in\cA_D(Q)} d_{\mathsf T}(f^*,f).
  \label{eq:quantifier-library}
\end{equation}
The library $Q$ is selected once, before the target.  The route or schedule may adapt to the target.  A target-adaptive code instead uses $\sup_{f^*}\inf_Q\inf_f$ and can be strictly easier; randomized libraries produce a third game.  The inequalities between these variants are recorded in \cref{app:library-variants}.

For robust arithmetic, the quantifiers are
\begin{equation}
  \inf_Q\sup_{f^*}\inf_{\text{route}}\sup_{\text{admissible primitive errors}}
  d_{\mathsf T}(f^*,\widehat f).
  \label{eq:quantifier-arithmetic}
\end{equation}
The exact lower arithmetic terms in \cref{thm:joint-exact} use a symmetric full-ball disturbance language, which permits the adversary to align a support direction with the structural residual.  Deterministic nearest rounding, stochastic rounding, or restricted vector quantizers define different primitive error sets and may have different two-sided laws.

\subsection{Resource dictionary}
\label{app:resource-dictionary}

\begin{center}
\begin{tabular}{ll}
\toprule
symbol & resource or structural quantity\\
\midrule
$D$ & number of sequential residual micro-layers / route decisions\\
$M$ & number of nonzero reusable operation modes in one universal library\\
$b_{\rm route}$ & route-address width, $\lceil\log_2(M+1)\rceil$ including the zero mode\\
$J$ & available neural mode width; finite and explicitly charged\\
$b_{\rm state}$ & state/arithmetic bit width under a declared quantizer\\
$\rho(b,J,\|\cdot\|)$ & actual primitive quantizer radius in the chosen state norm\\
$a_i$ & task-visible ordered operation amplitude\\
$G_D^{\semop}$ & endpoint amplification for the declared execution semantics\\
\bottomrule
\end{tabular}
\end{center}

Calling one tied block $D$ times spends $D$ route decisions but only one library entry; a network whose layers all have their own weights is the case $M=D$, with each operation used once.  The equality $M\simeq2^{b_{\rm route}}$ counts addressable modes, not the storage cost of their basis vectors or amplitudes.  If a coordinatewise quantizer has scalar error at most $\delta_b$ in dimension $J$, its global $\ell_q$ radius may be $J^{1/q}\delta_b$.  All arithmetic theorems use $\rho$ as the primitive and specialize to $2^{-\kappa b}$ only under an explicit quantizer model.  Error feedback also requires a carry; bounded-carry conclusions assume that the carry is represented at the declared radius and does not suffer an additional unmodeled write-back, and \cref{app:storage} charges its storage.

\subsection{Relation to fixed-library reachability}
\label{app:fixed-library-relation}

Fixed-library reachability asks how a declared operation family approaches its relaxed infinite-depth class and how finite arithmetic perturbs that approximation \citep{Soltanalian2026DepthPrecision}.  Shared-library scaling adds a distinct optimization layer: the reusable library itself is selected under a cardinality budget before the target is revealed.  The resulting quantifier order in \eqref{eq:quantifier-library} makes the depth-dependent library width $W_{D,M}^{\to}$ the relevant joint object.  The exact clipped-Ces\`aro law, neural lifting, Green identities, and structural prediction theorems specialize this joint object in progressively more concrete settings.  \Cref{app:scope} records the assumptions under which those specializations remain valid.

\subsection{Notation and definitions}
\label{app:notation-summary}

The main text and preceding appendix sections define notation locally as each object is introduced.  For reference, \cref{tab:glossary} collects the principal paper-specific quantities and derived objects used in the main results.  In \cref{sec:general}, an element of $Y$ can be a hidden trajectory, and its observation in $Z$ the final state $h_D$ or the logits $Wh_D$.

\begin{table}[!ht]
\centering\small
\setlength{\tabcolsep}{4pt}\renewcommand{\arraystretch}{1.06}
\caption{Notation and definitions for reachability, execution and prediction. Resource units and storage conventions are in \cref{app:resource-dictionary}. A target is also called a teacher, its weights $\lambda_i$ are also called occupations, and a witness is a target that attains a lower bound.}
\label{tab:glossary}
\begin{tabularx}{\linewidth}{@{}l>{\raggedright\arraybackslash}X@{}}
\toprule
Symbol & Definition \\
\midrule
$D,\ M,\ b,\ \rho$ & Depth (steps), library size (stored operations), bit width, and arithmetic radius (largest rounding error of the stored state). \\
$a_i,\ i_k$ & Task-visible amplitude of operation $i$ (decreasing in $i$), and the operation chosen at step $k$ by the route ($i_k=0$ is idle). \\
$w_k,\ r_k,\ u_k,\ A_k$ & Exact update of step $k$, feedback carry, local arithmetic disturbance, and transport (Jacobian of step $k$). \\
$Y,\mathcal O,Z,d_Z$ & Behavior space, observation map $\mathcal O:Y\to Z$, output space, and metric on outputs. Pulling back $d_Z$ gives the task pseudometric $d_{\mathsf T}$. \\
$\cA_\infty(\cU),\ \cA_\infty(Q),\ \cA_D(Q)$ & Full relaxed target class, relaxed class restricted to library $Q$, and behaviors reachable in $D$ steps using $Q$. \\
$h(Q),\ \pi_D^\to(Q),\ \bar\pi_D(Q)$ & Relaxed library defect, forward finite-depth synthesis cost, and reverse excess. Their definitions and bounds appear in \cref{thm:operational-sandwich}. \\
$W_D(Q),\ W_{D,M}^{\to}$ & Directed excess from the full target class to $\cA_D(Q)$ for fixed $Q$, and its infimum over libraries of at most $M$ operations. \\
$\eta_D,\ \bar\eta_D,\ \omega_{D,M}$ & Forward and reverse depth defects with the full operation family, and the optimal depth-$D$ library approximation to that family's depth-$D$ behaviors (\cref{app:corrected-triangle}). \\
$K_a,\ \Delta_a(D,M)$ & Weighted simplex of ideal spectral targets and its minimax distance to a depth-$D$, $M$-mode library grid in $\ell_1$. \\
$N_*(D,M),\ A_{q,n}$ & Required spectral prefix $\min\{2D,M+1\}$ and prefix norm $(\sum_{i\le n}a_i^q)^{1/q}$ for $1\le q<\infty$. \\
$P_j,\ C$ & Propagator $A_{D-1}\cdots A_j$ from time $j$ to the endpoint ($P_D=I$), and the terminal linear readout. \\
$G_D^{\WB}(C),\ G_D^{\EF}(C)$ & Green mass under write-back and adjoint semivariation with its terminal term under feedback (\cref{thm:green}). \\
$\gamma,\ L,\ \varepsilon$ & For interacting fields on the reachable region $K$, $\operatorname{Lip}_K(F_i)\le\gamma a_i$, $L=\gamma a_1$ and $\sup_K\|\widehat F_i-F_i\|\le\varepsilon$. The last bound covers internal weight and activation quantization. \\
$R(D,M,b),\ \widehat R(D,M,b)$ & Structural and arithmetic prediction $\Delta_a(D,M)+\rho(b)G_D^{\semop}$ and its estimate from measured profiles. \\
$\eps_a,\ \eps_\rho,\ \eps_G$ & Uniform estimation errors for the required spectral prefix, primitive radius and execution gain on the specified resource region. \\
\bottomrule
\end{tabularx}
\end{table}
\FloatBarrier

Loss is $\cL$; the slowly varying function $L(\cdot)$ of \cref{sec:spectral} enters the amplitude profile $a_i=i^{-p}L(i)$.

\subsection{Claims, assumptions and evidence}
\label{app:claims-map}
\Cref{tab:claims} lists, for each principal result, its assumptions, the evidence for it, and what it does not establish.

\begin{table}[!ht]
\centering\small
\setlength{\tabcolsep}{3.5pt}\renewcommand{\arraystretch}{1.02}
\begin{tabularx}{\linewidth}{@{}l>{\raggedright\arraybackslash}X>{\raggedright\arraybackslash}X>{\raggedright\arraybackslash}X@{}}
\toprule
Result & Assumptions & Evidence & Not established \\
\midrule
Thm.~\ref{thm:no-go}--\ref{thm:operational-sandwich} & library fixed before target & constructions (App.~\ref{app:nogo}) & -- \\
Thm.~\ref{thm:exact-spectral} & positive simplex, separated modes, $\ell_1$ error & exhaustive route enumeration on 24 random spectra; $\ell_2$ transfer tests in Sec.~\ref{sec:experiments} & exact $\ell_2$ frontier (threshold is spectrum-dependent) \\
Thm.~\ref{thm:neural-sandwich}--\ref{thm:state-neural} & separated writes; coordinate-wise nonlinear update & nonlinear simulation (App.~\ref{app:experiments}) & an exact finite-$q$ frontier beyond separated modes \\
Thm.~\ref{thm:interacting} & bounded Lipschitz residual fields; overlap and non-commutation allowed; internal quantization within $\varepsilon$ & \WSynRows{} synthetic routes; \WRBlocks{} and \WSBlocks{} pretrained W8A8 blocks (App.~\ref{app:closure}) & lower bound for a given library; certified constants for trained blocks; hard thresholds of order one \\
Thm.~\ref{thm:green}, Cor.~\ref{cor:residual-green} & fixed transport; bounded generator budget for the corollary & nonnormal cocycle; native and quantized feedback (App.~\ref{app:strict}) & exact nonlinear second moments \\
Thm.~\ref{thm:joint-exact}, Cor.~\ref{cor:useful-depth} & identity transport; full balls, exact carry; fixed write precision & mean-error references & equality for nearest rounding \\
Prop.~\ref{prop:storage} & fixed transport, nonzero readout, independent balls, non-overload, charged index range, $\rho(B)<\rho_c$ & nominal, packed and native buffer comparisons & worst case on actual trajectories \\
Sec.~\ref{sec:experiments} & fixed additive atoms or frozen residual blocks & Gram routing; library order (ResNet-101/152); hard-threshold example & an exact frontier for a given trained network \\
Thm.~\ref{thm:prediction}--\ref{thm:no-extrapolation} & profiles measured within $\eps$ on the region & held-out cells, extrapolation tests & unbounded extrapolation \\
\bottomrule
\end{tabularx}
\caption{Assumptions, evidence and limits of the principal results.}
\label{tab:claims}
\end{table}
\FloatBarrier

\section{No-go constructions and the shared-library width}
\label{app:nogo}

\subsection{A corrected finite-depth triangle}
\label{app:corrected-triangle}

Put $K=\cA_\infty(\cU)$, $B_D=\cA_D(\cU)$ and $C_{D,Q}=\cA_D(Q)\subseteq B_D$. Write $\eta_D=\exc(K,B_D)$, $\bar \eta_D=\exc(B_D,K)$, $\omega_{D,M}=\inf_{|Q|\le M}\exc(B_D,C_{D,Q})$ and $W_{D,M}=\inf_{|Q|\le M}\exc(K,C_{D,Q})$.  This sandwich passes through the full depth-$D$ class $B_D$; the operational sandwich of \cref{thm:operational-sandwich} (\cref{app:operational-sandwich}) passes instead through the relaxed class $\cA_\infty(Q)$ of one library.

\begin{proposition}[Corrected reachable-width sandwich]
\label{prop:corrected-width}
For every $D,M$ for which $\omega_{D,M}$ and $\bar \eta_D$ are finite,
\begin{equation}
  \max\{\eta_D,[\omega_{D,M}-\bar \eta_D]_+\}
  \le W_{D,M}
  \le \eta_D+\omega_{D,M}.
  \label{eq:corrected-width}
\end{equation}
If $C_{D,Q}\subseteq B_D\subseteq K$ for every $Q$, then
\begin{equation}
  \max\{\eta_D,\omega_{D,M}\}\le W_{D,M}
  \le \eta_D+\omega_{D,M}\le2\max\{\eta_D,\omega_{D,M}\}.
  \label{eq:nested-width}
\end{equation}
\end{proposition}

\begin{proof}
The upper bound applies the directed triangle inequality through $B_D$, then minimizes over libraries.  Since $C_{D,Q}\subseteq B_D$, distances to $C_{D,Q}$ dominate distances to $B_D$, giving $W_{D,M}\ge\eta_D$.  If $B_D\subseteq K$, restricting targets to $B_D$ also gives $W_{D,M}\ge\omega_{D,M}$.  Without $B_D\subseteq K$, the directed triangle inequality
$\omega_{D,M}\le \bar \eta_D+W_{D,M}$ yields, for finite $\omega_{D,M}$ and $\bar \eta_D$, only $W_{D,M}\ge[\omega_{D,M}-\bar \eta_D]_+$.  The reverse excess matters: take $K=\{0\}$, $B_D=\{0,1\}$, $C_{D,Q}=\{0\}$.  Then $\eta_D=0$, $\omega_{D,M}=1$, $W_{D,M}=0$, and $\bar \eta_D=1$.
\end{proof}
\subsection{Same marginals, different joint laws}
\label{app:no-go-construction}

In the decoupled readout, depth spends its resolution on two separate fine coordinates.  In the phase readout, the last library element also supplies a fractional phase, so depth and library size share one $(DM)^{-1/3}$ budget.

For $t\in[0,1]$, let $\varphi_t(s)=\ind_{[0,t]}(s)$ on $[0,1]$.  Then
\begin{equation}
  \|\varphi_t-\varphi_{t'}\|_{L^2}=|t-t'|^{1/2}.
  \label{eq:threshold-snowflake}
\end{equation}
Give $Y=\mathbb R^2\times L^2([0,1])$ the maximum product norm and take $K=\{(x,y,\varphi_t): x,y,t\in[0,1]\}$. Both systems draw from one shared library $Q\subset\{0,1\}^3\times[0,1]^2$. At steps $1,\dots,D-1$ add the three bits of each selected operation to counters $N_0,N_1,N_2$ initialized at zero. The last operation supplies its real coordinates $R,S$. Only the readout differs:

\begin{align}
 F_D^{\rm dec}
 &=\left(\frac{N_0}{D-1},R,
 \varphi_{(DN_1+N_2)/(D^2-1)}\right),
 \label{eq:dec-readout}\\
 F_D^{\rm ph}
 &=\left(\frac{N_0}{D-1},R,
 \varphi_{(N_1+S)/D}\right).
 \label{eq:phase-readout}
\end{align}
For either output set $\cA_D^j(Q)$, let $W_{D,M}^j=\inf_{|Q|\le M}\exc(K,\cA_D^j(Q))$. The marginals are $\eta_D^j=\exc(K,\cA_D^j(\cU))$ and $c_M^j=\inf_{|Q|\le M}\exc(K,\overline{\bigcup_{D\ge2}\cA_D^j(Q)})$.

\begin{theorem}[Strong marginal-to-joint no-go]
\label{thm:no-go-full}
For $D,M$ larger than fixed constants,
\[
  \eta_D^{\rm dec}\asymp \eta_D^{\rm ph}\asymp D^{-1},
  \qquad
  c_M^{\rm dec}\asymp c_M^{\rm ph}\asymp M^{-1},
\]
while
\begin{align}
 W_{D,M}^{\rm dec}&\asymp\max\{D^{-1},M^{-1}\},
 \label{eq:dec-joint}\\
 W_{D,M}^{\rm ph}&\asymp\max\{D^{-1},M^{-1},(DM)^{-1/3}\}.
 \label{eq:phase-joint}
\end{align}
\end{theorem}

\begin{proof}
At each of $D-1$ stages, choose one of eight three-bit patterns; independent choices realize all counter triples in $\{0,\ldots,D-1\}^3$.

For the decoupled system, reserve those patterns and use the remaining atoms as a uniform $R$-grid.  The $x$ mesh is $O(D^{-1})$.  The integer $DN_1+N_2$ ranges over $0,\ldots,D^2-1$, so the raw threshold mesh is $O(D^{-2})$ and, by \eqref{eq:threshold-snowflake}, the function error is $O(D^{-1})$.  The $y$ error is $O(M^{-1})$.  Conversely, the $x$ projection has at most $D$ values and the $y$ projection at most $M$ values, yielding lower bounds of order $D^{-1}$ and $M^{-1}$.

For the phase system, a final atom with metadata $(r_j,s_j)$ yields projected pairs
\[
  \left(r_j,\frac{n+s_j}{D}\right),\qquad0\le n<D.
\]
Thus at most $MD$ points cover the $(y,t)$ square.  Under
\[
 \rho((y,t),(y',t'))=\max\{|y-y'|,|t-t'|^{1/2}\},
\]
a radius-$\eps$ ball has Lebesgue area at most $4\eps^3$.  Covering the unit square gives $1\le4MD\eps^3$, hence $\eps\gtrsim(DM)^{-1/3}$.  Coordinate projections again yield $D^{-1}$ and $M^{-1}$ lower bounds.

For the upper bound, choose $m_1$ uniform $r$ centers and $m_2$ uniform phases, using $m_1m_2$ metadata pairs.  The $y$ error is $O(m_1^{-1})$.  The values
\[
 \frac{n+(b+1/2)/m_2}{D}=\frac{nm_2+b+1/2}{Dm_2}
\]
are midpoints of the $Dm_2$ equal subintervals, so threshold error is $O((Dm_2)^{-1/2})$.  Therefore
\[
 W_{D,M}^{\rm ph}\lesssim
 \max\{D^{-1},m_1^{-1},(Dm_2)^{-1/2}\},\qquad m_1m_2\lesssim M.
\]
An error $E$ requires $m_1\gtrsim E^{-1}$ and $m_2\gtrsim(DE^2)^{-1}$, hence $M\gtrsim(DE^3)^{-1}$.  Conversely choose $m_1\asymp(DM)^{1/3}$ and $m_2\asymp M/m_1$ when $D\le M^2$, and $m_1=M,m_2=1$ otherwise.  This proves \eqref{eq:phase-joint}.

With the full operation family, the $x$ projection forces $D^{-1}$ in both systems.  The decoupled threshold grid has $L^2$ error $O(D^{-1})$, while the phase system can choose $S$ to make $t$ exact; $R$ is exact.  Hence $\eta_D^j\asymp D^{-1}$.  At infinite depth, a fixed binary control sublibrary makes the counter readouts dense while $R$ still assumes at most $M$ values.  A uniform $R$ grid attains and requires $M^{-1}$, proving the library marginals.
\end{proof}

\begin{proof}[Proof of \cref{thm:no-go}]
The two systems in \cref{thm:no-go-full} have the common operation family, identical $D^{-1}$ and $M^{-1}$ marginals, and the two joint laws stated in \cref{thm:no-go}.  The main-text theorem is therefore an immediate specialization.
\end{proof}

The marginal rates therefore leave the joint law undetermined; only the rates coincide, and the full finite-resource profiles may differ.

\subsection{The operational sandwich}
\label{app:operational-sandwich}

Fix $Q$ with $\cA_\infty(Q)\subseteq\cA_\infty(\cU)$. Write $W_D(Q)=\exc(\cA_\infty(\cU),\cA_D(Q))$ and use the library and depth excesses $h(Q),\pi_D^{\to}(Q),\bar\pi_D(Q)$ of \cref{thm:operational-sandwich}.

\begin{proof}[Proof of \cref{thm:operational-sandwich}]
The upper bound is the directed triangle inequality through $\cA_\infty(Q)$. Because the restricted ideal class lies in the full ideal class, the supremum defining $W_D(Q)$ includes the one defining $\pi_D^{\to}(Q)$. Finally,
\[
h(Q)\le W_D(Q)+\bar\pi_D(Q)
\]
by the directed triangle inequality through $\cA_D(Q)$. When $h(Q)$ and
$\bar\pi_D(Q)$ are finite, this gives
\[
W_D(Q)\ge [h(Q)-\bar\pi_D(Q)]_+.
\]
If $\cA_D(Q)\subseteq\cA_\infty(Q)$, then $\bar\pi_D(Q)=0$ and
\[
W_D(Q)\ge\max\{h(Q),\pi_D^{\to}(Q)\}
\ge \frac12\bigl(h(Q)+\pi_D^{\to}(Q)\bigr).
\]
Taking infima yields \eqref{eq:infimal-coupling}.
\end{proof}

\subsection{When an additive law is justified}
\label{app:additive-return}

\begin{proposition}[Uniform common-library criterion]
\label{prop:additive-return}
Let
\[
\mathcal Q_M
=
\{Q\subseteq\mathcal U:\ |Q|\le M\},
\]
and assume
\[
\cA_D(Q)\subseteq\cA_\infty(Q)
\subseteq\cA_\infty(\mathcal U)
\qquad
\text{for all }Q\in\mathcal Q_M.
\]
Suppose there is a sequence $Q_M\in\mathcal Q_M$ such that, uniformly for
sufficiently large $D$ and $M$,
\[
h(Q_M)\le C_hM^{-\beta},
\qquad
\pi_D^{\to}(Q_M)\le C_\pi D^{-\theta},
\]
and every $Q\in\mathcal Q_M$ satisfies
\[
\max\{h(Q),\pi_D^{\to}(Q)\}
\ge
c\max\{M^{-\beta},D^{-\theta}\}.
\]
Then
\[
W_{D,M}
\asymp
\max\{M^{-\beta},D^{-\theta}\}
\asymp
M^{-\beta}+D^{-\theta}.
\]
\end{proposition}

\begin{proof}
For the selected library $Q_M$, the operational sandwich gives
\[
W_{D,M}
\le
h(Q_M)+\pi_D^{\to}(Q_M)
\le
C_hM^{-\beta}+C_\pi D^{-\theta}.
\]
For any $Q\in\mathcal Q_M$, the nesting assumption gives
\[
\operatorname{exc}
\bigl(
\cA_\infty(\mathcal U),\cA_D(Q)
\bigr)
\ge
\max\{h(Q),\pi_D^{\to}(Q)\}.
\]
Hence
\[
W_{D,M}
\ge
c\max\{M^{-\beta},D^{-\theta}\}.
\]
Combining the bounds and using
\[
\max\{x,y\}\le x+y\le2\max\{x,y\},
\qquad x,y\ge0,
\]
gives the result.
\end{proof}

\subsection{Task quotient and library variants}
\label{app:task-quotient}
\label{app:library-variants}

For $r(f,Q)=d(f,\cA_D(Q))$, compare the target-adaptive, randomized and deterministic games:
\[
 W_{\rm ad}=\sup_f\inf_Qr(f,Q),\quad
 W_{\rm mix}=\inf_\mu\sup_f\E_{Q\sim\mu}r(f,Q),\quad
 W_{\rm det}=\inf_Q\sup_fr(f,Q).
\]

Then $W_{\rm ad}\le W_{\rm mix}\le W_{\rm det}$ by moving infima outward.  Both inequalities can be strict: for $K=\{-1,+1\}$ and one-point libraries $\{-1\}$ or $\{+1\}$ under ordinary distance, the three values are $0,1,2$.  If the random library is revealed before the adversarial target, randomization gives no minimax benefit because expectation cannot improve the best deterministic worst case.

\section{Proof of the exact clipped-Ces\`aro theorem}
\label{app:exact-spectral}

We prove \cref{thm:exact-spectral} in three steps: compress the omitted tail, solve the fixed-library rounding game exactly, and optimize the first omitted index.  The argument is finite and constructive; closure of $K_a$ only permits limits of finite-support targets.  The occupation $\lambda_i$ of a target is its weight on mode $i$; the symbols $b_i$, $c$, $\tau$, $J$, $k$ and $h$ introduced below are local to this appendix.

\subsection{Tail compression}

Omitted modes cannot be approached at all, so the adversary places all omitted mass on the strongest omitted mode.

Order the selected amplitudes of $I$ as $b_1\ge\cdots\ge b_m>0$. Let $c=\max_{j\notin I}a_j$ ($c=0$ if there is no omission) and $\tau$ be the omitted occupation. Define

\begin{equation}
\mathrm{rad}_D(b;c)=
\sup_{\substack{\lambda_i\ge0,\ \tau\ge0\\\sum_i\lambda_i+\tau\le1}}
\min_{\substack{n_i\in\N_0\\\sum_i n_i\le D}}
\left[
\sum_{i=1}^m b_i\left|\lambda_i-\frac{n_i}{D}\right|+c\tau
\right].
\label{eq:fixed-game}
\end{equation}

\begin{lemma}[Tail compression]
\label{lem:tail-compression}
The covering radius of the fixed library $I$ equals $\mathrm{rad}_D(b;c)$.
\end{lemma}

\begin{proof}
For $x\in K_a$, write the selected occupations as $\lambda_i$ and the omitted total as $\tau=\sum_{j\notin I}\lambda_j$.  The omitted modes contribute
\[
  \sum_{j\notin I}a_j\lambda_j\le c\tau,
\]
yielding the radius upper bound.  Conversely, for any feasible $(\lambda,\tau)$, place all omitted occupation on an omitted coordinate attaining $c$; the $\ell_1$ errors add coordinatewise, giving equality in the supremum.
\end{proof}

\subsection{Exact fixed-library rounding radius}

\begin{theorem}[Fixed-library formula]
\label{thm:fixed-library}
For every $m,D\ge1$,
\begin{equation}
\boxed{
\mathrm{rad}_D(b;c)=c+\frac{1}{2D}
\sum_{i=1}^{\min\{m,2D\}}(b_i-c)_+.}
\label{eq:fixed-library-formula}
\end{equation}
\end{theorem}

\begin{proof}
\emph{Lower bound.}
Let
\[
  J=\{i\le\min(m,2D):b_i>c\},\qquad k=|J|.
\]
Choose
\[
  \lambda_i=\frac{1}{2D}\ind_{\{i\in J\}},
  \qquad
  \tau=1-\frac{k}{2D}.
\]
This is feasible.  For every integer $n_i\ge0$,
$|1/(2D)-n_i/D|\ge1/(2D)$.  Hence every depth grid point incurs error at least
\begin{align*}
 \frac{1}{2D}\sum_{i\in J}b_i+c\left(1-\frac{k}{2D}\right)
 &=c+\frac{1}{2D}\sum_{i\in J}(b_i-c)\\
 &=c+\frac{1}{2D}\sum_{i=1}^{\min(m,2D)}(b_i-c)_+.
\end{align*}

\emph{Upper bound.}  Floor every weight, then spend the remaining steps rounding up where this saves most; the worst case puts $2D$ coordinates exactly at half-steps.
For a feasible target set
\[
 t_i=D\lambda_i,
 \quad u=D\tau,
 \quad q_i=\lfloor t_i\rfloor,
 \quad f_i=t_i-q_i\in[0,1),
 \quad R=D-\sum_iq_i.
\]
Then $R\in\{0,\ldots,D\}$ and
\begin{equation}
  \sum_i f_i+u\le R.
  \label{eq:residual-budget-app}
\end{equation}
If $R=0$, every $f_i$ and $u$ vanishes.  Assume $R\ge1$.  We may round coordinate $i$ upward by choosing $z_i\in\{0,1\}$, with $\sum_i z_i\le R$.  For binary $z_i$,
\[
 |f_i-z_i|=f_i+z_i(1-2f_i).
\]
Thus the residual cost multiplied by $D$ is the affine function
\begin{equation}
 \widetilde L(z)=\sum_i b_i\bigl[f_i+z_i(1-2f_i)\bigr]+cu
 \quad\text{on}\quad
 \mathcal Z_R=\{z\in\{0,1\}^m:\sum_i z_i\le R\}.
 \label{eq:affine-rounding-cost}
\end{equation}
The vectors in $\mathcal Z_R$ are precisely the vertices of
\[
 P_R=\{p\in[0,1]^m:\sum_i p_i\le R\}.
\]
Because \eqref{eq:affine-rounding-cost} is affine,
\begin{equation}
 \min_{z\in\mathcal Z_R}\widetilde L(z)
 =\min_{p\in P_R}\widetilde L(p).
 \label{eq:integral-polytope}
\end{equation}
Extend $b_j=0$ for $j>m$, set $h=\max\{c,b_{2R}\}$, and choose
\[
  p_i=\frac{(b_i-h)_+}{2b_i},
\]
with $p_i=0$ if $b_i=0$.  At most $2R$ entries are nonzero and each is at most $1/2$, hence $p\in P_R$.  Direct expansion gives
\begin{align}
\widetilde L(p)
&=\frac12\sum_i(b_i-h)_+
  +\sum_i\min\{b_i,h\}f_i+cu
\notag\\
&\le\frac12\sum_i(b_i-h)_++hR,
\label{eq:threshold-candidate}
\end{align}
where \eqref{eq:residual-budget-app} and $c\le h$ were used.  If $h=c$, the right-hand side is
\[
 Rc+\frac12\sum_{i=1}^{\min(m,2R)}(b_i-c)_+.
\]
If $h=b_{2R}>c$, it is $\frac12\sum_{i=1}^{2R}b_i$, equal to the same expression after cancellation of $Rc$.  Therefore
\begin{equation}
 \min_z\widetilde L(z)
 \le Rc+\frac12\sum_{i=1}^{\min(m,2R)}(b_i-c)_+.
 \label{eq:R-round-bound}
\end{equation}
The right side is nondecreasing in the integer $R$: increasing $R$ by one adds $c$ plus at most two nonnegative half-increments.  It is therefore bounded by its value at $D$.  Divide by $D$ to obtain \eqref{eq:fixed-library-formula}.
\end{proof}

\paragraph{Constructive rounding.}
After flooring $D\lambda_i$, select up to $R$ coordinates with the largest positive reduction $b_i(2f_i-1)$ in \eqref{eq:affine-rounding-cost}.  This minimizes over binary increments to the floors and establishes the covering upper bound. The feasible upward moves form a uniform matroid: each chosen coordinate uses one of the $R$ remaining slots. For a single target the optimum may also round some counts down; the round-up rule is still worst-case optimal.

\subsection{Optimization over universal libraries}

Order the full spectrum as $a_1\ge a_2\ge\cdots$ and put $S_n=\sum_{i\le n}a_i$.

\begin{lemma}[First-omission formula]
\label{lem:first-omission}
Every library whose first omitted index is $k$ has radius
\begin{equation}
 F_k=a_k+\frac{1}{2D}\sum_{i=1}^{\min\{k-1,2D\}}(a_i-a_k).
 \label{eq:first-omission}
\end{equation}
For $k<2D$,
\begin{equation}
 F_{k+1}-F_k=\frac{2D-k}{2D}(a_{k+1}-a_k)\le0,
 \label{eq:first-difference}
\end{equation}
and for $k\ge2D$, $F_k=S_{2D}/(2D)$.
\end{lemma}

\begin{proof}
Equation~\eqref{eq:first-omission} is \cref{thm:fixed-library}: the selected amplitudes strictly above $a_k$ are exactly among $a_1,\ldots,a_{k-1}$.  Direct subtraction gives \eqref{eq:first-difference}.  If $k\ge2D$, all $a_k$ terms cancel, leaving $S_{2D}/(2D)$.
\end{proof}

\begin{proof}[Proof of \cref{thm:exact-spectral}]
The first omission has $k\le M+1$.  By \eqref{eq:first-difference}, pushing the first omission to the right cannot increase the radius before the plateau; after $k=2D$ the radius is constant.  Taking $k=M+1$ yields \eqref{eq:exact-frontier-a}.  The piecewise and clipped forms follow algebraically.  At $M=2D-1$, the first branch equals $S_{2D}/(2D)$; for a strictly decreasing spectrum, no smaller library saturates.
\end{proof}

\subsection{Sanity checks and edge cases}

Only idle is available at $M=0$, giving radius $a_1$. At $D=1$ the radius averages the two largest clipped amplitudes. Ties allow multiple optimal libraries. Zero-padding beyond finite width $J$ gives the same formula.

\section{Regular variation, critical corrections, and broader geometries}
\label{app:regular-variation}

Let $S_n=\sum_{i\le n}a_i$ and $\Psi(n)=S_n/n$.  The exact unrestricted depth law is $\Delta_a(D,\infty)=\Psi(2D)$.  This section records its asymptotic consequences.

\subsection{Karamata phases}

Assume $a_n=n^{-p}L(n)$ with $L$ slowly varying and $a_n$ eventually nonincreasing.

\begin{proof}[Proof of \cref{cor:regular-variation}]
For $0<p<1$, Karamata's sum theorem gives
\[
 S_n\sim\frac{n^{1-p}L(n)}{1-p}.
\]
Therefore
\[
 \Delta_a(D,\infty)
 =\frac{S_{2D}}{2D}
 \sim\frac{(2D)^{-p}L(2D)}{1-p}
 \sim\frac{2^{-p}}{1-p}D^{-p}L(D).
\]
If $p>1$, the monotone regularly varying sequence is summable and $S_{2D}\to S_\infty$, yielding $S_\infty/(2D)$.  At $p=1$, the integrated profile remains necessary:
\[
 S_n=H_L(n)=\sum_{i\le n}\frac{L(i)}{i},
\]
which gives \eqref{eq:critical-profile} exactly.
\end{proof}

The same proof covers $p=0$ whenever $L$ is decreasing to zero and Karamata's theorem applies: $S_n\sim nL(n)$ and the depth profile is slowly varying rather than algebraic.

\subsection{Critical examples}
\label{app:critical-examples}

The following examples illustrate why the critical theorem must retain $H_L$.

\begin{enumerate}[leftmargin=*,itemsep=2pt]
\item If $L(n)\to c>0$, then $H_L(n)\sim c\log n$ and
\[
 \Delta_a(D,\infty)\sim\frac{c\log(2D)}{2D}.
\]
\item If $L(n)=1/\log(e+n)$, then $H_L(n)\sim\log\log n$ and
\[
 \Delta_a(D,\infty)\sim\frac{\log\log(2D)}{2D}.
\]
\item If $L(n)=\log(n)^\beta$ with $\beta>-1$, then
\[
 H_L(n)\sim\frac{\log(n)^{\beta+1}}{\beta+1}.
\]
For $\beta=-1$, the correction is $\log\log n$.
\item If $L(n)=1/\log(e+n)^{1+\eta}$ with $\eta>0$, then $\sum_n L(n)/n<\infty$, so the nominal index $p=1$ is already in the summable $D^{-1}$ phase.
\end{enumerate}

\begin{figure}[t]
\centering
\includegraphics[width=.62\linewidth]{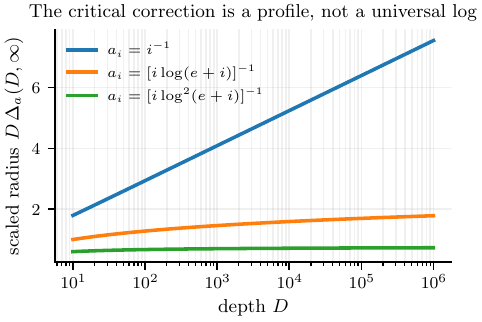}
\caption{\textbf{The critical index does not imply a universal logarithm.}  All curves have the nominal form $a_n=L(n)/n$, yet the exact depth error $H_L(2D)/(2D)$ exhibits $\log D/D$, $\log\log D/D$, and summable $D^{-1}$ behavior.  The contribution is to replace a brittle critical exponent statement by the integrated slowly varying profile.}
\label{fig:critical-appendix}
\end{figure}

\subsection{Finite-library crossovers}

From \eqref{eq:exact-piecewise}, the joint law is exact at every $(D,M)$.  For a regularly varying nonsummable spectrum and $M<2D$,
\[
 \Delta_a(D,M)=\frac{S_M+(2D-M)a_{M+1}}{2D}.
\]
If $0<p<1$ and $M/D\to\lambda\in(0,2)$, Karamata's theorem gives
\begin{equation}
 \Delta_a(D,M)
 \sim D^{-p}L(D)
 \left[
 \frac{\lambda^{1-p}}{2(1-p)}
 +\left(1-\frac\lambda2\right)\lambda^{-p}
 \right].
 \label{eq:joint-ray-constant}
\end{equation}
At $\lambda=2$, where the library saturates (\cref{thm:exact-spectral}), the bracket equals the unrestricted constant $2^{-p}/(1-p)$.  Thus the exact theorem yields not only exponents but ray-dependent constants throughout the joint scaling plane.

At the pure critical law $a_i\sim c/i$, balancing the library floor $M^{-1}$ with $(\log D)/D$ gives $D\asymp M\log M$ up to lower-order logarithms.  For $p>1$, balancing $M^{-p}$ with $D^{-1}$ gives $D\asymp M^p$.  These are saturation scales, not universal resource exchange rates.

\subsection{Hardy and Lorentz interpretation}

The map $a\mapsto\Psi$, with $\Psi(n)=n^{-1}\sum_{i\le n}a_i$, is the discrete
Hardy operator. For decreasing nonnegative sequences,
\[
\sup_{n\ge1}n^pa_n<\infty,\qquad 0<p<1,
\]
is equivalent to $a$ lying in weak-$\ell^{1/p}$ (the Lorentz space $\ell^{1/p,\infty}$) and implies
$\Psi(n)=O(n^{-p})$. Conversely, monotonicity gives $a_n\le\Psi(n)$, so a
Hardy bound controls the pointwise spectrum. At $p=1$, weak-$\ell^1$ control
alone yields at most the logarithmic envelope; strong $\ell^1$ membership gives
the summable $D^{-1}$ phase.

This interpretation is useful when no pure power exists: the depth law can be predicted directly from the measured Hardy profile without estimating an exponent.

\subsection{Beyond \texorpdfstring{$\ell_1$}{l1}}

For the diagonal weighted simplex in $\ell_q$, $1\le q<\infty$, define
\[
 \Delta_{q,J}(D,M)
 =\inf_{|I|\le M}\sup_{\lambda\in\Lambda_J}
 \inf_{n:\sum n_i\le D}
 \left(\sum_i a_i^q\left|\lambda_i-\frac{n_i}{D}\right|^q\right)^{1/q},
\]
where $\Lambda_J=\{\lambda\ge0:\sum_{i\le J}\lambda_i\le1\}$ and omitted coordinates are represented by $n_i=0$.  The exact $\ell_1$ equality does not transfer verbatim, because coordinate errors no longer add linearly, but \cref{thm:neural-sandwich} gives the two-sided profile, sharp up to constants,
\[
 \max\left\{a_{M+1},\frac{1}{2D}\left(\sum_{i\le\min(D,J)}a_i^q\right)^{1/q}\right\}
 \le\Delta_{q,J}(D,M)
 \le a_{M+1}+\frac{1}{D}\left(\sum_{i\le\min(D,M,J)}a_i^q\right)^{1/q}.
\]
For a routed dictionary $U$, the same $\ell_q$ law transfers when there are
resource-uniform constants
\[
0<m_U\le L_U<\infty
\]
such that, on every active coefficient subspace,
\[
m_U\|v\|_q
\le
\|Uv\|_Y
\le
L_U\|v\|_q.
\]
A Riesz basis gives this condition for $q=2$ when its Riesz bounds remain
uniform. Unconditionality alone does not imply the required $\ell_q$ norm
equivalence. For general correlated dictionaries, singular values alone are
insufficient: cancellation and coherent accumulation can change the
synthesis profile.

\Cref{app:overlapping-operations} measures these cross terms for fixed routes on learned, overlapping operations.

\paragraph{The exact threshold is norm-specific.}\label{app:l2-threshold}
In $\ell_1$, a library of $2D-1$ modes always saturates the frontier.  In $\ell_2$ the saturation point depends on the spectrum:
\begin{proposition}[Euclidean saturation depends on the spectrum]
\label{prop:l2-threshold}
Let $D=1$, $J=2$, $a_1\ge a_2>0$, and $K=\operatorname{conv}\{0,a_1e_1,a_2e_2\}$ with Euclidean error. The best one-mode library has covering radius $\max\{a_2,\tfrac12\sqrt{a_1^2+a_2^2}\}$, and the two-mode library has radius $\tfrac12\sqrt{a_1^2+a_2^2}$. Hence one mode saturates if and only if $a_2\le a_1/\sqrt3$, whereas in $\ell_1$ one mode ($=2D-1$) always saturates.
\end{proposition}
\begin{proof}
With library $\{a_1e_1\}$ the reachable points are $0$ and $a_1e_1$. The bisector $x_1=a_1/2$ splits $K$ into two polygons. The squared distance to the designated point is convex, so its maximum over each polygon is attained at a vertex. The vertices of the polygon nearest to $0$ are $0$, $a_2e_2$, $(a_1/2,0)$ and $(a_1/2,a_2/2)$, with distances $0$, $a_2$, $a_1/2$ and $\tfrac12\sqrt{a_1^2+a_2^2}$. The vertices of the polygon nearest to $a_1e_1$ are $(a_1/2,0)$, $a_1e_1$ and $(a_1/2,a_2/2)$, with distances at most $\tfrac12\sqrt{a_1^2+a_2^2}$. The library $\{a_2e_2\}$ leaves $a_1e_1$ at distance at least $a_1$, which is no smaller. With both modes, $K$ is a right triangle whose circumcenter $(a_1/2,a_2/2)$ lies in $K$, so the covering radius by its vertices is the circumradius $\tfrac12\sqrt{a_1^2+a_2^2}$. Finally, $a_2>\tfrac12\sqrt{a_1^2+a_2^2}$ if and only if $3a_2^2>a_1^2$. In $\ell_1$, \eqref{eq:exact-piecewise} gives $(a_1+a_2)/2$ for both libraries.
\end{proof}
For $a=(1,0.9)$ the radii are $0.9$ and $\sqrt{181}/20\approx0.673$. Exact rational vertex enumeration for $J,D\le3$ and $a_i=i^{-p}$ with $p\in\{0.5,1,2\}$ gives first saturating library size $2$ for $p=0.5$ and $1$ for $p\in\{1,2\}$ when $D=1$ and $J\in\{2,3\}$; for $D=2,3$ every case needs all $J$ modes, as in $\ell_1$, because $2D-1\ge J$. At $J=1$ there is only one mode. See \texttt{scripts/check\_l2\_threshold.py}. The general finite-$q$ rates follow from \cref{thm:neural-sandwich}; the exact Euclidean frontier remains open.

\section{Proofs for the neural lifting}
\label{app:neural-proofs}

The routed adapter of \cref{sec:neural} keeps a frozen source $s=(s_1,\ldots,s_J)$ of task features, $s_i=\varphi_i(x)$, and a writable residual state $y$.  Operation $i$ adds a multiple of its feature to coordinate $i$ of $y$; in the state-dependent version (\cref{app:state-dependent-proof}) it acts on $z_i=s_i+y_i$.  The proofs below compute the reachable endpoints of these routes and compare them with the relaxed targets.

\subsection{Exact spectral-write reachable geometry}
\label{app:neural-write}

Let $\Lambda_J=\{\lambda_i\ge0:\sum_{i=1}^J\lambda_i\le1\}$ and
$\mathcal N_{D,I}=\{n\in\N_0^I:\sum_{i\in I}n_i\le D\}$.

\begin{proposition}[Complete endpoint characterization]
\label{prop:neural-endpoints}
For the spectral-write architecture \eqref{eq:spectral-write}, the relaxed targets and the depth-$D$ reachable endpoints of a library $I$ are
\begin{align*}
 \cK^{\rm wr}_{J,a}
 &=\left\{x\mapsto\sum_{i=1}^J\lambda_i a_i\phi_i(x)e_i:\lambda\in\Lambda_J\right\},\\
 \cR^{\rm wr}_{D,I}
 &=\left\{x\mapsto\sum_{i\in I}\frac{n_i}{D}a_i\phi_i(x)e_i:n\in\mathcal N_{D,I}\right\},
\end{align*}
and the metric identity \eqref{eq:q-isometry} holds.
\end{proposition}

\begin{proof}
Each $A_i$ reads fixed $s_i$ and writes only $y_i$; hence $A_iA_j=0$ for all $i,j$.  Iterating the residual recursion therefore gives the count formula exactly.  Conversely, every admissible count vector is realized by a route word containing $n_i$ copies of each mode and zero operations for the remaining steps.

For the relaxed ODE $\dot h=\sum_i u_i(t)A_ih$, the source stream remains fixed and
$\dot y_i=a_i u_i(t)\phi_i(x)$.  Integration gives the occupation $\lambda_i=\int_0^1u_i(t)\,dt$, which belongs to $\Lambda_J$.  Each $\lambda\in\Lambda_J$ is realized by disjoint mode intervals of length $\lambda_i$; idle fills the rest.  Finally, Tonelli's theorem and $\|\phi_i\|_{L^q}=1$ give
\[
 \E\sum_i|a_i(\lambda_i-\mu_i)\phi_i(X)|^q
 =\sum_i a_i^q|\lambda_i-\mu_i|^q.
\]
\end{proof}

\begin{lemma}[Capped weighted remainder]
\label{lem:capped-remainder}
Let $w_1\ge\cdots\ge w_J\ge0$.  If $0\le r_i\le1/D$ and $\sum_i r_i\le1$, then
\begin{equation}
 \left(\sum_iw_i^q r_i^q\right)^{1/q}
 \le\frac1D\left(\sum_{i=1}^{\min(D,J)}w_i^q\right)^{1/q}.
 \label{eq:capped-remainder}
\end{equation}
\end{lemma}

\begin{proof}
Set $t_i=Dr_i$.  Then $0\le t_i\le1$, $\sum_i t_i\le D$, and $t_i^q\le t_i$.  Hence
\[
 \sum_iw_i^q t_i^q\le\sum_iw_i^qt_i.
\]
The right side is a linear functional over the capped simplex and is maximized by assigning unit mass to the largest $\min(D,J)$ weights.  Divide by $D^q$.
\end{proof}

\begin{proof}[Proof of \cref{thm:neural-sandwich}]
Fix a library $I$ with $|I|\le M$.  If $M<J$, some $j\le M+1$ is absent.  The ideal teacher $a_j\phi_j e_j$ has distance at least $a_j\ge a_{M+1}$ from every predictor using $I$, proving the library lower bound.

Use the half-grid teacher: $\lambda_i=1/(2D)$ for $i\le m=\min(D,J)$, zero otherwise.  It is feasible because $m/(2D)\le1/2$.  Every pure coefficient is $n_i/D$, so $|1/(2D)-n_i/D|\ge1/(2D)$.  The metric identity gives the depth lower bound $A_{q,m}/(2D)$.

For the upper bound choose the first $\min(M,J)$ modes.  Given $\lambda$, set $n_i=\lfloor D\lambda_i\rfloor$ on the library.  The count sum is at most $D$.  The omitted tail has norm
\[
 \left(\sum_{i>M}a_i^q\lambda_i^q\right)^{1/q}
 \le a_{M+1}\|\lambda_{I^c}\|_q
 \le a_{M+1}\|\lambda\|_1
 \le a_{M+1}.
\]
The retained remainders $r_i=\lambda_i-n_i/D$ satisfy \cref{lem:capped-remainder} with at most $\min(M,J)$ coordinates, giving $A_{q,\min(D,M,J)}/D$.  The triangle inequality completes the proof.
\end{proof}

\begin{proof}[Proof of the phase law \eqref{eq:q-phase}]
For $a_i\asymp i^{-p}$, integral comparison yields
\[
 A_{q,n}\asymp
 \begin{cases}
 n^{1/q-p},&pq<1,\\
 (\log(1+n))^{1/q},&pq=1,\\
 1,&pq>1.
 \end{cases}
\]
For $D\le M$, both use $A_{q,\min(D,J)}$.  If $M<D$, the rounding term uses $A_{q,M}/D$.  In the subcritical case,
\[
 \frac{A_{q,M}}D\asymp M^{-p}\frac{M^{1/q}}D\le M^{-p},
\]
and the corresponding critical and supercritical terms are also bounded by the maximum of the library floor and $\Psi_{p,q}(D)$.  The two lower witnesses give the reverse bound.
\end{proof}

\subsection{State-dependent residual architecture}
\label{app:state-dependent-proof}

With $z_i=s_i+y_i$, mode $i$ multiplies $z_i$ by $1+a_i/D$ and leaves all other coordinates fixed. Thus

\begin{equation}
 y_{D,i}(x)=\phi_i(x)\left[\left(1+\frac{a_i}{D}\right)^{n_i}-1\right].
 \label{eq:state-discrete-endpoint}
\end{equation}
The relaxed ODE is $\dot z_i=a_i u_i(t)z_i$, giving
\begin{equation}
 y_{\lambda,i}(x)=\phi_i(x)(e^{a_i\lambda_i}-1).
 \label{eq:state-relaxed-endpoint}
\end{equation}

For $0\le z\le1$,
\begin{equation}
 0\le z-\log(1+z)\le\frac{z^2}{2}.
 \label{eq:log-euler}
\end{equation}
Also, for $0\le a\le1$ and every integer $n$,
\begin{equation}
 \left|e^{a/(2D)}-\left(1+\frac aD\right)^n\right|
 \ge (2-\sqrt e)\frac aD.
 \label{eq:half-grid-state}
\end{equation}
For $0<a/D\le1$ the exponential lies between the $n=0$ and $n=1$ candidates. Dividing their gaps by $a/D$ gives an increasing first gap and a decreasing second gap, bounded below by $1/2$ and $2-\sqrt e$, respectively. At $a=0$ the bound is immediate.

\begin{proof}[Proof of \cref{thm:state-neural}]
For the omitted-mode teacher with $\lambda_j=1$, every predictor using a library missing $j$ has zero in that coordinate, while the target magnitude is $e^{a_j}-1\ge a_j$, giving the library lower bound.  For the balanced teacher $\lambda_i=1/(2D)$ on the leading $m=\min(D,J)$ modes, \eqref{eq:half-grid-state} gives coordinate gap at least $c_0a_i/D$, hence $c_0A_{q,m}/D$.

For the upper bound set $N=\min(D,M,J)$, choose the first $\min(M,J)$ modes, and take $n_i=\lfloor D\lambda_i\rfloor$.  Tail truncation costs at most $e^{a_1}a_{M+1}$ because $e^{a_i\lambda_i}-1\le e^{a_1}a_i\lambda_i$.  The difference between $e^{a_i\lambda_i}$ and $e^{a_in_i/D}$ is at most $e^{a_1}a_i(\lambda_i-n_i/D)$, so \cref{lem:capped-remainder} gives $e^{a_1}A_{q,N}/D$.

Finally compare exact flow at $n_i/D$ with the discrete multiplier.  By \eqref{eq:log-euler},
\begin{align*}
0&\le e^{a_in_i/D}-\left(1+\frac{a_i}{D}\right)^{n_i}\\
&\le e^{a_1}\frac{n_ia_i^2}{2D^2}.
\end{align*}
The $\ell_q$ norm is at most the $\ell_1$ norm, and
$\sum_i n_ia_i^2\le a_1^2D$.  Therefore the Euler-flow defect is at most $e^{a_1}a_1^2/(2D)\le e^{a_1}(a_1/2)A_{q,N}/D$.  Summing the three terms gives \eqref{eq:state-neural-bound}.
\end{proof}

\subsection{Singular spectrum, nonlinear branches, and decoders}

The rows of $W_a=[\diag(a),\diag(a)]$ are orthogonal, so the singular values of $W_a$ are $\sqrt{2}a_i$. The routed branch writes row $i$ back to coordinate $i$. ReLU, exact GELU and SiLU all satisfy $\sigma(t)-\sigma(-t)=t$ (for GELU and SiLU the two activation gates sum to one). Thus the two-unit branch $a_i e_i[\sigma(s_i+y_i)-\sigma(-s_i-y_i)]$ implements this write exactly. A linear readout satisfying the uniform dictionary bounds of \cref{app:regular-variation} rescales both radii by factors in $[m_U,L_U]$; a readout that maps a mode to zero removes that mode's lower witness.

\begin{figure}[t]
\centering
\includegraphics[width=.49\linewidth]{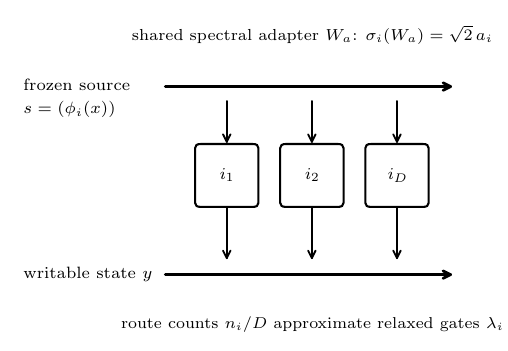}\hfill
\includegraphics[width=.49\linewidth]{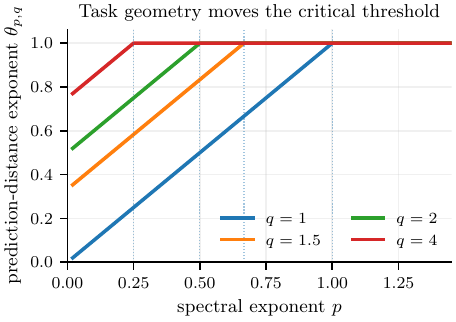}\hspace*{.25em}
\caption{\textbf{Architecture and task geometry behind the neural lifting.}  Left: a shared spectral adapter is reused by routed micro-layers, so route counts implement empirical occupations of its singular modes.  Right: the exponent $\theta_{p,q}$ of $\Psi_{p,q}(D)$ in \eqref{eq:q-phase} as a function of spectral decay for several task norms; the phase boundary moves from $p=1$ to $p=1/q$.}
\label{fig:neural-appendix}
\end{figure}

\begin{figure}[t]
\centering
\includegraphics[width=.60\linewidth]{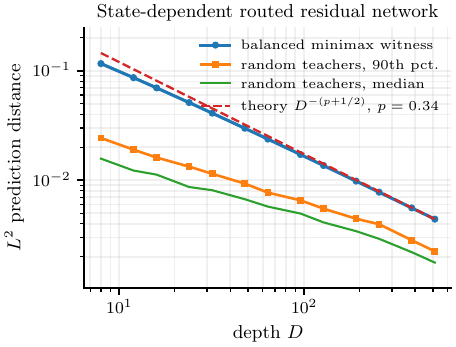}\hspace*{.25em}
\caption{\textbf{Controlled simulation of the actual state-dependent routed recursion.}  The balanced minimax teacher follows the theorem-predicted $L^2$ phase for $a_i=i^{-0.34}$; random relaxed teachers are typically easier.  This plot validates the nonlinear Euler-flow lifting rather than only the linear weighted simplex.}
\label{fig:neural-sim-appendix}
\end{figure}

\subsection{Loss transfer}

If $c\,d(f,f^\star)^s\le\cL(f;f^\star)-\cL(f^\star;f^\star)\le C\,d(f,f^\star)^s$ uniformly, monotonicity through the minimax operations yields $c\Delta_d^s\le\mathfrak E_{\cL}\le C\Delta_d^s$, where $\mathfrak E_{\cL}$ is the worst-case excess loss. Setting $q=s=2$ gives the squared-loss rates in \cref{sec:neural}.

\subsection{Finite width and fixed teachers}
At fixed $J$ and $D\ge J$, $A_{q,\min(D,J)}=A_{q,J}$, so the depth term decays as $D^{-1}$. A library with $M<J$ retains the floor $a_{M+1}$. Subcritical scaling thus requires growing width or an infinite-dimensional model. Minimax witnesses vary with depth or library; fixed rational occupations can align exactly along a subsequence of depths. Rates for one fixed source under a distribution or a small random perturbation of its occupations remain open. \Cref{fig:neural-sim-appendix} compares the state-dependent balanced and random teachers.

\section{Proofs for semantics-conditioned execution}
\label{app:execution-proofs}

This appendix proves the exact Green-operator identities and the fixed-horizon residual bounds used in \cref{sec:execution}.  The distinction between a \emph{primitive error language}, the set of admissible local disturbances, and the resulting endpoint error is essential: every formula below is indexed by the admissible disturbance set and the output norm.

\subsection{A support-function identity}

The worst case aligns every disturbance with one common output direction; this is why a sum of separate norms only bounds the gain from above.

For linear $B_j:U_j\to Y$ between finite-dimensional normed spaces with $Y\ne\{0\}$, write $h_K(\eta)=\sup_{z\in K}\operatorname{Re}\langle\eta,z\rangle$ for the support of a nonempty compact set.

\begin{lemma}[Independent uncertainty cells]
\label{lem:support-product}
For arbitrary compact $K_j$,
\begin{equation}
 \sup_{z_j\in K_j}\left\|\sum_{j=1}^{m}B_jz_j\right\|_Y
 =\sup_{\|\psi\|_{Y^*}=1}\sum_{j=1}^{m}h_{K_j}(B_j^*\psi).
 \label{eq:support-product}
\end{equation}
If $K_j=\rho_j B_{U_j}$, the right side is
$\sup_{\|\psi\|_*=1}\sum_j\rho_j\|B_j^*\psi\|_*$.  More generally, for an arbitrary compact joint uncertainty set $K\subset\bigoplus_jU_j$ and $Bz=\sum_jB_jz_j$,
\begin{equation}
 \sup_{z\in K}\|Bz\|_Y
 =\sup_{\|\psi\|_{Y^*}=1}h_K(B^*\psi).
 \label{eq:support-joint}
\end{equation}
\end{lemma}

\begin{proof}
Norm duality and commutation of suprema give
\begin{align*}
 \sup_{z_j\in K_j}\left\|\sum_jB_jz_j\right\|_Y
 &=\sup_{z_j\in K_j}\sup_{\|\psi\|_*=1}
   \operatorname{Re}\left\langle\psi,\sum_jB_jz_j\right\rangle\\
 &=\sup_{\|\psi\|_*=1}\sum_j\sup_{z_j\in K_j}
   \operatorname{Re}\langle B_j^*\psi,z_j\rangle,
\end{align*}
which is \eqref{eq:support-product}.  The joint-set identity is the same argument without factorizing the inner supremum.
\end{proof}

\subsection{Exact write-back and error-feedback gains}

Consider
\begin{equation}
 e_{k+1}=A_ke_k+u_k,\qquad e_0=0,\qquad k=0,\ldots,D-1,
 \label{eq:app-error-recursion}
\end{equation}
With $P_j=A_{D-1}\cdots A_j$ and $P_D=I$, the terminal readout is

\begin{equation}
 Ce_D=\sum_{j=1}^{D}CP_ju_{j-1}.
 \label{eq:endpoint-expansion}
\end{equation}

\begin{proof}[Proof of \cref{thm:green}: write-back]
Under $\|u_k\|\le\rho$, apply \cref{lem:support-product} to $B_j=CP_j$ and divide by $\rho$.  This gives \eqref{eq:green-wb} exactly.  The familiar estimate
\[
 \max_j\|CP_j\|\le G_D^{\WB}(C)\le\sum_j\|CP_j\|
\]
is generally strict on the right because all blocks must be tested against one common terminal covector.
\end{proof}

For first-order error feedback, let
\begin{equation}
 u_k=r_k-r_{k+1},\qquad r_0=0,\qquad \|r_j\|\le\rho.
 \label{eq:carry-model}
\end{equation}
The carries range independently over their balls, as in \cref{thm:green}.  Reindexing \eqref{eq:endpoint-expansion} gives
\begin{equation}
 e_D=-r_D+\sum_{j=1}^{D-1}(P_{j+1}-P_j)r_j.
 \label{eq:abel-proof}
\end{equation}

\begin{proof}[Proof of \cref{thm:green}: error feedback]
Apply \cref{lem:support-product} to the coefficient blocks
$C(P_{j+1}-P_j)$, $1\le j\le D-1$, and $-C$ for $r_D$.  This gives \eqref{eq:green-ef}.  For full-state observation, the terminal contribution equals one for every dual unit covector, hence
\[
 G_D^{\EF}=1+\sup_{\|\psi\|_*=1}\sum_{j=1}^{D-1}
 \|(P_{j+1}-P_j)^*\psi\|_*.
\]
Thus uniform robust feedback gain is equivalent to uniform adjoint semivariation.  For a general readout $C$, the exact formula is the joint supremum in \eqref{eq:green-ef}; it need not equal $\|C\|$ plus a separately maximized variation term.
\end{proof}

\paragraph{Other risk functionals.}
With a total $\ell_1$ disturbance budget, the gain is $\max_j\|CP_j\|$.  In Hilbert spaces, an $\ell_2$ energy budget gives
\begin{align}
 (G_{D,2}^{\WB})^2
 &=\left\|\sum_{j=1}^{D}CP_jP_j^*C^*\right\|,\label{eq:wb-gramian}\\
 (G_{D,2}^{\EF})^2
 &=\left\|CC^*+\sum_{j=1}^{D-1}C(P_{j+1}-P_j)(P_{j+1}-P_j)^*C^*\right\|.
 \label{eq:ef-gramian}
\end{align}
These endpoint controllability Gramians describe energy-bounded disturbances. \Cref{lem:second-moment} treats stochastic disturbances.

Bounded propagators alone do not bound the feedback gain: for scalar $P_j=(-1)^{D-j}$, every propagator has norm one but $G_D^{\EF}=\Theta(D)$; this alternating sequence has $H_{D,k}=-2D$ and therefore violates \eqref{eq:app-fixed-horizon} below. Rounding the carry introduces a separate write-back contribution, quantified below.

\subsection{Fixed-horizon residual refinement}

Assume
\begin{equation}
 A_{D,k}=I+\frac{H_{D,k}}D,\qquad
 V_D=\frac1D\sum_{k=0}^{D-1}\|H_{D,k}\|\le V,
 \qquad
 \alpha_D=\max_k\frac{\|H_{D,k}\|}{D}\le\alpha<1.
 \label{eq:app-fixed-horizon}
\end{equation}
We call $H_{D,k}$ the generators of the steps.  Write $P_{D,j}=A_{D,D-1}\cdots A_{D,j}$.

\begin{lemma}[Product, inverse, and increment bounds]
\label{lem:residual-products}
Under \eqref{eq:app-fixed-horizon},
\begin{align}
 \|P_{D,j}\|&\le e^V,\label{eq:forward-product-bound}\\
 \|P_{D,j}^{-1}\|&\le e^{V/(1-\alpha)},\label{eq:inverse-product-bound}\\
 P_{D,j+1}-P_{D,j}&=-\frac1D P_{D,j+1}H_{D,j}.
 \label{eq:path-increment}
\end{align}
\end{lemma}

\begin{proof}
Submultiplicativity and $1+x\le e^x$ give
\[
 \|P_{D,j}\|\le\prod_{k=j}^{D-1}\left(1+\frac{\|H_{D,k}\|}{D}\right)
 \le\exp\!\left(\frac1D\sum_{k=j}^{D-1}\|H_{D,k}\|\right)\le e^V.
\]
Because $\|H_{D,k}/D\|\le\alpha<1$, the Neumann series gives
\[
 \left\|\left(I+\frac{H_{D,k}}D\right)^{-1}\right\|
 \le\frac1{1-\|H_{D,k}\|/D}
 \le\exp\!\left(\frac{\|H_{D,k}\|/D}{1-\alpha}\right).
\]
Multiplication yields \eqref{eq:inverse-product-bound}.  Finally,
$P_{D,j}=P_{D,j+1}(I+H_{D,j}/D)$, proving \eqref{eq:path-increment}.
\end{proof}

\begin{proof}[Proof of \cref{cor:residual-green}]
The write-back upper bound follows from \eqref{eq:green-wb} and \eqref{eq:forward-product-bound}.  For the lower bound, for every dual unit covector $\psi$,
\[
 \|P_{D,j}^*\psi\|_*
 \ge \|P_{D,j}^{-*}\|^{-1}\|\psi\|_*
 \ge e^{-V/(1-\alpha)}.
\]
Summing gives the stated linear lower bound.

For error feedback, \eqref{eq:path-increment} and \eqref{eq:forward-product-bound} imply
\begin{align*}
 \sum_{j=1}^{D-1}\|(P_{D,j+1}-P_{D,j})^*\psi\|_*
 &\le\frac{e^V}{D}\sum_{j=1}^{D-1}\|H_{D,j}\|\,\|\psi\|_*\\
 &\le e^VV.
\end{align*}
The terminal carry gives the lower bound $G_D^{\EF}\ge1$.
\end{proof}

Nonnormal and noncommuting generators are allowed. A width-dependent budget $V(W)$ introduces the width-dependent factor $e^{V(W)}$.

\subsection{Nonlinear residual networks}
\label{app:nonlinear-execution}

For $x_{k+1}=x_k+F_{D,k}(x_k)/D$ let $e_k=\widetilde x_k-x_k$. Continuous differentiability on the segment from $x_k$ to $\widetilde x_k$ gives

\begin{equation}
 e_{k+1}=\left(I+\frac1D\bar H_{D,k}\right)e_k+u_k,
 \qquad
 \bar H_{D,k}=\int_0^1J F_{D,k}(x_k+t e_k)\,dt.
 \label{eq:secant-jacobian}
\end{equation}
Assume that, on a region (tube) containing the exact and executed trajectories,
$D^{-1}\sum_k\|\bar H_{D,k}\|\le V$ and
$\max_k\|\bar H_{D,k}\|/D\le\alpha<1$.

\begin{proposition}[Nonlinear execution tube]
\label{prop:nonlinear-tube}
Under those tube conditions, robust write-back and error-feedback endpoint errors obey
\begin{equation}
 \|e_D^{\WB}\|\le e^VD\rho,
 \qquad
 \|e_D^{\EF}\|\le(1+e^VV)\rho.
 \label{eq:nonlinear-tube-bounds}
\end{equation}
\end{proposition}

\begin{proof}
Equation~\eqref{eq:secant-jacobian} is an exact linear recurrence along the pair of trajectories.  Its matrices satisfy the hypotheses of \cref{cor:residual-green} by the assumed tube bounds.  Substituting the primitive radius $\rho$ into the write-back and error-feedback gain estimates in \eqref{eq:green-residual} gives \eqref{eq:nonlinear-tube-bounds} directly.
\end{proof}

\subsection{Second-moment profiles}
\label{app:second-moment}

\begin{lemma}[Second-moment Green profiles]
\label{lem:second-moment}
Let $e_{k+1}=A_ke_k+u_k$ with $e_0=0$ and deterministic $A_k$. If $(u_k)$ are martingale differences with $\E[u_ku_k^\top\mid\mathcal F_k]=\sigma^2I$, then $\E\|Ce_D\|_2^2=\sigma^2\sum_{j=1}^{D}\|CP_j\|_F^2$. If instead $u_k=r_k-r_{k+1}$ with $r_0=0$ and $(r_k)_{k\ge1}$ martingale differences of conditional covariance $\sigma^2I$, then $\E\|Ce_D\|_2^2=\sigma^2\big(\|C\|_F^2+\sum_{j=1}^{D-1}\|C(P_{j+1}-P_j)\|_F^2\big)$.
\end{lemma}
\begin{proof}
$Ce_D=\sum_{k=0}^{D-1}CP_{k+1}u_k$, and for martingale differences $\E[u_i^\top Bu_j]=0$ for $i\ne j$ and $\E[u_k^\top Bu_k]=\sigma^2\operatorname{tr}B$. With $B=P_{k+1}^\top C^\top CP_{k+1}$ this gives the first identity. For the second, \eqref{eq:abel} writes $Ce_D=-Cr_D+\sum_{j=1}^{D-1}C(P_{j+1}-P_j)r_j$, and the same computation applies.
\end{proof}
Here $\mathcal F_k$ precedes the fresh $u_k$ or $r_{k+1}$. Independent triangular dither across coordinates and steps, spanning two quantization steps without clipping, gives zero mean and variance $\delta^2/4$ for non-subtractive rounding on a grid of step $\delta$ \citep{LipshitzEtAl1992Dither}. The lemma thus applies to the linearization with $\sigma^2=\delta^2/4$. For a Rademacher output probe $w$, set $w_D=C^\top w$ and recurse $w_j=A_j^\top w_{j+1}$. One reverse sweep estimates both Frobenius profiles since $\E\|w_j\|^2=\|CP_j\|_F^2$ and $\E\|w_{j+1}-w_j\|^2=\|C(P_{j+1}-P_j)\|_F^2$ \citep{Hutchinson1989Trace}.

\subsection{Charging the carry to storage}
\label{app:storage}
\paragraph{Full statement and range conditions for \cref{prop:storage}.}
The carry's own rounding errors are never returned, so they reach the output like write-back errors at the carry-rounding radius $\rho_c$; write-back therefore wins whenever its $B$-bit grid is finer, $\rho(B)<\rho_c$.
Fix deterministic transport, $C\ne0$, $R>0$ and integers $b,c\ge2$. The increment step is $\delta=R/(2^{b-1}-1)$; the carry grid spans $[-\delta/2,\delta/2]$ with step $\delta_c=\delta/[2(2^{c-1}-1)]$. Increment, accumulator, carry and write-back grids must all avoid overload. In a common norm use $\rho=\nu\delta$, $\rho_c=\nu\delta_c$ and $\rho(B)=\nu R/(2^{B-1}-1)$; nearest coordinate rounding has $\nu=1/2$ in $\ell_\infty$ or $\sqrt d/2$ in Euclidean norm, where $d$ is the state dimension. Below, $s_k$ is the feedback accumulator and $E^{\EF}_{b,c}$ the worst-case feedback error with $b$-bit increments and a $c$-bit carry.

The accumulator $s_k\in\delta\mathbb Z^d$ needs $g\ge g_{\min}=1+\lceil\log_2(K+1)\rceil$ signed bits for $K=\max_k\|s_k/\delta\|_\infty$. Equal persistent storage charges $B=g+c$ bits per coordinate, with common input and parameter costs. A uniform comparison requires $K$ to cover all admitted trajectories; an observed peak gives an empirical allocation.

With $r_0=0$, fixed transport and independent disturbance balls for carries $r_k$ and carry errors $\eta_k$,
\begin{gather*}
 e_D=-r_D+\sum_{k=1}^{D-1}(P_{k+1}-P_k)r_k+\sum_{k=0}^{D-1}P_{k+1}\eta_k,\\
 G_D^{\WB}(C)\rho_c\le E^{\EF}_{b,c}\le G_D^{\EF}(C)\rho+G_D^{\WB}(C)\rho_c .
\end{gather*}
If $\rho(B)<\rho_c$, write-back has smaller worst-case error at equal storage; $g\ge b$ suffices. Deterministic rounded trajectories can couple the two disturbances and need not realize the product-ball worst case.

\begin{proof}[Proof of \cref{prop:storage}]
First, $s_0=0$ and $s_{k+1}=s_k+q_k$ with
$q_k\in\delta\mathbb Z^d$ imply by induction that every $s_k/\delta$ is
integral. A symmetric signed $g$-bit index grid has maximum magnitude
$2^{g-1}-1$; requiring this to cover $K$ gives the stated $g_{\min}$.
Thus exact integer addition does not remove the accumulator-range cost.

Next, write $v_k=\Phi_k(s_k)+r_k$, $q_k=Q_b(v_k)$,
$r_{k+1}=Q_c(v_k-q_k)$, and
$\eta_k=r_{k+1}-(v_k-q_k)$. Algebra gives
$s_{k+1}=s_k+\Phi_k(s_k)+r_k-r_{k+1}+\eta_k$.
For the fixed deterministic transport in the statement, unrolling the error
recurrence and summing the carry part by parts gives the endpoint identity.
Applying \cref{thm:green} separately to the carry and carry-error blocks gives
the upper bound. For the lower bound in the declared product-ball game,
set every $r_k=0$ and maximize the independent $\eta_k$ disturbances;
this is exactly the write-back game of radius $\rho_c$.
The lower bound assumes fixed transport and independent carry-error balls.

Finally, if $g\ge b$, then $B=g+c\ge b+c$ and
\[
 2^{b+c-1}-1-2(2^{b-1}-1)(2^{c-1}-1)=2^b+2^c-3>0.
\]
Hence the $B$-bit write-back step is strictly smaller than $\delta_c$.
Multiplication by the common $\nu$ yields $\rho(B)<\rho_c$.
Because $P_D=I$ and $C\ne0$, $G_D^{\WB}(C)>0$, proving the strict
comparison. For smaller $g$, the explicit radius condition must be checked;
no comparison is asserted when it fails. The same pathwise identity holds
with nonlinear secant matrices, but their disturbance dependence does not
supply the fixed-transport robust lower bound without additional hypotheses.
\end{proof}

\section{Joint structural--execution frontiers}
\label{app:joint-frontiers}

\subsection{Robust covering by endpoint uncertainty}
Work in a nonzero real normed space.  An adversarial disturbance can always point away from the target, so a full ball of radius $r$ adds exactly $r$ to the worst error.

\begin{lemma}[Outward-ball identity]
\label{lem:outward-ball}
For every normed space, $w$, and $r\ge0$,
\begin{equation}
 \sup_{\|u\|\le r}\|w-u\|=\|w\|+r.
 \label{eq:outward-ball}
\end{equation}
\end{lemma}

\begin{proof}
The triangle inequality gives the upper bound.  If $w\ne0$, choose $u=-rw/\|w\|$; if $w=0$, choose any vector of norm $r$.
\end{proof}

For targets $K$ and library-dependent reachable sets $R_I$, let $\Delta=\inf_I\sup_{x\in K}\inf_{y\in R_I}\|x-y\|$. Suppose the common endpoint uncertainty set satisfies $r_-B\subseteq\mathcal E\subseteq r_+B$ independently of the library, target and route.

\begin{proposition}[Inner--outer robust transfer]
\label{prop:robust-transfer}
The executed minimax risk $E=\inf_I\sup_{x\in K}\inf_{y\in R_I}\sup_{u\in\mathcal E}\|x-y-u\|$ satisfies
\begin{equation}
 \Delta+r_-\le E\le\Delta+r_+.
 \label{eq:inner-outer-transfer}
\end{equation}
In particular, if $\mathcal E=rB$, then $E=\Delta+r$.
\end{proposition}

\begin{proof}
For the upper bound, $\sup_{u\in\mathcal E}\|x-y-u\|\le\|x-y\|+r_+$.  For the lower bound, restrict the adversary to $r_-B$ and use \cref{lem:outward-ball} before taking the infimum and the remaining minimax operations.
\end{proof}

\begin{proof}[Proof of \cref{thm:joint-exact}]
The nominal minimax radius is $\Delta_a(D,M)$ by \cref{thm:exact-spectral}.  Under independent write-back, the endpoint uncertainty is exactly $D\rho\mathbb B$, with $\mathbb B$ the closed unit ball: the inclusion from left to right follows by the triangle inequality, and every $u\in D\rho\mathbb B$ is represented by equal disturbances $u_k=u/D$.  Under first-order feedback, telescoping gives endpoint uncertainty exactly $\rho\mathbb B$, because the endpoint defect is $-r_D$ and every $r_D\in\rho\mathbb B$ is admissible.  Applying the outward-ball identity in \cref{prop:robust-transfer} yields $\Delta_a+D\rho$ and $\Delta_a+\rho$, respectively.
\end{proof}

For a common, compact, symmetric endpoint uncertainty set $\mathcal E$, let $\Pi$ choose one admissible library and a route for each target. Write $S_\Pi$ for its structural residual set, $r_{\mathcal E}=\sup_{u\in\mathcal E}\|u\|$, and $h_S(\psi)=\sup_{z\in S}\langle\psi,z\rangle$ for the support function of a set $S$. Then
\begin{equation}
\max\{\Delta,r_{\mathcal E}\}\le E=\inf_\Pi\sup_{\|\psi\|_*=1}
\{h_{S_\Pi}(\psi)+h_{\mathcal E}(\psi)\}
\le\sup_{\|\psi\|_*=1}\{h_{S_{\Pi_0}}(\psi)+h_{\mathcal E}(\psi)\}
\label{eq:support-profile-sandwich}
\end{equation}
for every admissible policy $\Pi_0$. For a fixed policy this is norm duality. Symmetry gives $\sup_{u\in\mathcal E}\|w-u\|\ge\max\{\|w\|,r_{\mathcal E}\}$ for every residual $w$. Optimizing over policies gives the lower bound; a fixed policy gives an upper bound. One policy must serve all dual directions $\psi$ at once; if the uncertainty depends on the route, it cannot be separated from the inner minimization.

\subsection{Power-law and critical useful-depth calculations}

With a nonbinding library floor and structural profile $cD^{-\theta}$, the continuous minimum of $f_{\WB}(D)=cD^{-\theta}+\rho D$ is

\begin{equation}
 D_*^{\WB}=\left(\frac{\theta c}{\rho}\right)^{1/(\theta+1)},
 \qquad
 f_{\WB}(D_*^{\WB})
 =(1+\theta)\theta^{-\theta/(\theta+1)}
 c^{1/(\theta+1)}\rho^{\theta/(\theta+1)}.
 \label{eq:power-wb-optimum}
\end{equation}
For stable error feedback, $f_{\EF}(D)=cD^{-\theta}+\rho$ is decreasing, so a tolerance factor $\eta>0$ defines the saturation depth
\begin{equation}
 D_{\rm sat}^{\EF}(\eta)=\left(\frac{c}{\eta\rho}\right)^{1/\theta}.
 \label{eq:power-ef-saturation}
\end{equation}

\subsection{Critical logarithms and Lambert's \texorpdfstring{$W$}{W}}
\label{app:lambert}
At $p=1$ the structural term carries an extra logarithm, so the optimal depth solves a transcendental equation; Lambert's $W$ function solves it in closed form.

For $c\log D/D$, differentiating the write-back objective gives $\rho D^2=c(\log D-1)$. Its large stationary point is

\begin{equation}
 \boxed{
 (D_*^{\WB})^2
 =-\frac{c}{2\rho}
 W_{-1}\!\left(-\frac{2e^2\rho}{c}\right).}
 \label{eq:lambert-wb}
\end{equation}
Indeed, setting $t=D^2$ reduces the equation to
$[-2\rho t/c]e^{-2\rho t/c}=-2e^2\rho/c$.  As $\rho\downarrow0$,
\begin{equation}
 D_*^{\WB}
 =\sqrt{\frac{c}{2\rho}
 \left[\log\frac{c}{2e^2\rho}+\log\log\frac{c}{2e^2\rho}+o(1)\right]}.
 \label{eq:lambert-wb-asymptotic}
\end{equation}
For error feedback, the saturation equation $c\log D/D=\eta\rho$ gives
\begin{equation}
 \boxed{
 D_{\rm sat}^{\EF}(\eta)
 =-\frac{c}{\eta\rho}
 W_{-1}\!\left(-\frac{\eta\rho}{c}\right),}
 \label{eq:lambert-ef}
\end{equation}
which is $(c/(\eta\rho))[\log(c/(\eta\rho))+\log\log(c/(\eta\rho))+o(1)]$.

\begin{proof}[Proof of \cref{cor:useful-depth}]
By \cref{thm:joint-exact}, write-back error is $\Delta_a(D,M)+D\rho$ and feedback error $\Delta_a(D,M)+\rho$; with $\Delta_a\asymp cD^{-\theta}$ on an inactive library floor, the write-back minimizer balances the decreasing structural term against the growing term $D\rho$, and feedback saturates where $cD^{-\theta}$ reaches $\rho$.  For $0<p<1$, insert $\theta=p$ into \eqref{eq:power-wb-optimum} and \eqref{eq:power-ef-saturation}; with $\rho\asymp2^{-\kappa b}$ this gives $D_*^{\WB}\asymp2^{\kappa b/(p+1)}$ and $D_{\rm sat}^{\EF}\asymp2^{\kappa b/p}$.  For $p>1$, the structural profile is in the summable $D^{-1}$ phase, so $\theta=1$ gives $2^{\kappa b/2}$ and $2^{\kappa b}$.  At $p=1$, \eqref{eq:lambert-wb} and \eqref{eq:lambert-ef} give the stated logarithmic corrections.  A fixed nonbinding library floor leaves the preceding balances unchanged.
When active, the minimum of the arithmetic and library saturation scales gives
an order-level stopping scale; the exact write-back optimum minimizes
$\Delta_a(D,M)+D\rho$.
\end{proof}

\subsection{Library saturation and a three-resource phase diagram}

Equating the library floor $a_{M+1}$ and the depth term for $a_i\asymp i^{-p}$ gives

\begin{equation}
 D_{\rm lib}(M)\asymp
 \begin{cases}
 M,&0<p<1,\\
 M\log M,&p=1,\\
 M^p,&p>1.
 \end{cases}
 \label{eq:library-saturation}
\end{equation}

\subsection{Bit accounting and non-global radii} \label{app:bit-accounting} If the global quantizer radius satisfies
\begin{equation}
 c_\rho 2^{-\kappa b}\le\rho_{\mathsf Q}(b)\le C_\rho2^{-\kappa b},
 \label{eq:quantizer-radius-model}
\end{equation}
\cref{thm:joint-exact} yields \eqref{eq:wb-rate}--\eqref{eq:ef-rate}. A cube of coordinate radius $\delta$ on the $N(D,M)$ coordinates written by the route has $\ell_q$ radius $N(D,M)^{1/q}\delta$ for finite $q$ and $\delta$ in $\ell_\infty$. Use this global radius in both execution terms. Separate the per-coordinate precision from the $\lceil\log_2(M+1)\rceil$ bits sufficient to address one of $M$ operations or idle. A finite carry adds persistent storage and can introduce a second, undifferenced disturbance (\cref{app:storage}).

\subsection{Alternative execution models}
Under identity transport, independent centered scalar write errors of variance $\sigma^2$ accumulate to variance $D\sigma^2$, giving RMS $\sqrt D\,\sigma$. The worst-case product-ball model permits errors of the same sign at every step and gives $D\rho$. A deterministic nearest-grid trajectory can be exact at grid-aligned states, while repeated sub-grid updates can be rounded away. Clipping or wraparound requires a declared range before a rounding radius can bound the total error. \Cref{lem:second-moment} extends the variance calculation to linear transport.

\section{Structural identifiability and certified prediction}
\label{app:identifiability}

The scaling surface is predictive only if its structural inputs can be measured and if the forward map is stable.  This appendix proves both claims for the canonical model and states the unavoidable extrapolation boundary.

\subsection{Exact finite-prefix stability}

The exact frontier can be written
\begin{equation}
 \Delta_a(D,M)
 =\left(1-\frac{m}{2D}\right)a_{M+1}
  +\frac1{2D}\sum_{i=1}^{m}a_i,
 \qquad m=\min\{M,2D\}.
 \label{eq:affine-spectral-predictor}
\end{equation}

\begin{proposition}[Condition-one spectral prediction]
\label{prop:condition-one-spectrum}
Let $N_*(D,M)=\min\{2D,M+1\}$.  If
$\max_{i\le N_*(D,M)}|\widehat a_i-a_i|\le\eps_a$, then
\begin{equation}
 |\Delta_{\widehat a}(D,M)-\Delta_a(D,M)|\le\eps_a.
 \label{eq:spectral-condition-one}
\end{equation}
The constant one is optimal.  Hence an entire finite resource region is predictable from the largest required prefix over that region; no asymptotic exponent need be estimated.
\end{proposition}

\begin{proof}
Subtract \eqref{eq:affine-spectral-predictor} for $a$ and $\widehat a$ and use that the absolute weights sum to one.  Equality is attained by a common additive perturbation of every coefficient.
\end{proof}

The weights in \eqref{eq:affine-spectral-predictor} are nonnegative and sum to one. In particular, a finite-budget forecast inherits the measured prefix accuracy even when the observations cannot distinguish a tail just above the summability threshold from one just below it (\cref{thm:no-extrapolation}).

\subsection{Plug-in error for the complete surface}
Let $R(D,M,b)=\Delta_a(D,M)+\rho(b)G_D$ and replace the three profiles by their estimates.

\begin{proof}[Proof of \cref{thm:prediction}]
By \cref{prop:condition-one-spectrum}, the spectral error is at most $\eps_a$.  The product perturbation identity gives
\begin{align*}
 |\widehat\rho\widehat G-\rho G|
 &\le G|\widehat\rho-\rho|+\rho|\widehat G-G|
      +|\widehat\rho-\rho|\,|\widehat G-G|\\
 &\le G_{\max}\eps_\rho+\rho_{\max}\eps_G+\eps_\rho\eps_G.
\end{align*}
Add the terms and take the supremum over the prediction region.  Composition with a Lipschitz loss calibration gives the loss bound of \cref{thm:prediction}.  For two-sided power calibration, monotonicity maps the certified radius interval to the stated loss interval.
\end{proof}

If $e^{-\eta_a}\Delta\le\widehat\Delta\le e^{\eta_a}\Delta$ with analogous bounds for $\rho,G$, then

\begin{equation}
 e^{-\eta_R}R\le\widehat R\le e^{\eta_R}R,
 \qquad
 \eta_R=\max\{\eta_a,\eta_\rho+\eta_G\}.
 \label{eq:multiplicative-prediction}
\end{equation}
If $\cL-\cL_*=cR^r$, the log-relative loss error is at most $r\eta_R$ when $c$ and $r$ are known.

\subsection{Anisotropic support-profile prediction}
\label{app:anisotropic-prediction}

On the task-dual unit sphere $\mathbb S^*$, a declared policy predicts $R=\sup_{\psi\in\mathbb S^*}(h_{\rm str}(\psi;D,M)+h_{\rm arith}(\psi;D,b))$, where $h_{\rm str}=h_{S_\Pi}$ and $h_{\rm arith}=h_{\mathcal E}$ are the support functions in \eqref{eq:support-profile-sandwich}. The supremum is one-Lipschitz in uniform norm, so profile errors $\epsilon_{\rm str},\epsilon_{\rm arith}$ give $|\widehat R-R|\le\epsilon_{\rm str}+\epsilon_{\rm arith}$. A fixed policy bounds the optimized risk from above; equality holds when one policy attains the infimum there for every $\psi$.

\subsection{Measuring Green profiles}\label{app:green-estimation}

For $B_j:X_j\to Y$ let $\mathfrak G(B_1,\ldots,B_m)=\sup_{\|\phi\|_{Y^*}\le1}\sum_j\|B_j^*\phi\|_{X_j^*}$. For each terminal covector, a reverse sweep returns all $P_j^*C^*\phi$, hence both directional gains in $O(D)$ accumulation time.

Green gains are suprema of sums of norms, so an error in each propagator shifts them by at most that error.

\begin{proposition}[Green-profile stability]
\label{prop:green-stability}
If $\|\widehat B_j-B_j\|\le\delta_j$, then
\begin{equation}
 |\mathfrak G(\widehat B_1,\ldots,\widehat B_m)
  -\mathfrak G(B_1,\ldots,B_m)|
 \le\sum_{j=1}^m\delta_j.
 \label{eq:green-stability}
\end{equation}
For error feedback, if
\[
\|\widehat P_j-P_j\|\le\delta_j
\]
and the readout $C$ is exact, the feedback variation-profile error is at
most
\[
\|C\|
\sum_{j=1}^{D-1}
(\delta_j+\delta_{j+1})
\le
2\|C\|
\sum_j\delta_j,
\]
apart from the exactly known boundary term. The factor $\|C\|$ may be
omitted for full-state observation or when $\delta_j$ already measures the
error in $CP_j$.
\end{proposition}

In Euclidean task dimension $r$, $F(\phi)=\sum_j\|B_j^\top\phi\|_2$ is $U$-Lipschitz with $U=\sum_j\|B_j\|_{2\to2}$. Let $\widehat G_N=\max_{\ell\le N}F(\phi_\ell)$ for independent uniform $\phi_\ell\in S^{r-1}$. If $\mu_r(\tau)$ is the normalized measure of the radius-$\tau$ cap around a maximizer, a probe inside the cap attains $F(\phi_\ell)\ge G-U\tau$. Hence

\begin{equation}
 \Pr\{G-\widehat G_N>U\tau\}
 \le
 (1-\mu_r(\tau))^N
 \le
 \exp[-N\mu_r(\tau)],
 \label{eq:random-green-probes}
\end{equation}
For small $\tau$, $\mu_r(\tau)=\Theta_r(\tau^{r-1})$, so this sufficient budget can grow exponentially with dimension. An alternative certificate is

\begin{equation}
 g_2\le\mathfrak G(B_1,\ldots,B_m)\le\sqrt m\,g_2,
 \qquad
 g_2^2=\lambda_{\max}\!\left(\sum_jB_jB_j^*\right).
 \label{eq:gramian-bracket}
\end{equation}
The factor $\sqrt m$ limits this certificate for long paths.

\subsection{No-free-lunch and finite forecast horizons}
\label{app:continuation}

\begin{proof}[Proof of \cref{thm:no-extrapolation}: spectra]
Fix any finite positive nonincreasing prefix $a_1\ge\cdots\ge a_K>0$ and two distinct indices $p,q>0$.  Continue the same prefix by
\[
 a_n^{(p)}=a_K\left(\frac nK\right)^{-p},\qquad
 a_n^{(q)}=a_K\left(\frac nK\right)^{-q},\qquad n>K.
\]
Both continuations are positive and nonincreasing, agree exactly through $K$, and are regularly varying with indices $-p$ and $-q$.  Every estimator based only on the prefix receives identical data under the two models, so its worst-case index error is at least $|p-q|/2$.
\end{proof}

The critical boundary is correspondingly hard to resolve.  If the slowly varying factor is only known to lie in $[C^{-1},C]$, distinguishing $p=1$ from $p=1+\epsilon$ uniformly can require
$K>C^{1/\epsilon}$, exponential in $1/\epsilon$.

\begin{proof}[Proof of \cref{thm:no-extrapolation}: Green profiles]
Fix an observed horizon $D_0$ and consider scalar recurrences.  Let both families have $A_k=1$ for $k<D_0$.  Continue the first with $A_k=1$ for all $k\ge D_0$ and the second with $A_k=2$ for all $k\ge D_0$.  Every observation through $D_0$ is identical.  At a later horizon $D$, the first family has write-back gain $D$ and feedback gain $1$, whereas the second has write-back gain at least $2^{D-D_0}$ and feedback semivariation of the same exponential order.  Hence a finite observed prefix cannot bound or identify unrestricted later Green growth.
\end{proof}

A quantitative continuation class restores a finite forecast.  Suppose for $1\le\lambda\le H$,
\begin{equation}
 \left|\log\frac{f(\lambda K)}{f(K)}+p\log\lambda\right|
 \le R_f(K,\lambda),
 \label{eq:continuation-class}
\end{equation}
and $|\log(\widehat f(K)/f(K))|\le\eta_0$,
$|\widehat p-p|\le\delta_p$.  Then the extrapolator
$\widehat f(\lambda K)=\widehat f(K)\lambda^{-\widehat p}$ obeys
\begin{equation}
 \left|\log\frac{\widehat f(\lambda K)}{f(\lambda K)}\right|
 \le\eta_0+\delta_p\log\lambda+R_f(K,\lambda).
 \label{eq:forecast-horizon}
\end{equation}
Even for pure powers, an exponent error $\delta_p$ gives a $\delta_p\log H$ log error at horizon $H$.

\begin{figure}[t]
\centering
\includegraphics[width=.49\linewidth]{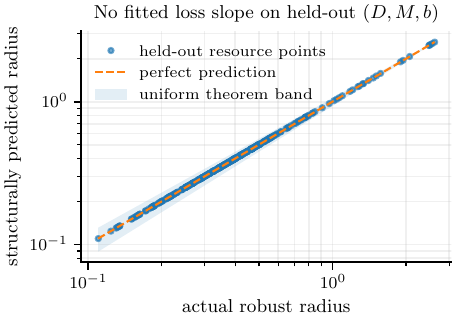}\hfill
\includegraphics[width=.49\linewidth]{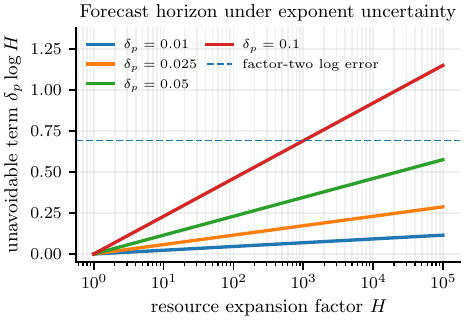}\hspace*{.25em}
\caption{\textbf{Finite structural coverage and continuation are different sources of prediction.}  Left: a controlled closure test plugs independently perturbed structural profiles into \eqref{eq:structural-predictor} and covers every withheld resource point with \eqref{eq:prediction-bound}.  Right: once prediction extends beyond the measured prefix, exponent uncertainty grows as $\delta_p\log H$.  The reader should distinguish certified finite-horizon prediction from assumption-dependent tail continuation.}
\label{fig:forecast-appendix}
\end{figure}

\subsection{Why marginals and observed loss are insufficient}
In \cref{thm:no-go-full}, the appendix form of \cref{thm:no-go}, the construction has the same depth-only and library-only rates in both systems. A reused library encodes different sets of outputs in the two systems, producing different joint rates. Observing the marginal exponents therefore leaves the behavior at jointly finite $(D,M)$ undetermined.

Retraining a model at each resource point introduces a further identification problem. Even under the nonnegative decomposition
\begin{equation}
E_{\rm obs}=E_{\rm structural}+\Delta_{\rm train},
\label{eq:training-gap-app}
\end{equation}
the total alone cannot determine either summand. If $\Delta_{\rm train}=o(E_{\rm structural})$ along a resource sequence with positive structural error, then $E_{\rm obs}/E_{\rm structural}\to1$. If $E_{\rm structural}=o(\Delta_{\rm train})$, the training gap sets the leading rate. An independent training-gap bound is needed to decide which interpretation a measured loss supports.

\section{Experimental methodology and reproducibility}
\label{app:experiments}

The numerical program has two roles.  Controlled experiments serve as theorem regressions: every guide is computed from a declared spectrum, dynamics, quantizer, or exact formula.  The frozen-ResNet study then asks whether the measured profile transfers to a pretrained neural resource surface that was not used to construct the theorem.  The source package contains fixed seeds, configurations, raw CSV files, hashes, analysis code, and vector figures with \LaTeX-rendered text.

\subsection{Controlled theorem regressions}\label{app:experimental-controls}

\paragraph{Exact finite-resource regression.}
For each of $24$ seeds, we draw a decreasing three-mode spectrum, append $a_4=0$, and choose one pair $D\in\{1,2,3,4\}$, $M\in\{1,2,3\}$.  The depth grid is enumerated exactly.  The target simplex is evaluated on denominator $48$, which contains every half-step witness $1/(2D)$.  All $24$ radii agree with \cref{thm:exact-spectral} to floating-point precision; the complete record is \nolinkurl{records/neural_bridge_and_theory/exact_grid_regression.csv}.  This regression detects indexing, truncation, and rounding-code errors independently of the proof.

\paragraph{Spectral phases and critical corrections.}
We evaluate
\[
 \Delta_a(D,\infty)=\frac1{2D}\sum_{i=1}^{2D}a_i
\]
through $D=10^5$ for pure powers $p\in\{0.55,1,1.45\}$.  Tail slopes over the final $25$ points are $-0.54746$, $-0.91314$, and $-0.99735$, against $-0.55$, a logarithmically corrected $-1$, and $-1$.  The critical-profile test extends to $D=10^6$ and compares
\[
 a_i=i^{-1},\qquad
a_i=[i\log(e+i)]^{-1},\qquad
a_i=[i\log^2(e+i)]^{-1}.
\]
The scaled quantity $D\Delta_a$ exhibits logarithmic growth, log--log growth, and convergence, respectively, as shown in \cref{fig:critical-appendix}.  This tests the integrated slowly varying profile in \eqref{eq:critical-profile}, not a preselected logarithm.

\paragraph{Joint surface and nonlinear lifting.}
For $a_i=i^{-0.72}$, the exact $(D,M)$ surface is evaluated over $2\le D\le256$ and $1\le M\le512$; the boundary $M=2D-1$ is the theorem's exact saturation line.  The state-dependent network uses \eqref{eq:state-dependent} with $J=M=1024$, $q=2$, $p=0.34$, and depths from $8$ to $512$.  The balanced-witness slope is $-0.81210$, compared with the asymptotic $-(p+1/2)=-0.84$; sparse random teachers are easier, as the minimax theorem permits (\cref{fig:neural-sim-appendix}).

\paragraph{Green profiles and controlled prediction.}
The two-dimensional nonnormal cocycle in \cref{fig:execution}
uses $A_{D,k}=I+H((k+1/2)/D)/D$ with time-varying shear and
rotation. Euclidean Green gains are estimated on a uniform grid of 4096
terminal directions; the reported scan maximum $\widehat G$ is a lower
estimate of the continuous gain $G$, with
$\widehat G\le G\le\sec(\delta)\widehat G$ for maximum angular half-gap
$\delta$. The final-depth slopes are 0.9999878 for write-back and
0.0005705 for feedback, with $G_D^{\mathrm{EF}}<2.2347$.

A separate closure test perturbs a declared spectrum, quantizer radius, and
Green profile, withholds 352 resource triples, and predicts them only through
\eqref{eq:structural-predictor}. The maximum absolute error is 5.5522$\times10^{-3}$, below the uniform bound
2.0989$\times10^{-2}$ at every point; the closure and forecast-horizon
diagnostics are shown in \cref{fig:forecast-appendix}.

\subsection{Frozen-ResNet neural bridge}
\label{app:neural-bridge}

\newcounter{bridgeprotocol}
\renewcommand{\thebridgeprotocol}{I.\arabic{bridgeprotocol}}
\begin{center}
\refstepcounter{bridgeprotocol}\label{tab:bridge-protocol}
\small
\renewcommand{\arraystretch}{1.03}
\begin{tabular}{>{\raggedright\arraybackslash}p{.22\linewidth}p{.70\linewidth}}
\toprule
Component & Registered protocol \\
\midrule
Representation & ImageNet-pretrained ResNet-18 with its final classifier removed; $512$-dimensional CIFAR-10 features.  Clean images are resized to $224\times224$.  The deterministic degraded view is downsampled to $56\times56$, restored to $224\times224$, and blurred with a $5\times5$ Gaussian kernel of standard deviation $1.2$. \\
Fixed computation & One ridge residual operator and one clean-feature ridge classifier fitted on $40{,}000$ training examples.  No model is retrained as $D$, $M$, or $b$ changes. \\
Structural calibration & $5{,}000$ held-out training examples estimate the first $256$ task-visible amplitudes and determine mode ordering, teacher registration, and quantizer range, using centering statistics $\mu_{\rm c},\mu_{\rm d}$ learned from the $40{,}000$-example training set. The residual operator and classifier are also fitted on that training set. \\
Untouched evaluation & The complete spectrum-transfer and $7\times7$ depth--library grid use all $10{,}000$ CIFAR-10 test examples.  The execution intervention uses the first $2{,}048$ test examples and a fixed $32$-mode route. \\
Resource grids & $D,M\in\{4,8,16,32,64,128,256\}$; execution depths $D\in\{8,16,32,64,128,256\}$; state precision $b\in\{4,5,6,8,10,12\}$. \\
Hardware & NVIDIA A100-SXM4-40GB; PyTorch 2.11.0 and torchvision 0.26.0; seed 20260828.  Feature extraction uses FP16 autocast, storage and execution use FP32, and ridge solves use FP64. \\
\bottomrule
\end{tabular}
\par\smallskip
\begin{minipage}{.94\linewidth}\textbf{Table~\thebridgeprotocol.}\ \textbf{Registered neural-bridge protocol.}  Training, structural calibration, untouched evaluation, and resource variation are separated.  The experiment studies quantized execution of one fixed learned computation rather than a separately retrained model at every resource point.\end{minipage}
\end{center}

\subsubsection{One fixed residual operator and its task-visible spectrum}

Let $x_{\rm c},x_{\rm d}\in\R^{512}$ denote clean and degraded frozen features.  Means $\mu_{\rm c}$ and $\mu_{\rm d}$ are learned from the $40{,}000$ training examples.  With $z=x_{\rm d}-\mu_{\rm d}$, the residual operator is the ridge solution
\begin{equation}
A=\argmin_B\sum_{n}\left\|(x_{{\rm c},n}-\mu_{\rm c})-z_n-z_nB\right\|_2^2
+0.05\|B\|_F^2.
\label{eq:bridge-ridge}
\end{equation}
A separate ridge classifier with penalty $0.01$ is fitted on clean features and held fixed thereafter.  Writing
$A=U\diag(s_i)V^\top$, the routed mode output is
\[
 g_i(x)=s_i\langle x-\mu_{\rm d},u_i\rangle v_i.
\]
Because the $v_i$ are orthonormal, the population $L^2$ amplitude of mode $i$ is
\begin{equation}
 a_i=s_i\left(\E\langle X_{\rm d}-\mu_{\rm d},u_i\rangle^2\right)^{1/2}.
\label{eq:bridge-amplitude}
\end{equation}
The calibration population orders the modes and estimates $a_i^{\rm cal}$; the test population independently estimates $a_i^{\rm test}$ without changing the order.  Their Pearson and Spearman correlations are $0.999826$ and $0.998526$.  Median and maximum relative amplitude shifts are $0.9397\%$ and $3.3574\%$.  A pure-power diagnostic over modes $32$--$256$ gives slopes $-0.5543$ and $-0.5510$ with $R^2=0.9984$ and $0.9965$ on calibration and test.  The fitted slope changes across windows, so all structural predictions use the measured coefficients directly.

\subsubsection{Registered depth--library witness grid}

For each $(D,M)$, two candidate teachers are declared before inspecting test error.  If $M<J$ ($J=256$ retained modes), the omitted-mode teacher places unit mass on mode $M+1$.  The balanced teacher places $1/(2D)$ on the first $\min(D,J)$ modes.  Let
\[
I_M=\{1,\ldots,\min(M,J)\}.
\]
For either relaxed coefficient vector $\lambda$, define the denominator-$D$
route by
\begin{equation}
 n^*(\lambda)
 \in
 \underset{
 \substack{
 n\in\mathbb N_0^J,\;\sum_i n_i\le D\\
 n_i=0\ \text{for }i\notin I_M
 }
 }{
 \operatorname{arg\,min}
 }
 \left[
 \sum_i
 (a_i^{\rm cal})^2
 \left|\lambda_i-\frac{n_i}{D}\right|^2
 \right]^{1/2}.
\label{eq:bridge-counts}
\end{equation}
When multiple count vectors attain the same minimum, choose the
lexicographically smallest count vector. The same deterministic rule is
used for calibration and test evaluation.  For both candidates this rule selects the idle route: rounding a half-grid weight up leaves the absolute residual unchanged.  The grid therefore tests whether the spectrum transfers from calibration to test data, not routed execution.  The candidate with larger
calibration error is registered, and the omitted-mode teacher wins ties; across the $49$ cells the smallest gap between the two candidate scores is $0.0067$ (\nolinkurl{scripts/check_teacher_gap.py}), and $39$ omitted-mode and $10$ half-grid teachers are registered. The registered teacher's predicted test error uses
$a_i^{\rm cal}$ in \eqref{eq:bridge-counts}; its observed test error
uses the independently measured $a_i^{\rm test}$ while keeping the
teacher and route unchanged.

\begin{figure}[t]
\centering
\includegraphics[width=\linewidth]{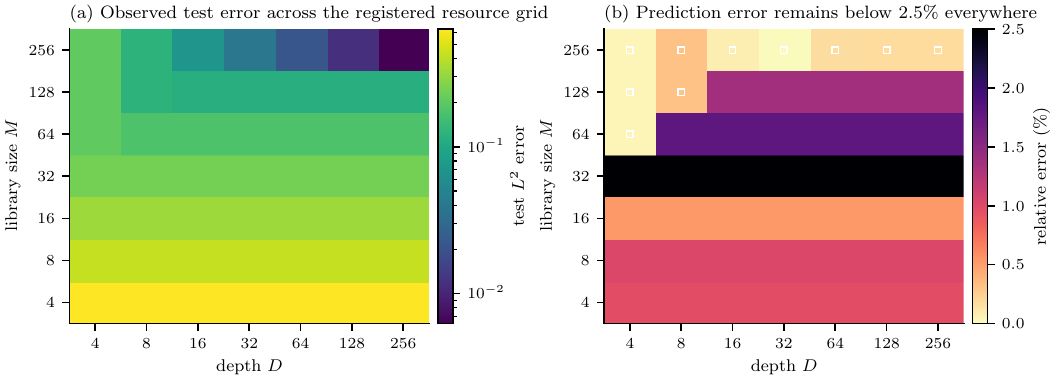}
\caption{\textbf{The measured spectrum transfers over the complete depth--library plane.}  Left: observed test error for the registered teacher at every $(D,M)$.  Right: relative prediction error from the calibration spectrum; open squares identify balanced half-grid witnesses and all other cells use omitted-mode witnesses.  The map shows both the library floor and depth saturation, and every cell is predicted within $2.5\%$.  In both witness classes the registered route is idle, so these cells test calibration-to-test transfer of the spectrum.}
\label{fig:bridge-maps}
\end{figure}

Across the $49$ resource pairs, the median and maximum relative errors are $1.0161\%$ and $2.4899\%$, the log-scale correlation is $0.999921$, and RMSE is $3.864\times10^{-3}$.  The balanced half-grid subset is even tighter: median $0.1237\%$, maximum $0.3214\%$.  \Cref{fig:bridge-maps} shows that the prediction remains accurate throughout the full two-dimensional grid rather than only along a fitted diagonal.

\subsubsection{Causal execution intervention}

The execution study fixes the first $32$ ordered modes and the balanced coefficient vector $\lambda_i=1/32$.  Calibration data set one symmetric coordinate range $R$: $1.2$ times the $0.9999$ quantile of the absolute full-target residual.  A signed $b$-bit nearest-grid quantizer uses
\begin{equation}
q_{\max}=2^{b-1}-1,
\qquad
\delta_b=R/q_{\max},
\qquad
Q_b(x)=\delta_b\,\operatorname{round}(\operatorname{clip}(x,-R,R)/\delta_b).
\label{eq:bridge-quantizer}
\end{equation}
Its declared global Euclidean cube radius is
$\rho_b=\sqrt{512}\,\delta_b/2$.  A deterministic round-robin schedule interleaves the registered counts.  The ideal route adds each increment in floating point.  Write-back quantizes the complete residual state after every micro-layer.  Error feedback quantizes the increment plus a persistent carry and accumulates the quantized increment in high precision, so the two semantics share a write grid but not a storage budget (equal storage: \cref{app:strict-storage}).

\begin{figure}[t]
\centering
\includegraphics[width=\linewidth]{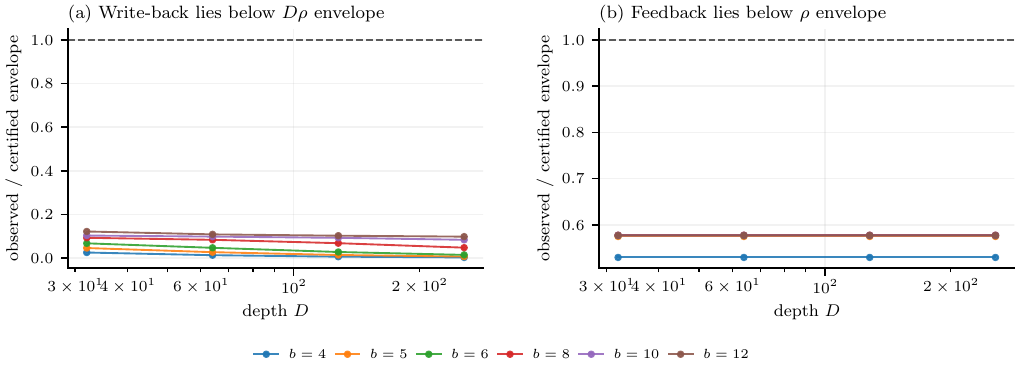}
\caption{\textbf{Practical nearest-grid executions relative to the robust reference
envelopes.} Each curve reports observed feature error divided by the
write-back $D\rho_b$ or feedback $\rho_b$ reference envelope. Here the
``certified envelope'' label denotes the nominal robust reference envelope
under the declared uncertainty model; the smaller observed ratios reflect
alignment and cancellation not captured by the adversarial worst case.  Four write-back per-example maxima exceed the nominal radius-based envelope.}
\label{fig:bridge-envelope}
\end{figure}

At $D=8$, the fixed target $\lambda_i=1/32$ has a unique nearest grid
point; at $D=16$, it lies at a half-grid tie, so the deterministic
tie-breaking rule fixes the registered count vector.  The reported zero
execution errors at $D=8$ and $D=16$ are observed outcomes of these fixed
routes; slope diagnostics therefore use $D\ge32$.  At $b=10$ and $b=12$,
write-back slopes are $0.9013$ and $0.8988$, with $R^2=0.99961$ and
$0.99928$.  Feedback errors are constant across all tested $D\ge32$ to
numerical precision.  Averaging across those depths gives a bit law
$2^{-1.0107b}$ with $R^2=0.999975$.  Maximum overload is
$2.813\times10^{-4}$ of scalar quantizer calls.  The observed execution
errors are compared against the nominal no-overload envelopes $D\rho_b$ and
$\rho_b$
(\cref{fig:bridge-envelope}); four per-example write-back maxima exceed the nominal no-overload envelope in the clipping audit.

\par\smallskip\noindent\begin{minipage}{\linewidth}
\paragraph{Line and marker key for Figure~\ref{fig:neural-bridge}(c).}\label{app:bridge-legend}
Line style identifies the update and the marker identifies the grid.\par\smallskip
\noindent
\begin{tabular}{@{}ll@{\qquad}ll@{}}
\tikz[baseline=-.5ex]\draw[line width=1pt] (0,0)--(.55,0); & Solid: write-back &
\tikz[baseline=-.5ex]\fill[blue!70!black] (0,0) circle (2.4pt); & Blue circle: $10$ bits \\
\tikz[baseline=-.5ex]\draw[line width=1pt,dashed] (0,0)--(.55,0); & Dashed: error feedback &
\tikz[baseline=-.5ex]\fill[orange!95!black] (-2.3pt,-2.3pt) rectangle (2.3pt,2.3pt); & Orange square: $12$ bits
\end{tabular}\par\end{minipage}\par\smallskip

\subsubsection{Downstream task relevance and task quotienting}

\begin{figure}[t]
\centering
\includegraphics[width=\linewidth]{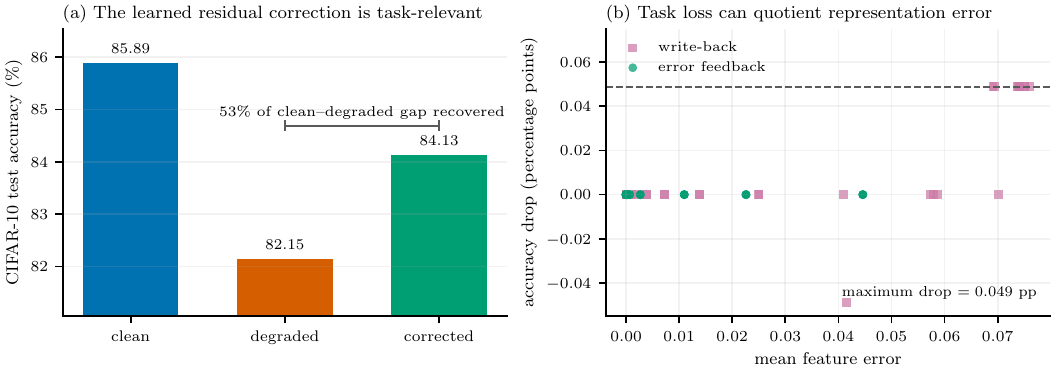}
\caption{\textbf{Task geometry converts representation scaling into loss scaling.}  Left: the learned residual computation recovers $53\%$ of the classification gap created by deterministic image degradation.  Right: the same execution perturbations can produce visible feature error while changing $0/1$ accuracy by at most $0.049$ percentage points.  A representation-space exponent should not be equated with a classification-accuracy exponent without a loss-calibration condition.}
\label{fig:bridge-task}
\end{figure}

The clean-feature classifier reaches $85.89\%$ test accuracy.  Degradation lowers accuracy to $82.15\%$; applying the fixed full residual correction raises it to $84.13\%$, recovering $52.94\%$ of the clean--degraded gap.  Thus the learned operator is relevant to the downstream task.  Across the execution grid, however, the maximum change from the ideal-route classification accuracy is only $0.0488$ percentage points.  \Cref{fig:bridge-task} makes the distinction explicit: execution semantics strongly changes representation error while the coarse $0/1$ loss quotients most of that variation.

\subsection{Artifacts and falsification criteria}

The neural-run inputs and outputs are stored under
\nolinkurl{records/neural_bridge_and_theory/neural_bridge/}: the measured spectrum, structural grid, execution grid, fixed configuration, result manifest, summary, and audited metrics.  The analysis script is
\nolinkurl{theory_and_bridge/scripts/analyze_neural_bridge_results.py}; the resumable notebook is
\nolinkurl{notebooks/00_Neural_Bridge.ipynb}.

The registered numerical claims fail if any of the following occurs:
\begin{enumerate}[leftmargin=*,itemsep=1pt]
 \item an exhaustive finite-grid radius differs from \cref{thm:exact-spectral} beyond the declared target-grid resolution;
 \item $D\Delta_a$ fails to separate the critical profiles of \eqref{eq:critical-profile};
 \item the balanced state-dependent neural witness has a persistent tail outside the two-sided theorem range;
 \item the declared cocycle fails to exhibit linear write-back mass or bounded feedback semivariation;
 \item a controlled withheld prediction lies outside \eqref{eq:prediction-bound};
 \item the independently measured test spectrum fails to reproduce the calibration profile, or a registered $(D,M)$ error exceeds the reported $2.5\%$ prediction tolerance;
 \item the semantics-only execution fit loses the growing-versus-bounded distinction on the registered high-bit range.
\end{enumerate}
The supplied scripts exit nonzero on exact-grid, schema, finiteness, or interval-coverage failures and reproduce all quoted statistics from the archived CSV files.

\section{Proof, symbolic, and implementation verification}
\label{app:verification}

Verification has three independent layers with different logical status: written proofs, symbolic checks, and executable theorem regressions.

\subsection{Proof architecture and quantifier checks}\label{app:proof-architecture}

Every main theorem has a complete written proof in the appendices.  The proof system keeps the following distinctions explicit:
\begin{enumerate}[leftmargin=*,itemsep=1pt]
 \item quantifier order: library before target, synthesis before robust arithmetic;
 \item the distinction between one-sided reachable width and symmetric Hausdorff distance;
 \item finite width $J$, library cardinality $M$, global arithmetic radius, and address bits as separate resources;
 \item exact versus asymptotic claims and the uniformity of constants;
 \item robust, deterministic, and stochastic execution as separate semantics;
 \item task-visible lower witnesses, including whether a decoder annihilates them;
 \item for interacting operations (\cref{thm:interacting}), control of every prefix of the chosen order under uniform bounds along the reachable paths.
\end{enumerate}

\subsection{Wolfram checks}\label{app:symbolic-checks}

The supplied file \nolinkurl{theory_and_bridge/scripts/wolfram_checks.wl} verifies the algebraic and asymptotic subclaims most vulnerable to transcription error:
\begin{enumerate}[leftmargin=*,itemsep=1pt]
 \item the subcritical Hardy limit
 \[
 \lim_{n\to\infty}
 \frac{H_{n,p}/n}{n^{-p}/(1-p)}=1,
 \qquad 0<p<1;
 \]
 \item the summable constant
 \[
 \lim_{n\to\infty}n\frac{H_{2n,p}}{2n}=\frac{\zeta(p)}2,
 \qquad p>1;
 \]
 \item the nonlinear half-grid constant
 \[
 \min_{0<x\le1}\min\left\{
 \frac{e^{x/2}-1}{x},
 \frac{1+x-e^{x/2}}{x}
 \right\}=2-\sqrt e;
 \]
 \item a complete $J=3$, $D=2$, $M=2$ spectral minimax instance with amplitudes $(1,3/5,1/5)$, for which numerical global optimization and the closed formula both equal $1/2$;
 \item numerical residuals of the $W_{-1}$ expressions \eqref{eq:lambert-wb} and \eqref{eq:lambert-ef} at $\rho\in\{10^{-3},10^{-5},10^{-8},10^{-12}\}$.
\end{enumerate}
The recorded stationary-equation residuals are below $2\times10^{-21}$ at the working precision used for the critical checks; the values are archived under \nolinkurl{records/neural_bridge_and_theory/}.

\subsection{Executable theorem regressions}\label{app:theorem-regressions}

The Python regression suite (\nolinkurl{theory_and_bridge/scripts/run_experiments.py}) performs:
\begin{enumerate}[leftmargin=*,itemsep=1pt]
 \item exhaustive count-grid evaluation for $24$ small spectral instances;
 \item exact evaluation of all finite-resource figures from the theorem formulas;
 \item direct simulation of the state-dependent routed residual recursion;
 \item dense dual-sphere computation of Green mass and semivariation in two dimensions;
 \item coverage checks for every held-out structural prediction interval.
\end{enumerate}

\subsection{Reproducibility and AI-use details}\label{app:repro-details}
\paragraph{Data, splits and recomputation.} All experiments use public data and weights: CIFAR-10 and the ImageNet-pretrained ResNet-18, ResNet-101 and ResNet-152 checkpoints. Seeds and data splits are fixed; calibration and test examples are disjoint. Structural routes and predictions use calibration data; resource-only fits use separate validation errors. The saved records and CPU analysis scripts support recomputation of the numerical summaries without retraining. A SHA-256 manifest covers the code and results archive.
\paragraph{Traceability and prespecification.} The numerical records retain their experimental provenance. The public notebooks include integrity checks for executable method cells, and the archive manifest verifies the distributed files. The ResNet-152 predictions and thresholds were written into the notebook before that run, although no independent timestamp certifies this; the failed criterion is reported in \cref{app:pretrained-library}.
\paragraph{AI use.} The authors take full responsibility for the content. Every included theorem has a complete human-readable proof checked by the authors, and every reported number is produced by the archived code and records rather than generated by an AI system.

\section{Applicability, resource accounting, and theoretical frontier}
\label{app:scope}

The structural profiles in the main text are useful because their assumptions are explicit.  This appendix states the boundary of each exact law and the mathematical questions that remain once those assumptions are relaxed.

\subsection{Canonical solvable class and broader dictionaries}\label{app:scope-class}

The exact spectral law is proved for a shared routed basis with positive ordered modes, and the neural
lifting preserves that structure. General residual networks may have coherent, noncommuting, or
state-dependent dictionaries whose compositions create cancellation, algebraic closure, or word-level
superresolution. For example, on $[0,1]$, the reusable maps
\[
T_0(x)=x/2,\qquad T_1(x)=(x+1)/2,\qquad x_0=0,
\]
generate every endpoint $x_D=m/2^D$, $m=0,\ldots,2^D-1$, after $D$ stages, giving
$2^D$ reachable endpoints with spacing $2^{-D}$. This explicit construction shows how
word-generated classes can attain exponential depth resolution. In those settings the shared-library
reachable width remains well defined, but its synthesis profile need not be a clipped Cesaro average.
The measured spectrum and Green profile provide falsifiable diagnostics: agreement supports the
canonical mechanism; systematic residual structure identifies which assumption must be enlarged.
For overlapping writes on a common input, the Gram matrix in \eqref{eq:operation-gram} gives the squared error of a specified route.  For state-dependent fields, \cref{thm:interacting} gives a one-sided bound when amplitude and Lipschitz bounds hold on the reachable region, and a hard threshold can leave positive error at every depth (\cref{app:hard-obstruction}).

\subsection{Width and storage are charged}\label{app:scope-resources}

The subcritical $L^q$ neural phase requires the number of task-visible modes $J$ to remain nonbinding over the depth range.  At fixed $J$, the synthesis term eventually becomes $A_{q,J}/D$, and the library floor disappears once $M\ge J$.  Thus $D^{-(p+1-1/q)}$ is a joint growing-mode or neural-operator regime, not a free fixed-width asymptotic.  Likewise, $\lceil\log_2(M+1)\rceil$ counts route addresses, not the storage precision of the basis vectors or amplitudes.  The primitive arithmetic resource is the norm-specific radius $\rho(b,J,\|\cdot\|)$.

\subsection{Minimax and fixed-target behavior}\label{app:scope-targets}

The sharp library witness follows the declared minimax order: one universal library is chosen before the target.  A fixed target with rational occupation weights can align exactly with denominator grids on subsequences, so its pointwise error may oscillate or vanish faster than the minimax radius.  Average-case, smoothed, and multiscale fixed-target laws require additional assumptions on the target distribution.  The minimax theorem characterizes universal approximation capacity; it does not replace those source-specific notions.  The fixed-target tests in \cref{sec:full-fixed} hold the coefficients constant across resource cells.

\subsection{Execution semantics and carry resources}\label{app:scope-arithmetic}

The exact $\Delta+D\rho$ and $\Delta+\rho$ identities use a robust task-norm uncertainty ball, exact first-order carry, and no overload.  Deterministic nearest rounding can be smaller on aligned trajectories; stochastic RMS laws depend on bias and correlation; coordinatewise precision introduces a dimension factor; and quantizing the carry can restore accumulation.  Each choice defines a different primitive disturbance set and therefore a different semantics-conditioned Green profile.  The deterministic neural bridge reports both the observed error and the corresponding robust envelope.  When the carry is charged to storage, \cref{prop:storage} gives a sufficient condition for a smaller write-back worst case, and \cref{sec:full-native} reports the matched-storage experiments.

\subsection{Prediction horizon and evolving computations}\label{app:scope-horizon}

A finite spectral prefix exactly determines every resource point whose required indices have been measured.  It cannot identify an unrestricted asymptotic continuation.  Likewise, Green gains observed through depth $D_0$ do not determine an arbitrary future cocycle.  Certified prediction therefore reports either a structural horizon (\cref{prop:condition-one-spectrum}) or an explicit continuation remainder \eqref{eq:forecast-horizon}.  When a new model is retrained at every resource point, the structural profiles themselves become resource-dependent and an optimization gap can control the observed curve.  Predicting that family requires a model of profile evolution or an independent training certificate in addition to the fixed-computation theory developed here.

\subsection{Detailed relation to prior work}\label{app:positioning}

Classical neural scaling laws established smooth empirical relationships among model size, data, compute, and loss \citep{KaplanEtAl2020,HoffmannEtAl2022}.  Mechanistic accounts derive or constrain exponents through intrinsic dimension, kernel and feature spectra, frequency-ordered skills, language correlations and conditional entropy, or controlled task families \citep{SharmaKaplan2022,BahriEtAl2024,BordelonEtAl2024,MichaudEtAl2023,CagnettaEtAl2026,BarkeshliEtAl2026}.  The present theory adds a distinct mechanism: finite depth repeatedly decodes a shared operation alphabet, so the joint resource law depends on synthesis of the task-visible operation profile rather than on a static capacity variable alone.

\paragraph{Kernel learning curves and finite-resource synthesis.}
\citet{BordelonCanatarPehlevan2020} and \citet{CanatarBordelonPehlevan2021} decompose kernel-regression generalization error by eigenmode and show how the eigenspectrum and the target's alignment with it set how fast error falls with the number of training examples. Here $a_i$ is instead the size of a callable operation in the task norm: a library keeps at most $M$ operations, and $D$ calls restrict the mixture weights to multiples of $1/D$. \Cref{thm:exact-spectral} gives the exact worst-target $\ell_1$ error at each finite $(D,M)$, combining the first omitted amplitude with the rounding cost, and shows that the leading $2D-1$ modes saturate depth $D$. Learning curves concern estimating a target from samples; this threshold concerns how many operations a depth-limited computation can use.

Precision-aware scaling work studies how integer or floating-point precision interacts with model size, grouping, training compute, compression, or post-training error \citep{KumarEtAl2025Precision,XuEtAl2024PTQScaling,FrantarEtAl2025CompressionScaling,PanferovEtAl2025UnifiedCompression,ChenEtAl2025QATScaling,SunEtAl2025FPScaling,DremovEtAl2026ComputeOptimalQAT}.  Static finite-library approximation is naturally related to metric entropy, vector quantization, rate-distortion ideas, nonlinear widths, and quantized-network approximation \citep{KolmogorovTikhomirov1961,Pinkus1985,GrafLuschgy2000,GershoGray1992,OuSchenkelBolcskei2024}.  Equal-weight synthesis is adjacent to approximate Carath\'eodory theory \citep{Barman2015,MirrokniEtAl2017ApproxCaratheodory,Tinarrage2026SharpApproxCaratheodory}.  Our exact clipped-Ces\`aro formula is specific to a reusable ordered spectral dictionary and exposes a finite $(D,M)$ saturation boundary that these general-purpose bounds do not by themselves identify.

Residual and continuous-depth networks motivate the fixed-horizon residual refinement model studied in this paper \citep{HeEtAl2016,HaberRuthotto2018,ChenEtAl2018NeuralODE}.  Sigma--delta quantization uses feedback and oversampling to shape quantization
error and improve reconstruction \citep{DaubechiesDeVore2003,Gunturk2003,
KrahmerSaabWard2012}; error-feedback methods in compressed optimization feed
accumulated compression error into subsequent updates
\citep{KarimireddyEtAl2019}; recent quantization methods likewise propagate or correct errors across layers \citep{AraiIchikawa2025QEP,ZhangEtAl2026Qronos}.  The Green identities here isolate the exact endpoint objects for the declared residual execution game: propagator mass under full-state write-back and adjoint semivariation under first-order feedback.  Their role is not to replace those literatures, but to connect operation synthesis and arithmetic transport in one semantics-indexed scaling surface.

\paragraph{Floating-point summation and transported rounding errors.}
\citet{Higham1993Summation} analyzes rounding error in recursive, pairwise and compensated floating-point summation; compensated summation carries a correction from one addition into the next. For an identity propagator, the carry model \eqref{eq:abel} shows this cancellation directly, $e_D=-r_D$, although Higham also accounts for rounding the correction itself, which our represented-carry model does not. For time-varying transport, \cref{thm:green} gives the exact worst-case gain: write-back adds the norms of the pulled-back directions $CP_j$, feedback adds the terminal term and the norms of their successive differences, including for noncommuting transports. Under \cref{cor:residual-green} the first grows linearly in depth and the second stays bounded; a storage comparison must also charge the accumulator and carry (\cref{prop:storage}).

\subsection{Open theoretical frontier}\label{app:scope-open}

The profile-based viewpoint isolates five concrete problems:
\begin{enumerate}[leftmargin=*,itemsep=1pt]
 \item characterize shared-library reachable widths for coherent and noncommuting operation dictionaries, beyond the one-sided bound of \cref{thm:interacting};
 \item derive average-case or smoothed fixed-target spectral laws;
 \item extend first-order feedback to higher-order error shaping through higher differences of the backward propagator path;
 \item estimate task-quotiented spectra and semivariation profiles in large trained residual models with dimension-dependent guarantees; and
 \item couple structural scaling with independently certified optimization gaps for retrained model families.
\end{enumerate}

\section{Additional experiments: fixed targets, equal storage, a quantized block}\label{app:strict}
\subsection{Predicting a fixed target across resource budgets}\label{sec:full-fixed}
We refit the blur-to-clean ResNet-18 ridge operator of \cref{sec:experiments} on \FullFitImages{} training pairs. Disjoint cohorts of \FullProfileN, \FullValidationN{} and \FullEvalN{} held-out images supply the structural profile, the validation errors used by the resource fits, and the test errors. Across all \FullResourceN{} cells, \FullTargetN{} targets fix coefficients on \FullModes{} modes (power, sparse, Dirichlet or amplitude-weighted). For $c=\lambda-n/D$, the measured profile predicts $\sqrt{c^\top G_{\rm prof}c}$ from the empirical atom Gram; the power-spectrum comparator fits the diagonal amplitudes; the additive, maximum and product curves are fitted to validation errors with a nonnegative offset. With \FullModes{} modes, $M=128$ and $256$ both equal the full library, so the four corner cells give only two distinct responses per target, and both depths also occur in the fitted cells.

\begin{table}[!h]\centering\small
\caption{Median, 90th-percentile and worst absolute relative prediction error (\%) on fixed targets (profile from the first cohort, unmixed targets); the modular split fits \FullModTrain{} cells on every third diagonal of the $7\times7$ $(D,M)$ grid and scores the other \FullModHold{}, and the joint corner scores the \FullCornerHold{} cells with $D,M\ge\FullUpperD$. For observed error $y$, the common denominator is $\max(y,0.005\,\mathrm{median}(y),10^{-7})$ within each target and holdout. Absolute RMSE and per-target errors are in the accompanying tables.}\label{tab:full-fixed}\label{tab:decision-prediction}
\begin{tabular}{lrrrrrr}\toprule
 &\multicolumn{3}{c}{Modular holdout}&\multicolumn{3}{c}{Joint corner}\\
Predictor & Median & 90th & Worst & Median & 90th & Worst\\\midrule
Measured profile & \FullProfileMedian & \FullProfileGramPninety & \FullProfileGramWorst & \FullCornerGramMedian & \FullCornerGramPninety & \FullCornerGramWorst\\
Power spectrum & \FullSpectrumMedian & \FullProfileSpectrumPninety & \FullProfileSpectrumWorst & \FullCornerSpectrumMedian & \FullCornerSpectrumPninety & \FullCornerSpectrumWorst\\
Additive & \FullProfileAdditiveMedian & \FullProfileAdditivePninety & \FullProfileAdditiveWorst & \FullCornerAdditiveMedian & \FullCornerAdditivePninety & \FullCornerAdditiveWorst\\
Maximum & \FullProfileMaxMedian & \FullProfileMaxPninety & \FullProfileMaxWorst & \FullCornerMaxMedian & \FullCornerMaxPninety & \FullCornerMaxWorst\\
Product & \FullProfileProductMedian & \FullProfileProductPninety & \FullProfileProductWorst & \FullCornerProductMedian & \FullCornerProductPninety & \FullCornerProductWorst\\
\bottomrule\end{tabular}\end{table}

The power spectrum beat the measured Gram on \FullSpectrumWins{} within-target modular medians. The \FullFitFail{} unsuccessful terminations among \FullFitTotal{} resource fits all involved the maximum curve; their finite predictions remain in the scores.

\paragraph{Correlated writes.} Blending adjacent output directions at strengths \FullMixMid{} and \FullMixHigh{} gave modular Gram medians \FullMixMidMedian\% and \FullMixHighMedian\%. For \FullDictAtoms{} rank-one atoms fitted on disjoint \FullDictShardN{}-pair shards (maximum output cosine \FullDictCoh), the diagonal and full Gram gave median errors \FullDictDiag\% and \FullDictGram\% (worst \FullDictDiagWorst\% and \FullDictGramWorst\%) across \FullDictN{} fixed-target cells with identical counts.

\subsection{Feedback at equal persistent storage}\label{sec:full-native}
A target uniform on \FullNativeRank{} modes uses \FullNativeCal{} calibration and \FullNativeImages{} test images at depths $\{\FullNativeDepths\}$; an arm is one execution semantics in one configuration, and arms share route, examples, range and unquantized endpoint. At equal nominal width, which shares the write grid but not storage, median EF/WB feature-error ratios on active routes are \FullNativeFloatRatio{} with an FP32 accumulator and carry and \FullNativeIntRatio{} with a nominal-width integer carry.

At equal native storage, WB uses one signed 16-bit lane and EF two signed 8-bit lanes (accumulator and carry, $g+c=B$, $B\in\{\FullMatchBits\}$). WB has smaller mean per-image feature error in all \FullNativeStrict{} active pairs (EF/WB median \FullNativeRatio, range \FullNativeMin--\FullNativeMax); the \FullNativeTies{} idle pairs at $D=\FullNativeNullD$ tie at zero. All \FullNativeActiveClip{} active EF arms clip or saturate, so no no-overload guarantee applies.

\paragraph{Packed buffers on trained refiners.}\label{app:strict-storage}
Refiners are nonlinear residual blocks trained to map blurred to clean ResNet-18 features (one weight-tied, several untied, and a W8A8 copy of the tied one). On \MeasuredPackedN{} blur images they use one packed $B$-bit WB stream or two EF streams of widths $g+c=B$. WB has smaller RMS in \MeasuredWinRms{} of \MeasuredPairs{} equal-byte pairs (median EF/WB \MeasuredRatioRms) and smaller mean per-image norm in \MeasuredMeanWins{} (median \MeasuredMeanRatio); pairs share WB arms, and no overload or accumulator overflow occurred. Budgets exclude working memory.

\subsection{Write-back and feedback in a hard-quantized residual block}\label{sec:full-block}
In the last ResNet-18 BasicBlock, $B_b$ rounds both convolutional weights and the first post-ReLU activation at width $b$ with calibrated symmetric nearest-grid quantizers. Each arm shares the input, internal quantizer and depth of its reference,
\[
 h_{k+1}=h_k+\big[\operatorname{ReLU}(h_k+B_b(h_k))-h_k\big]/D .
\]
WB rounds the state; EF rounds increment plus carry and stores the residual in FP32. All depths $\{\NBTwoDepthA,\NBTwoDepthB,\NBTwoDepthC,\NBTwoDepthD,\NBTwoDepthE\}$ use the same frozen CIFAR-10 probe and \NBTwoTestN{} clean test images.

At repeated depths EF lowers both feature and logit RMSE in \NBTwoDeepWins{} of \NBTwoDeepPairs{} comparisons, yet true-label accuracy falls in \NBTwoDeepAccLower{} and ties in \NBTwoDeepAccTied{}; at one step EF increases both RMSEs in all \NBTwoShallowPairs{} pairs. The matched quantized reference itself falls from \NBTwoShallowIdeal\% ($D=\NBTwoSmallDepth$) to \NBTwoExampleIdeal\% ($D=\NBTwoLargeDepth$) at $b=\NBTwoWidthB$. EF stores \NBTwoBytesF{} bytes per example against \NBTwoBytesW{} for WB, and all \NBTwoOverloadArms{} arms exceed the calibrated activation range at some step.

\begin{center}
\refstepcounter{table}\label{tab:full-block-outcomes}
\textbf{Table~\thetable.} Deepest repeated block ($D=\NBTwoLargeDepth$).
Each pair is WB / EF; ideal agreement is top-1 agreement with the matched unrounded reference.\\[3pt]
\small\setlength{\tabcolsep}{4pt}
\begin{tabular}{rccccc}
\toprule
Width & Ideal accuracy & Feature RMSE & Logit RMSE & Accuracy & Ideal agreement \\
 & (\%) & per coordinate & per coordinate & (\%) & (\%)\\
\midrule
\NBTwoWidthA & \NBTwoIdealA & \NBTwoFeatureAW/\NBTwoFeatureAF & \NBTwoLogitAW/\NBTwoLogitAF & \NBTwoAccAW/\NBTwoAccAF & \NBTwoAgreeAW/\NBTwoAgreeAF\\
\NBTwoWidthB & \NBTwoIdealB & \NBTwoFeatureBW/\NBTwoFeatureBF & \NBTwoLogitBW/\NBTwoLogitBF & \NBTwoAccBW/\NBTwoAccBF & \NBTwoAgreeBW/\NBTwoAgreeBF\\
\NBTwoWidthC & \NBTwoIdealC & \NBTwoFeatureCW/\NBTwoFeatureCF & \NBTwoLogitCW/\NBTwoLogitCF & \NBTwoAccCW/\NBTwoAccCF & \NBTwoAgreeCW/\NBTwoAgreeCF\\
\bottomrule
\end{tabular}
\end{center}

\paragraph{Finite jumps.}\label{app:finite-jumps}
Hard quantization makes the branch piecewise constant, so derivative-based transport misses most of the error: all \NBTwoCrossed{} repeated-depth endpoints change internal codes, and at $D=\NBTwoLargeDepth$ transport through the ideal activation masks leaves a median \NBTwoDeepRemainder\% of the endpoint error. Substituting the observed branch jumps improves the reconstruction on \WBlockStrict{} of \NBTwoEndpoints{} endpoints. Forecasting a new path by \cref{thm:interacting} requires a uniform field-error bound $\varepsilon$.

\section{Interacting operations}\label{app:closure}
\subsection{The depth--library frontier under interaction}\label{app:ordered-rounding}
\paragraph{Setting.} Let $X$ be the input set in a Banach space $(H,\|\cdot\|)$ and $K$ contain all compared states. The fields $F_i:K\to H$ have nonincreasing amplitudes $a_i\downarrow0$ and relative Lipschitz constant $\gamma\ge0$ satisfying
\begin{equation}
 \sup_{z\in K}\|F_i(z)\|\le a_i,\qquad \operatorname{Lip}_K(F_i)\le\gamma a_i\qquad(i\ge1).
 \label{eq:interacting-class}
\end{equation}
Write $L=\gamma a_1$ and $F_0=0$. For each $\lambda\ge0$ with $\sum_i\lambda_i\le1$ (the set $\Lambda$), assume the flow $\dot h=\sum_i\lambda_iF_i(h)$ from $h(0)=x$ exists in $K$ on $[0,1]$, with endpoint $\Phi_\lambda(x)$. For a library $|I|\le M$ and word $q\in(I\cup\{0\})^D$, let $\Psi_q(x)=y_D$ for $y_0=x$, $y_{k+1}=y_k+F_{q_k}(y_k)/D$. The width is
\[
 W_{D,M}(\cU)=\inf_{|I|\le M}\ \sup_{\lambda\in\Lambda}\ \inf_{q\in(I\cup\{0\})^D}\ \sup_{x\in X}\|\Psi_q(x)-\Phi_\lambda(x)\|.
\]
The exact paths lie in $X+a_1\bar B$ since $\|h(t)-x\|\le a_1t$ and $\|y_k-x\|\le a_1k/D$. For deployed fields $\widehat F_i$ assume $\sup_K\|\widehat F_i-F_i\|\le\varepsilon$, $\widehat F_0=0$, and enlarge $K$ to contain all perturbed states. Add $u_k$ to each deployed step: $\|u_k\|\le\rho$ for WB; $u_k=r_k-r_{k+1}$, $r_0=0$, $\|r_k\|\le\rho$ for EF with a represented carry. $E^{\WB},E^{\EF}$ include the supremum over these disturbances.

\begin{theorem}[Depth--library frontier under interaction]\label{thm:interacting}
Let $\cU$ satisfy \eqref{eq:interacting-class} and let $D,M\ge1$.
\begin{enumerate}[label=(\roman*),leftmargin=2em,itemsep=1pt,topsep=2pt]
\item \emph{State-independent operations with arbitrary overlap.} If $\gamma=0$, then $W_{D,M}(\cU)\le\Delta_a(D,M)$, with equality for the separated family $F_i\equiv a_ie_i$ in $\ell_1$. The same holds when each operation writes a fixed function $g_i(x)$ of the input, $\sup_X\|g_i\|\le a_i$, whatever the overlap between the $g_i$.
\item \emph{Interacting operations.} For every $\gamma\ge0$,
\begin{equation}
 W_{D,M}(\cU)\le c(L)\,\Delta_a(D,M),\qquad c(L)=(3+3L)e^{L}-2 .
 \label{eq:interacting-frontier}
\end{equation}
\item \emph{Finite precision.} With deployed fields and a rounded stream,
\begin{equation}
 E^{\WB}\le c(L)\,\Delta_a(D,M)+e^{L}(\varepsilon+D\rho),\qquad
 E^{\EF}\le c(L)\,\Delta_a(D,M)+e^{L}(\varepsilon+\rho).
 \label{eq:interacting-execution}
\end{equation}
\end{enumerate}
The route in (ii)--(iii) depends only on the teacher: it uses the $\ell_1$-optimal counts of \cref{thm:exact-spectral} on the $M$ leading operations, ordered so that every prefix count stays within one of its proportional share.
\end{theorem}
Over families with profile $a$ and strength $\gamma$ that include the separated $\ell_1$ example, the supremum of $W_{D,M}$ lies between $\Delta_a$ and $c(\gamma a_1)\Delta_a$, with $c(0)=1$. Thus \cref{cor:regular-variation} and \eqref{eq:power-phase} give class rates up to constants; $M$ of order $D$ suffices for the depth-only rate. Individual widths may be smaller: for scalar constant fields of amplitudes $a_1=a_2=1$, $D=1$, $M=2$, the covering radius is at most $1/2$, whereas $\Delta_a=1$. Exact saturation for interacting fields remains open. In \eqref{eq:interacting-execution} the constants approach those of \cref{thm:joint-exact} as $L\to0$.

\begin{proof}
\emph{(i)} The increments do not change along a trajectory. Writing $g_i(x)$ for the increment of operation $i$, $\Phi_\lambda(x)-\Psi_q(x)=\sum_i(\lambda_i-n_i/D)g_i(x)$, where $n_i$ counts the occurrences of $i$ in $q$. The triangle inequality gives $\|\Phi_\lambda(x)-\Psi_q(x)\|\le\sum_ia_i|\lambda_i-n_i/D|$, which is the $\ell_1$ distance from $(a_i\lambda_i)$ to the grid point $(a_in_i/D)$ in \eqref{eq:empirical-grid}. Minimizing over $n$, then taking the supremum over $\lambda$ and the infimum over $I$, yields $\Delta_a(D,M)$ by \eqref{eq:delta-def}. For $F_i\equiv a_ie_i$ in $\ell_1$ the triangle inequality is an equality.

\emph{(ii), relaxed step.} Fix $\lambda$, let $I$ be the $M$ leading indices and $n$ an $\ell_1$-optimal count vector on $I$, so that $\sum_ia_i|\lambda_i-\mu_i|\le\Delta_a(D,M)$ for $\mu=n/D$. Let $h,g$ be the relaxed flows with weights $\lambda,\mu$ from the same input. Then
$\dot h-\dot g=\sum_i\mu_i[F_i(h)-F_i(g)]+\sum_i(\lambda_i-\mu_i)F_i(h)$, whose two terms are bounded by $L\|h-g\|$ and $\sum_ia_i|\lambda_i-\mu_i|$. Gr\"onwall's inequality gives
\begin{equation}
 \|\Phi_\lambda(x)-\Phi_\mu(x)\|\le\frac{e^{L}-1}{L}\sum_ia_i|\lambda_i-\mu_i|\le e^{L}\Delta_a(D,M).
 \label{eq:relaxed-stability}
\end{equation}

\emph{(ii), ordered step.} Let $S=\supp n$, so $|S|\le\min\{M,D\}$. Choose a word with exactly $n_i$ occurrences of each $i\in S$, idle elsewhere, and prefix discrepancies $d_i(k)=N_i(k)-k\mu_i$ satisfying $|d_i(k)|<1$, where $N_i(k)$ counts $i$ among the first $k$ letters. Such balanced words exist for every frequency vector \citep{Tijdeman1980}. Equivalently, each time slot sends one unit to a symbol (including idle). For each symbol, a chain edge carries its cumulative count at $k$, with integer capacities $[\lfloor k\mu_i\rfloor,\lceil k\mu_i\rceil]$. Assigning fractions $\mu_i$ is feasible, so flow integrality gives a word. For $\mu=n/D$ the strict inequality at $k=D$ compares two integers, so the first $D$ letters contain exactly $n_i$ copies of $i$ and $d_i(D)=0$. Prefix control of this kind is the mechanism of sum-up rounding in switched control \citep{SagerBockDiehl2012}. Write $z_k=g(k/D)$, $\bar a=\sum_i\mu_ia_i\le a_1$ and $e_k=y_k-z_k$. Since $\|\dot g\|\le\bar a$, freezing the state on a cell costs $\|z_{k+1}-z_k-D^{-1}\sum_i\mu_iF_i(z_k)\|\le L\bar a/(2D^2)$. Summing the two recursions,
\[
 e_k=\frac1D\sum_{j<k}\big[F_{q_j}(y_j)-F_{q_j}(z_j)\big]+\frac1D\sum_{i\in S}\sum_{j<k}\big(\ind\{q_j=i\}-\mu_i\big)F_i(z_j)+\tau_k,\qquad\|\tau_k\|\le\frac{L\bar a}{2D}.
\]
Summation by parts in $j$ turns the middle sum for a fixed $i$ into $d_i(k)F_i(z_{k-1})-\sum_{j=1}^{k-1}d_i(j)[F_i(z_j)-F_i(z_{j-1})]$, of norm at most $a_i+\gamma a_i\bar a$ because the path $z$ has length at most $\bar a$. At $k=D$ the boundary term vanishes, since $d_i(D)=0$. Hence $\|e_k\|\le A+(L/D)\sum_{j<k}\|e_j\|$ for all $k$ and $\|e_D\|\le A_D+(L/D)\sum_{j<D}\|e_j\|$, with
\[
 A=\frac{(1+L)A_S+L a_1/2}{D},\qquad A_D=\frac{L A_S+La_1/2}{D},\qquad A_S=\sum_{i\in S}a_i .
\]
Discrete Gr\"onwall gives $\|e_j\|\le A(1+L/D)^j$. Summing this geometric bound at the endpoint gives $\|e_D\|\le A_D+(e^L-1)A$. Finally $A_S\le\sum_{i\le\min\{M,D\}}a_i\le2D\Delta_a(D,M)$ and $a_1\le2D\Delta_a(D,M)$ by \eqref{eq:exact-frontier-b}, so
\[
 \|\Psi_q(x)-\Phi_\mu(x)\|\le\big[2L+2(1+L)(e^L-1)+Le^L\big]\Delta_a(D,M).
\]
Adding \eqref{eq:relaxed-stability} gives \eqref{eq:interacting-frontier}. The word uses only $\lambda$; the bound holds for every $x$.

\emph{(iii)} Write $\widehat F_{q}(y)-F_{q}(z)=[\widehat F_q(y)-F_q(y)]+[F_q(y)-F_q(z)]$. The first bracket adds at most $\varepsilon k/D\le\varepsilon$ to every prefix bound, and the stream disturbances add $\|\sum_{j<k}u_j\|$, which is at most $k\rho$ for write-back and at most $\|r_k\|\le\rho$ for feedback, where the sum telescopes. The same induction multiplies these allowances by at most $e^L$.
\end{proof}

\begin{figure}[htbp]
\centering
\includegraphics[width=0.8\linewidth]{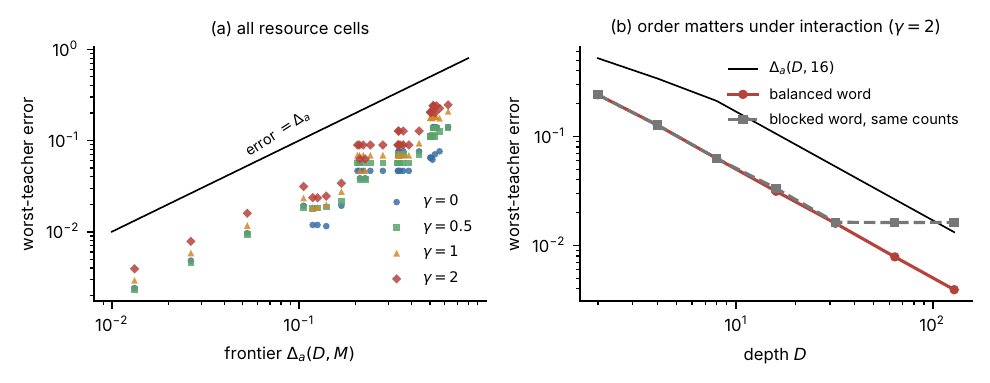}
\caption{\textbf{The clipped Ces\`aro frontier tracks coupled nonlinear operations.}  The proven bound is $c(L)\Delta_a$; $\Delta_a$ itself is a theorem only at $\gamma=0$. (a) Worst-teacher error of the balanced route against $\Delta_a(D,M)$ for each resource cell and interaction strength; the line is the bound for $\gamma=0$. (b) Depth dependence at the full library for $\gamma=2$: a balanced word follows the frontier, a blocked word with the same counts stalls.}
\label{fig:interacting-synthetic}
\end{figure}

\paragraph{Consequences.} Blocked words can have prefix discrepancies of order $D$ (\cref{fig:interacting-synthetic}). The deployment term can persist at large $D$: rounding a clipped activation with $m$ coordinates at spacing $s$ before an affine map of norm $K_2$ gives $\varepsilon\le K_2s\sqrt m/2$ relative to the clipped unquantized block.

\paragraph{Coupled nonlinear fields.} \Cref{fig:interacting-synthetic} checks \cref{thm:interacting} on $16$ coupled fields $F_i(h)=a_iU_i\tanh(\gamma\sqrt r\,V_i^\top h+c_i)/\sqrt r$ in $\R^{24}$ ($r=4$, $a_i=1/i$, $\gamma\in\{0,0.5,1,2\}$), over seven depths, five library sizes, eight teachers and $48$ inputs against a Runge--Kutta relaxed flow. The route-level bound held in all \WSynRows{} cases up to round-off, and across $35$ cells the worst-teacher error divided by $\Delta_a$ lay in $[\WSynRatioMin,\WSynRatioMax]$. At $\gamma=2$, $D=128$ and full library, balanced error was \WSynBalanced{} and blocked error \WSynBlocked{}, unchanged from $D=32$: the blocked word stalls. At $\gamma=0$ both orders agree up to round-off (\texttt{scripts/interacting\_check.py}).

\subsection{A hard threshold can leave a synthesis floor even with the best order}\label{app:hard-obstruction}
The construction uses a field that flips sign at $v=0$, so every discrete path leaves the relaxed path at its first step.
Let $H(v)=\mathbf1_{v\ge0}$, realizable as $1-\mathrm{round}_{\rm even}(\mathrm{clip}(1/2-v,0,1))$ on a binary grid. Starting at $(0,0)$, take residual steps of size $1/D$ using idle and the two fields
\[
 F_+(u,v)=(1,2H(v)-1),\qquad F_-(u,v)=(1,1-2H(-v)).
\]
At $v=0$ the equal mixture has velocity $(1,0)$, giving the relaxed path $(t,0)$ and the same endpoint on every Euler mesh. No uniqueness assumption is needed. The first active step chooses the sign of $v$; thereafter both fields reinforce it. After $n$ active steps the pure endpoint is $(n/D,\pm n/D)$, including the idle case. Its squared error is
\begin{equation}\label{eq:hard-obstruction}
 (1-n/D)^2+(n/D)^2=\tfrac12+2(n/D-\tfrac12)^2\ge\tfrac12 .
\end{equation}
The error is at least $1/\sqrt2$ under any ordering, counts or sublibrary, with equality at even $D$ when both operations are available. In coordinates $((u+v)/\sqrt2,(u-v)/\sqrt2)$ both fields increment the larger coordinate, choosing opposite coordinates at ties. The relaxed class may mix both fields on $v=0$ for the whole path, which no pure route can do; defining targets instead as limits of pure endpoints would remove this floor.

\subsection{Measured interaction in learned and pretrained operations}\label{app:overlapping-operations}
\paragraph{Overlapping additive operations.} Let $g_i(x)$ be fixed vector-valued outputs that read the same input, and $T_Sc=\sum_ic_ig_i$ on a sample $S$. Then
\begin{equation}
 \|T_S c\|^2= c^\top G_S c,\qquad
 (G_S)_{ij}=|S|^{-1}\sum_{x\in S}\langle g_i(x),g_j(x)\rangle ,
 \label{eq:operation-gram}
\end{equation}
For $c=\lambda-n/D$, this gives the realized error for common-input writes; orthogonality makes $G_S$ diagonal. For the learned dictionary in \cref{sec:full-fixed}, generalized eigenvalues of the test and profile Grams (checked in exact rational arithmetic) bound the test RMS divided by predicted RMS over all nonzero $c$: $[\WGramTestLow,\WGramTestHigh]$ with the full Gram and $[\WGramDiagLow,\WGramDiagHigh]$ with its diagonal.

\paragraph{Counts do not determine the endpoint.}\label{app:order-dependence}
Starting from zero, $D/2$ updates $A(h)=h+1/D$ followed by $D/2$ updates $B(h)=(1+1/D)h$ give $\tfrac12(1+1/D)^{D/2}$; the reverse gives $1/2$. At every even $D$ a counts-only predictor incurs at least half the gap on one order. The gap tends to $(\sqrt e-1)/2$.

\paragraph{A library of \WRBlocks{} pretrained quantized blocks.}\label{app:pretrained-library}
The \WRBlocks{} ResNet-101 stage-3 identity bottlenecks define $G_i(h)=\mathrm{ReLU}(h+B_i(h))-h$ on a $1024\times14\times14$ state reached by the frozen prefix from CIFAR-10 images; W8A8 rounds per-channel weights and the activations at branch input and both internal ReLUs with calibration ranges. Routed students use $1/D$-scaled fields at $D\in\{4,\dots,128\}$ and $M\in\{1,\dots,22\}$ against FP32 relaxed teachers (16 RK4 steps). Eight fixed mixtures are scored, together with two budget-dependent witnesses (the half-grid and the first omitted block) whose routes are idle, so witness rows test the calibration amplitudes, not the ordering. Field amplitudes (input-state RMS on $256$ calibration images) range from \WRAmpHi{} to \WRAmpLo; neither they nor the largest difference-quotient Lipschitz estimate, \WRLip, certify uniform reachable-state constants. All results concern these $1/D$-scaled routed computations, not the original networks.

\emph{Calibration frontier and order.} All \WRRows{} balanced rows (\WRRowsPer{} per precision) fall below the input-amplitude $\Delta_a$ without $c(L)$; worst fixed-target error was \WRFixMin--\WRFixMax{} of $\Delta_a$, or \WRWitMin--\WRWitMax{} with witnesses (log--log correlation \WRCorr). At $M=22$ and $D=128$, worst balanced/blocked errors were \WRBalF/\WRBlkF{} in FP32 and \WRBalQ/\WRBlkQ{} in W8A8. All eight full-library fixed targets favored balance for $D\ge64$ (median blocked/balanced $2.3$ FP32, $2.0$ W8A8); at smaller depths one $D=32$ target favored blocked order, by \WRReversalFloatPct\%/\WRReversalQuantPct\%.

\emph{Quantization and transport.} The largest W8A8 excess over FP32 rose from \WRExLo{} ($D=4$) to \WRExHi{} ($D=128$), below the mean calibration defect \WRDefect. On the 10-bit stream, worst WB arithmetic RMS rose from \WRWBTenLo{} to \WRWBTenHi{} over $D=4$--$128$, while EF with an extra FP32 carry stayed near \WREFTen{} for $D\ge16$. On balanced FP32 fixed-target rows, input-state Gram and diagonal median prediction errors were \WRGram\% and \WRDiag\%.

\begin{figure}[htbp]
\centering
\includegraphics[width=0.9\linewidth]{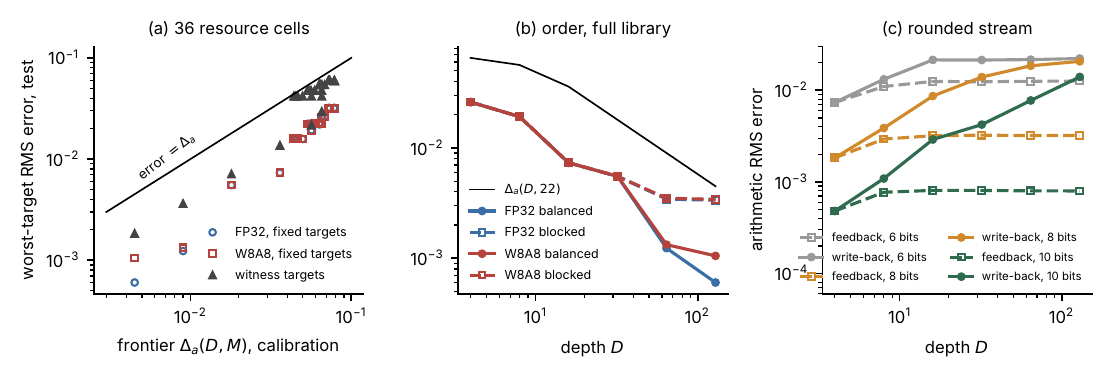}
\caption{\textbf{Twenty-two pretrained ResNet-101 blocks as an interacting library.} (a) Worst-target test error against the calibration frontier; every point lies below the line. (b) Balanced and blocked words with equal counts at the full library. (c) Arithmetic error of a rounded stream; feedback uses an additional FP32 carry.}
\label{fig:interacting-resnet}
\end{figure}

\paragraph{Replication on a second network.}\label{app:resnet152}
The ResNet-152 test uses \WSBlocks{} stage-3 identity bottlenecks with the same cohorts, targets and depths and $M\in\{1,2,4,8,16,35\}$. Six thresholds set from ResNet-101 were recorded in the notebook before the run (no independent timestamp); five criteria held (\cref{tab:resnet152-criteria}).

\begin{table}[htbp]\centering\small
\caption{Recorded criteria for the ResNet-152 replication. Thresholds were set from the ResNet-101 column. Routes are balanced unless stated; C2, C3 and C5 use fixed targets only.}\label{tab:resnet152-criteria}
\setlength{\tabcolsep}{4pt}
\begin{tabular}{@{}p{0.63\linewidth}ccc@{}}\toprule
Criterion & ResNet-101 & ResNet-152 & Met\\\midrule
C1. Every row, witnesses included, at or below the frontier & 708/708 & \WSBelow/\WSRows & no\\
C2. Balanced beats blocked, every fixed target, $D\in\{64,128\}$, full library & 32/32 & 32/32 & yes\\
C3. Blocked/balanced worst-target error at $D=128$, FP32, $\ge1.5$ & 5.6 & \WSRatio & yes\\
C4. Largest W8A8 excess below the mean block defect at every depth & $.0005<.0013$ & $.0020<.0032$ & yes\\
C5. Worst fixed-target error within $0.05$--$0.60$ of the frontier & \WRFixMin--\WRFixMax & \WSFixMin--\WSFixMax & yes\\
C6. 10-bit stream, $D=128$: write-back error at least $5\times$ feedback & 17.6 & \WSStreamRatio & yes\\\bottomrule
\end{tabular}
\end{table}

\emph{Failed frontier criterion.} All \WSFixedRows{} balanced fixed-target rows were covered. All eight misses among \WSRows{} rows came from the first block omitted at $M=8$, with excesses $1.2\%,4.6\%,6.4\%,\WSExcessMax\%$ at $D=16,32,64,128$ in both precisions (the route is idle). Its calibration input RMS was $a_9=0.0542$, but its relaxed flow displaced test states by $0.0586$; \cref{thm:interacting} requires a uniform reachable-state bound. At $D=128$, worst balanced/blocked errors were \WSBalF/\WSBlkF{} (FP32) and \WSBalQ/\WSBlkQ{} (W8A8). Both networks use one checkpoint and share image cohorts; these runs supply no confidence intervals.

\clearpage
\bibliography{references}
\bibliographystyle{preprint_authoryear}
\end{document}